\documentclass[]{lab}

\usepackage[utf8]{inputenc}
\usepackage[T1]{fontenc}
\usepackage{geometry}
\usepackage{amsmath,amssymb}  %
\usepackage{charter}

\usepackage[toc,page,header]{appendix}

\usepackage{minitoc}
\usepackage{cleveref} 
\usepackage{subcaption}
\usepackage{booktabs}
\usepackage{graphicx}
\usepackage{pgfplots}
\usepackage{pgfplotstable}
\usepackage{xcolor}
\usepackage{CJKutf8}
\usetikzlibrary{patterns}
\usepackage{float}
\usepackage{caption}
\usepackage{bm}
\usepackage{makecell} 
\usepackage{tabularx}
\usepackage{colortbl}

\usepackage{soul} %
\usepackage{algorithm}      %
\usepackage{algpseudocode}  %
\usepackage{parskip}

\definecolor{cvprblue}{rgb}{0.21,0.49,0.74}
\definecolor{fallbackgreen}{rgb}{130, 180, 102}
\definecolor{stopred}{rgb}{251, 225, 224}

\ifdefined\final
\usepackage[disable]{todonotes}
\else
\usepackage[textsize=tiny]{todonotes}
\fi

\newcommand{\viduSOne}{\texttt{Vidu S1}\xspace}
\newcommand{\viduSTwo}{\texttt{Vidu S2}\xspace}
\newcommand{\ours}{\texttt{Vidu S3}\xspace}
\newcommand{\oursa}{\texttt{Vidu S3-Avatar}\xspace}
\newcommand{\ourse}{\texttt{Vidu S3-Editing}\xspace}
\newcommand{\oursg}{\texttt{Vidu S3-Game}\xspace}
\DeclareTextFontCommand{\tabletextbf}{\bfseries}
\newcommand{\tablebodyfont}{%
  \normalfont\normalsize
  \let\textbf\tabletextbf
  \renewcommand{\ours}{Vidu S3\xspace}%
  \renewcommand{\oursa}{Vidu S3-Avatar\xspace}%
  \renewcommand{\ourse}{Vidu S3-Editing\xspace}%
  \renewcommand{\oursg}{Vidu S3-Game\xspace}%
}
\AtBeginEnvironment{table}{\tablebodyfont}
\AtBeginEnvironment{table*}{\tablebodyfont}
\usepackage{natbib}
\usepackage{latexsym}

\usepackage{url}
\usepackage{amssymb}
\usepackage[utf8]{inputenc}
\usepackage{microtype}
\usepackage{booktabs}
\usepackage{pifont} 
\usepackage{multirow}
\usepackage{makecell}
\usepackage{paralist}
\usepackage{xspace}
\usepackage{color}
\usepackage{xcolor}
\usepackage{colortbl}
\usepackage{adjustbox}
\usepackage{hyperref} 
\usepackage[edges]{forest}
\usepackage{tikz} 
\usepackage{caption}
\usepackage{amsfonts}

\hypersetup{
    colorlinks,
    linkcolor={blue!80!black},
    citecolor={blue!80!black},
}
\tikzset{
    root/.style =             {align=center, text width=1cm, rounded corners=3pt, line width=0.3mm, fill=gray!10, draw=gray!80, font=\small},
    demographic/.style =         {align=center, text width=1.8cm, rounded corners=3pt, line width=0.3mm, fill=blue!10, draw=blue!80, font=\footnotesize},
    demographic_work/.style =    {align=center, text width=10cm, rounded corners=3pt, line width=0.3mm, fill=blue!10, draw=blue!0, font=\footnotesize},
    character/.style =         {align=center, text width=1.8cm, rounded corners=3pt, line width=0.3mm, fill=red!10, draw=red!80, font=\footnotesize},
    character_work/.style =    {align=center, text width=10cm, rounded corners=3pt, line width=0.3mm, fill=red!10, draw=red!0, font=\footnotesize},
    personalization/.style =           {align=center, text width=1.8cm, rounded corners=3pt, line width=0.3mm, fill=cyan!10, draw=cyan!80, font=\footnotesize},
    personalization_work/.style =      {align=center, text width=10cm, rounded corners=3pt, line width=0.3mm, fill=cyan!10, draw=cyan!0, font=\footnotesize},
    risk/.style =         {align=center, text width=1.8cm, rounded corners=3pt, line width=0.3mm, fill=orange!10, draw=orange!80, font=\footnotesize},
    risk_work/.style =    {align=center, text width=10cm, rounded corners=3pt, line width=0.3mm, fill=orange!10, draw=orange!0, font=\footnotesize},
}

\usepackage{CJK}

\renewcommand{\thefootnote}{}

\newtcolorbox{promptbox}[1][]{
  enhanced,
  breakable,
  colback=promptboxlightgray,
  colframe=promptboxblue!30,
  arc=8pt,
  boxrule=0.5pt,
  left=12pt,
  right=12pt,
  top=8pt,
  bottom=8pt,
  fonttitle=\bfseries,
  fontupper=\linespread{1.2}\selectfont,
  title=#1
}

\title{\fontsize{15.2}{18}\selectfont Vidu S3: Real-Time Interaction, Editing, and Code-Driven Gaming}

\renewcommand{\authorfont}{\fontsize{9.7}{13.5}\selectfont}
\author{%
  Jintao~Zhang$^{\ast\dagger}$, Kai~Jiang$^{\ast}$, Jintao~Chen$^{\ast}$, Deyuan~Liu$^{\ast}$,
  Yaole~Wang$^{\ast}$, Xu~Wang$^{\ast}$, Jungang~Li$^{\ast}$, Zinan~Guo$^{\ast}$,
  Qi~Jia$^{\ast}$, Kunyan~Dai$^{\ast}$, Xiaohang~Wang, Yangshuai~Liu, Haopeng~Jin,
  Jingjiang~Zhou, Zikun~Dai, Zhanqiang~Zhang, Huimei~Wu, Shuyue~Xiong, Baijun~Song, Xuanyi~Liu,
  Siyu~Tao, Haoxu~Wang, Ran~Li, Dechuang~Chen,
  Yuji~Wang, Mang~Ning, Chengyang~Ye, Lei~Zhao,
  Min~Zhao, Hongzhou~Zhu, Hengkai~Tan, Zeyuan~Wang,
  Chendong~Xiang, Kaiwen~Zheng, Zhijie~Deng, Fan~Bao$^{\ddagger}$,
  Jianfei~Chen$^{\ddagger}$, Jun~Zhu$^{\ddagger}$}

\newcommand{\viducodeurl}{https://github.com/shengshu-ai/Vidu-S3}
\newcommand{\viduweightsurl}{https://huggingface.co/GensPI/Vidu-S3}
\newcommand{\vidudemourl}{https://vidu.com/vidu-stream}

\DeclareRobustCommand{\modelresources}{{%
  \fontfamily{cmr}\bfseries\selectfont
  Open-source Model:\enspace
  \href{\viducodeurl}{\raisebox{-0.17em}{\includegraphics[height=1em]{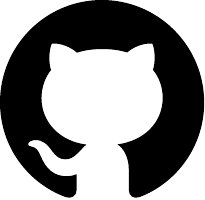}}\,Code (GitHub)}\quad
  \href{\viduweightsurl}{\raisebox{-0.17em}{\includegraphics[height=1em]{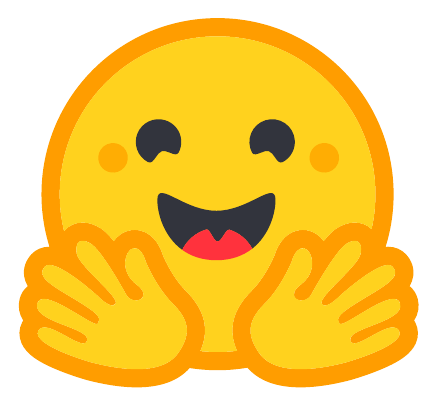}}\,Weights (Hugging Face)}%
}}
\DeclareRobustCommand{\projectdemo}{{%
  \fontfamily{cmr}\bfseries\selectfont
  \href{\vidudemourl}{\raisebox{-0.17em}{\includegraphics[height=1em]{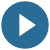}}\,{\color{black}Try it:} %
    {\fontfamily{lmtt}\bfseries\selectfont\vidudemourl}}%
}}
\affiliation{Tsinghua University, Shengshu Technology\\
\modelresources\\
\projectdemo}

\vspace{-10pt}
\abstract{
We present \ours, a family of models for character interaction, video editing, and code-driven gaming. Each uses a large mixture-of-experts backbone and outputs 1080p video in real time on consumer GPUs. \oursa generates character videos from speech, text instructions, and visual references. Users can ask characters to move, handle objects, or change clothes and backgrounds during a stream. \ourse edits incoming video streams, covering clothing changes, style transfer, background replacement, subject replacement, local editing, and visual effects. \oursg turns game descriptions into playable worlds: agents write and update the game code, while a streaming video model renders low-fidelity RGB gameplay in a chosen visual style. All three models support synchronized left- and right-eye views for spatial interaction. Starting December~7,~2026, the model weights will be available on \href{\viduweightsurl}{Hugging Face} and the code on \href{\viducodeurl}{GitHub}.
}

\begin{document}

\maketitle

\begingroup
\setlength{\intextsep}{6pt}
\vspace{2pt}
\begin{figure}[H]
    \captionsetup{skip=5pt}
    \centering
    \includegraphics[
        width=\linewidth,
        height=\dimexpr\pagegoal-\pagetotal-2\intextsep-\abovecaptionskip-3\baselineskip\relax,
        keepaspectratio
    ]{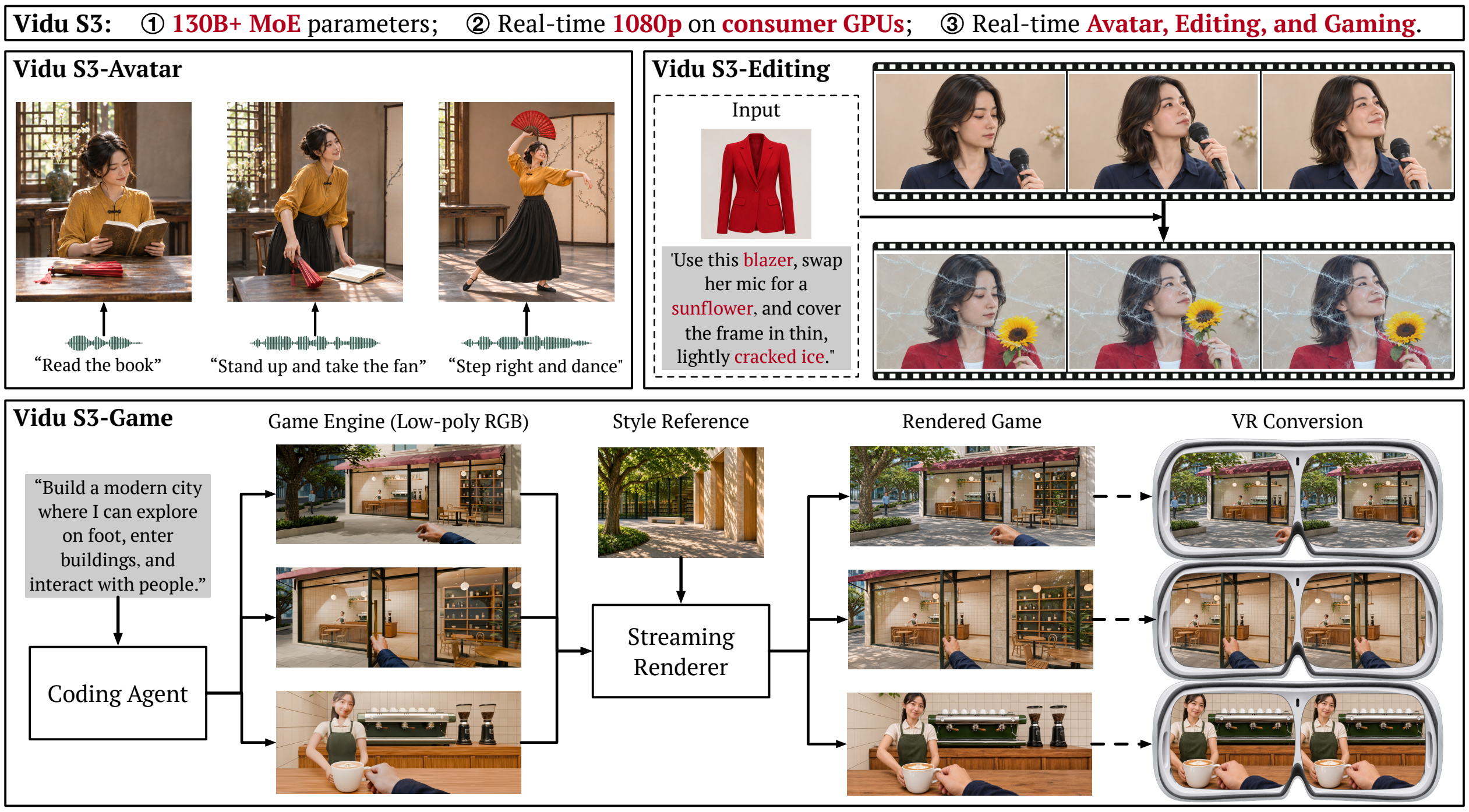}
    \caption{Vidu S3 Overview.}
    \label{fig:vidu-s3-overview}
\end{figure}
\endgroup

\renewcommand{\thefootnote}{}
\footnotetext{*Core contributors, co-first authorship. $^\dagger$Project lead. $^\ddagger$Advisors.}

\renewcommand{\thefootnote}{\arabic{footnote}}

\section{Introduction}

\paragraph{Demand for Real-time Interactive Video Generation.}
Recent video generation models, such as Sora, Veo, Wan, and Seedance~\citep{videoworldsimulators2024,veo,wan2025wan,seedance2026seedance}, have shown strong ability in generating high-quality videos. However, most of them still follow an offline, one-shot generation paradigm: a user enters a prompt, waits for minutes or even tens of minutes, and receives the complete video only after generation finishes. 
During this process, the user can only passively wait to receive information and cannot actively initiate any interaction.
This limitation comes from the offline diffusion paradigm, where the model denoises the entire video synchronously over many steps and only produces an entire clean video at the end. Such a paradigm works well for offline content creation, but human visual entertainment is not limited to pre-generated videos. People also enjoy face-to-face communication, live streaming, games, talking with someone, and other interactive visual experiences, where content must respond immediately to the user. From a demand perspective, suppose that each user has an average demand of $\alpha \in [0,1]$ for real-time interactive visual content, e.g., $\alpha = 0.5$. Then the total demand scales with $\alpha \times N$, where $N$ is the number of users. In contrast, suppose that each user has an average demand of $\beta \in [0,1]$ for offline-generated visual content, e.g., $\beta = 0.5$. Since offline-generated videos can be replayed and shared, their generation demand scales more like $\beta \times N / m$, where $m$ is the average number of views per generated video. If we assume $\alpha \approx \beta$ and $m > 100$, then the demand for real-time interactive video generation is much greater than that for offline-generated videos.

\begin{center}
\underline{\textbf{Real-time interactive multimodal generation is one of the most important future directions for industry.}}
\end{center}

\paragraph{Vidu S2.}
\viduSTwo~\citep{zhang2026vidus2} built on the voice-controlled avatars of \viduSOne~\citep{zhang2026vidu} and added live video editing. Vidu S2-Avatar supported 720p output, large body motions such as dancing, and reference images that users could update during a stream. Vidu S2-Editing followed text instructions and optional reference images to change clothes, visual styles, subjects, and backgrounds while keeping the source motion and timing. Vidu S2 also explored spatial video generation and editing for VR displays. Building on these capabilities, \ours adds code-driven gaming to avatar interaction and video editing (Figure~\ref{fig:vidu-s3-overview}). The avatar generator, video editor, and game renderer each use a large mixture-of-experts backbone.

\paragraph{Vidu S3-Avatar.}
\oursa lets users talk to a character and guide its actions while video generation continues. Users can ask the character to pick up an object, change clothes, move to a new background, or carry out a sequence of actions. The model builds on the S3 multimodal backbone and generates short video chunks from speech, text, and visual references. We retain Self-Replay Forcing from \viduSTwo to train the model on its own generated history, and use one-step streaming super-resolution to add fine detail. A dialogue model produces spoken replies, and a vision-language model plans actions and checks recent frames. A state machine coordinates speech, actions, and reference changes, and carries the relevant character and scene details into each prompt.

\paragraph{Vidu S3-Editing.}
\ourse edits a video stream as it arrives, using a text instruction and optional visual references. It supports clothing changes, style transfer, background replacement, subject replacement, local editing, and visual effects within one model. For example, a user can replace a person's jacket, remove an object, or add visual effects. The model builds on the same S3 backbone and links each output frame to the source frame at the same time step. This frame-aligned attention helps keep the source motion and timing while text and visual references guide the requested changes. The editor generates short chunks, refines them with one-step super-resolution, and keeps the source audio.

\paragraph{Vidu S3-Game.}
\oursg turns a natural-language description into a playable game and lets the world develop as the user plays. A coding agent builds the initial scene and game rules. During play, agents use the player's actions and dialogue to write new story events, act as game characters, and update the game code. The system keeps track of the world state, while the game engine renders low-fidelity RGB gameplay that shows the scene layout, motion, and basic object colors. A streaming video renderer uses the same architecture as \ourse to add textures and lighting, with a separate image setting the visual style. This design lets the code define how the game works while the video model defines how it looks. It also supports spatial gaming by rendering synchronized left- and right-eye views from the engine.

\begin{center}
    \underline{\textbf{Vidu S is dedicated to creating the ultimate interactive multimodal experience for humans.}}
\end{center}

\paragraph{Contributions.}
We summarize our contributions as follows.

\begin{enumerate}
\item We introduce \oursa for real-time character interaction guided by speech, text, and visual references.

\item We introduce \ourse, which extends real-time video editing to local editing and visual effects, alongside clothing changes, style transfer, background replacement, and subject replacement.

\item We introduce \oursg, which combines agents that create and update playable games with a video model that renders low-fidelity RGB gameplay in real time.

\item Our streaming inference optimizations enable all three S3 models to produce 1080p video in real time on consumer GPUs.

\item We extend the spatial video pipeline from \viduSTwo to all three S3 models, including game rendering, to support synchronized left- and right-eye output for VR displays.

\item \oursa ranks first overall on all seven tasks in our avatar benchmark. On the public editing benchmarks RefVIE-Bench and TryAny-Bench, \ourse earns the highest overall scores among the models we compare. In head-to-head tests on S3-Bench-Game, human raters prefer \oursg to each of the seven baselines.
\end{enumerate}

\section{Vidu S3-Avatar}


\subsection{Data Preparation}
\label{sec:avatar-data-preparation}

\begin{figure}[h!]
    \centering
    \includegraphics[width=\linewidth]{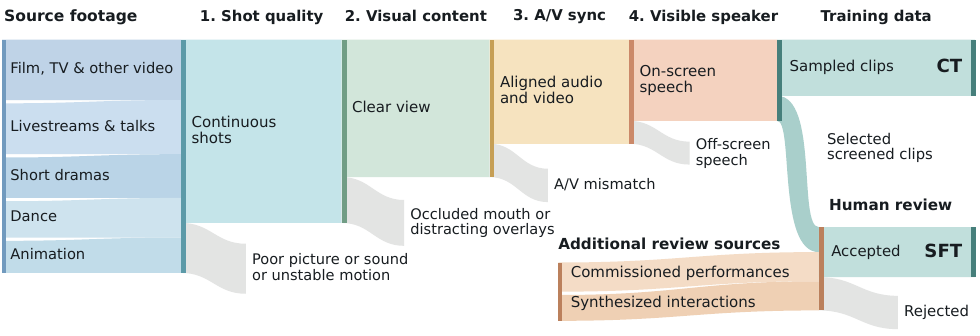}
    \caption{Avatar data selection. We sample screened clips for continued training (CT).
    Reviewers assess a subset alongside commissioned performances and
    synthesized interactions. Only accepted examples enter supervised fine-
    tuning (SFT). Gray branches show rejections during screening and human
    review. Ribbon widths are illustrative.}
    \label{fig:avatar-source-filtering}
\end{figure}

\viduSOne~\citep{zhang2026vidu} established a pipeline for preparing
continuous shots with aligned speech and captions for both the full clip
and its segments.
\viduSTwo{}\texttt{-Avatar}~\citep{zhang2026vidus2} broadened the range of
body movements and character styles and adopted dense captions that
describe events in temporal order. \oursa extends this pipeline to
train avatars to respond to instructions during a stream. We screen
shots for visible speakers and isolate the driving speech. Screened
shots go directly to captioning or are edited first to create examples
of these interactions. We retain both caption scales and link the
reference image for a transition to the segment where the change
begins.

\FloatBarrier
\paragraph{Data Sources.}
\label{par:avatar-data-sources}
Figure~\ref{fig:avatar-source-filtering} shows how we select clips for
continued training (CT) and supervised fine-tuning (SFT). For CT, we expand the \texttt{Vidu S2-Avatar}
corpus. Livestreams and talking head videos show how lip movements, facial expressions, and gestures accompany speech. Dance clips cover larger body movements, and animation adds more varied character styles. We add shots with more varied camera motion.
Films and television series provide scripted dialogue. We add scenes
from short dramas to broaden coverage of how characters take turns
speaking and react while listening. We also commission actors to
perform specific actions. We manually review clips from the expanded
CT corpus and select high-quality examples for SFT. We also edit selected shots to train avatars to bring objects
into or out of view, switch outfits, or change backgrounds in response
to instructions during streaming generation.

\paragraph{Shot Screening and Off-Screen Speech Filtering.}
\label{par:avatar-preprocessing}
We normalize the frame rate and align audio with video. To split
videos into shots, we combine scores from shot boundary
detection~\citep{hassanien2017shot,tang2019shot} with changes in visual
features between consecutive frames. We screen each shot for picture
and sound quality~\citep{wu2023exploring,tjandra2025audiobox}, motion
continuity, audiovisual synchronization. We discard shots where text or watermarks cover a large portion of the frame. We use a vision-language model to flag mouth occlusion,
unstable overlays, and distracting effects. To identify speech from outside
the frame, we detect and track faces~\citep{deng2020retinaface,kim2024botfacesort}.
We compare intervals from active speaker
detection~\citep{roth2020ava,tao2021speaking} with those from voice
activity detection~\citep{wang2015universalvad,zazo2016vad}. We discard
shots with sustained speech that cannot be matched to a visible speaker.

\begin{figure}[!t]
    \centering
    \includegraphics[width=\linewidth]{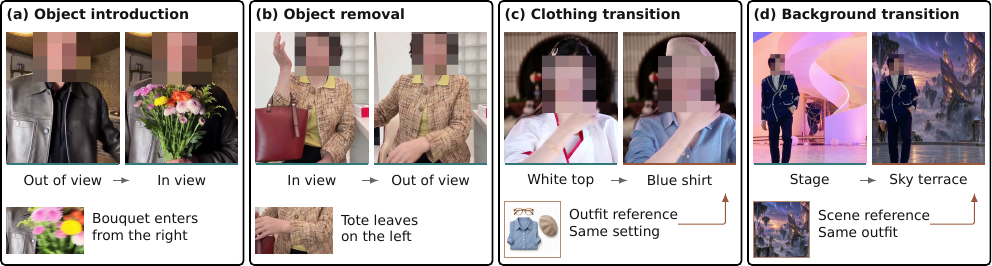}
    \caption{Avatar interaction synthesis. Each pair shows the performance
    before (left) and after (right) the requested change. The avatar brings
    a bouquet into view by hand in (a) and carries a tote out of frame in (b).
    A reference image specifies the new outfit in (c) or the new setting
    in (d) while the gesture continues.}
    \label{fig:avatar-data-preparation}
\end{figure}

\paragraph{Foreground Speech Separation.}
\label{par:avatar-speech-separation}
We use target sound extraction~\citep{ephrat2018looking,liu2025separate}
to separate foreground speech from music and ambient noise while
preserving the original timing. A prompt specifies what to extract.
When we can reliably locate the speaker's face, we use its bounding box
to indicate whose speech to extract. Otherwise, we use a text prompt
that specifies speech as the target.

Quiet syllables can remain in the audio left after the first pass.
To recover them, we obtain an independent vocal estimate using music
source separation~\citep{hennequin2020spleeter,rouard2023hybrid} and
compare it with the speech extracted in the first pass. We restore
missing sounds only where they appear in both the vocal estimate and
the remaining audio at the same time and frequency. We use audio
event classification~\citep{kong2020panns,gong2021ast} to obtain
speech scores for both the recovered signal and the remaining audio.
These scores determine how much of the recovered signal to add back,
limiting the amount of singing added to the speech track. Finally,
we subtract the refined speech from the original mix to obtain a
background track on the same timeline.

\FloatBarrier
\paragraph{Object Interaction Synthesis.}
\label{par:avatar-object-synthesis}
\label{par:avatar-synthesis}
We train the avatar to respond to new instructions after video
generation has begun. To create training examples, we edit selected
shots so that the requested action starts partway through the
performance. Figure~\ref{fig:avatar-data-preparation} follows four such interactions
from the moment before the change to the moment after it. For object introduction, a
video-to-video (V2V) model takes a source shot and an object name, and
edits the video so the avatar brings the object into view in their own
hand (Figure~\ref{fig:avatar-data-preparation}a). For object removal, we
start from clips where the target object is already held and instruct
the V2V model to have the avatar carry it out of the frame
(Figure~\ref{fig:avatar-data-preparation}b). Both tasks keep the source
audio. We discard clips with floating objects, extra hands, another person's
intervention, prolonged face occlusion, or sudden framing shifts.

\paragraph{Clothing and Background Transition Synthesis.}
\label{par:avatar-transition-synthesis}
We also train the avatar to change its outfit or background during an
ongoing performance. The new outfit or background appears at the cut,
and the avatar's movement continues across it
(Figure~\ref{fig:avatar-data-preparation}c,d).

For each transition, we prepare one reference image showing either a
target outfit with accessories or an empty scene. We choose a cut frame
near the middle of the shot and pass the rest of the clip to the V2V
model together with a short preceding window, which shows the direction
of gestures already in progress. We then discard the regenerated
preceding frames, splice the original opening to the edited continuation
at the cut frame, and retain the source audio across the boundary.

In clothing transitions, the target outfit must appear without changing
the avatar's pose or room layout. In background transitions, the avatar,
outfit, and held objects must stay consistent while lighting and shadows
adapt to the new scene.

\paragraph{Hierarchical Temporal Captioning.}
\label{par:avatar-captioning}
Following \viduSOne~\citep{zhang2026vidu} and
\viduSTwo~\citep{zhang2026vidus2}, we caption each finished clip at two
time scales. A full-clip caption states who is in the shot, where the
scene takes place, and how actions and speech unfold over time. Pose and
framing cues distinguish subject movement from camera motion, while
speech transcripts and visual speaker cues link each spoken line to the
right person. We write the full-clip caption in three passes:
establishing the event order, checking gesture order and spoken words
against audio--visual cues, and revisiting the frames to add missing
visual details. For streaming training, we divide the clip into segments
using event timestamps or shot boundaries. Each segment caption is
written from its local video and audio, using the full-clip caption as
context to keep subject and object identities consistent across
segments. Verbs reflect how far an action has progressed, such as
holding a tote, moving it toward the frame edge, and completing the
gesture after it leaves the view. For reference-guided transitions, the
full-clip caption describes both appearances in order, and the recorded
cut timestamp links the reference image only to the segment where the
new appearance starts. Finally, we check that all segment intervals
match the clip duration and preserve the edit order.

\subsection{Method}
\label{sec:avatar-method}


\begin{figure}[h!]
    \centering
    \includegraphics[width=\linewidth]{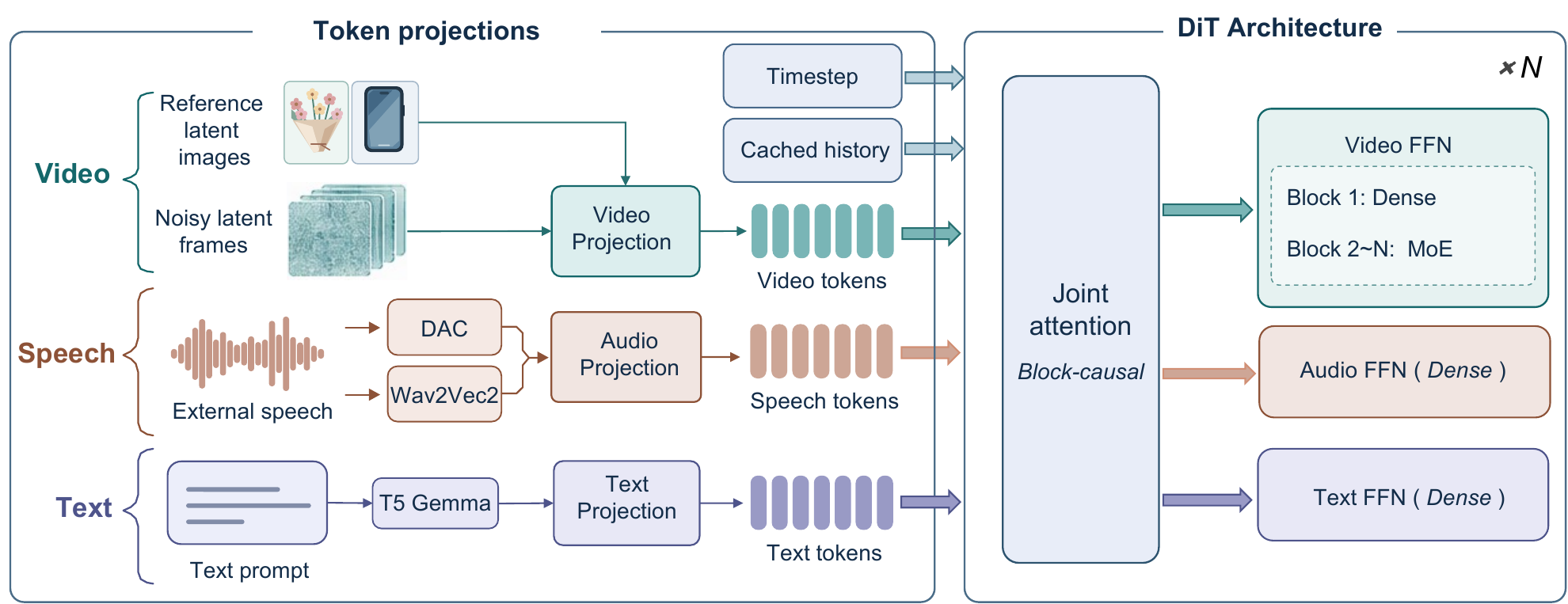}
    \caption{Streaming architecture of \oursa. Video, speech, and text
    use separate token projections. The DiT mixes the streams with
    block-causal joint attention and receives the diffusion timestep and
    cached history. The video stream uses a dense FFN in the initial
    block and sparse MoE thereafter. Audio and text use dense FFNs
    throughout.}
    \label{fig:s3-avatar-architecture}
\end{figure}

\paragraph{Model Overview.}
\oursa builds on the S3 base model, a bidirectional diffusion model that
jointly generates video and audio and supports conditioning on multiple
reference images. Related work explores unified audio--video understanding and generation~\citep{Liu2025JavisGPT} and multi-reference image generation~\citep{zhen2025marrying}. Its Diffusion Transformer (DiT)~\citep{peebles2023scalable}
backbone projects video, audio, and text tokens separately and combines them
through joint attention. The video stream uses a dense feed-forward network
(FFN) in the initial block and sparse mixture-of-experts (MoE) FFNs in
subsequent blocks, whereas the audio and text streams use dense FFNs
throughout.

For streaming avatar generation, \oursa conditions on externally supplied
speech, which is typically more expressive than the audio generated by the
S3 base model and gives users direct control over what is said and how it
is delivered. To better capture the semantics of the input speech, we add
a Wav2Vec2 encoder~\citep{baevski2020wav2vec} and combine its semantic
features with Descript Audio Codec (DAC) latents~\citep{kumar2023highfidelity}
to form speech tokens aligned with the corresponding video latent chunks. The
model also conditions on a clean first frame, optional visual references, and
text prompts encoded by T5 Gemma~\citep{zhang2025t5gemma}.

\FloatBarrier

During streaming inference, \oursa generates one small chunk (roughly 0.5\,s)
at a time, and multiple consecutive chunks corresponding to a single caption
form a segment. Let $i=1,\ldots,M$ index the chunks of an avatar clip. Denote
the clean first-frame latent by $\mathbf{r}_{\mathrm{first}}$, the optional
visual reference condition by $\mathbf{r}_{\mathrm{ref}}$, the chunk-aligned
speech condition by $\mathbf{a}_i$, and the text condition of the
corresponding segment by $\mathbf{c}_i$. We use flow matching~\citep{lipman2022flow} with rectified-flow
interpolation~\citep{liu2023flow}. A noisy chunk latent at diffusion timestep $t_i \in [0,1]$ is
formed as $\mathbf{x}_{t_i}^{i} = (1 - t_i)\mathbf{x}_0^{i} +
t_i\boldsymbol{\epsilon}_i$ with $\boldsymbol{\epsilon}_i \sim
\mathcal{N}(\mathbf{0}, \mathbf{I})$, and the target velocity is
$\mathbf{v}_{\star}^{i} = \boldsymbol{\epsilon}_i - \mathbf{x}_0^{i}$. At
diffusion timestep $t_i$, the autoregressive velocity predictor
$f_{\theta}^{\mathrm{ar}}$ estimates the velocity of $\mathbf{x}_{t_i}^{i}$
as
\begin{equation}
    \hat{\mathbf{v}}^{i} = f_{\theta}^{\mathrm{ar}}\!\left(
        \mathbf{x}_{t_i}^{i}, t_i, \mathbf{r}_{\mathrm{first}}, \mathbf{r}_{\mathrm{ref}},
        \mathbf{a}_i, \mathbf{c}_i, \mathbf{h}_{<i}
    \right),
    \label{eq:s3-avatar-causal}
\end{equation}
where $\mathbf{h}_{<i}$ denotes the cached history retained from earlier
chunks (with $\mathbf{h}_{<1} = \varnothing$ for the initial chunk).
The cache retains an attention sink~\citep{xiao2024efficient} and a sliding window of recent chunks, as in LongLive~\citep{yang2025longlive}.
Block-causal attention enables chunk-by-chunk streaming
generation~\citep{zheng2026causal,zhen2026soulx}, while the clean first frame provides a
shared appearance reference throughout the stream.
Figure~\ref{fig:s3-avatar-architecture} illustrates the streaming
conditioning path and the structure of a DiT block.

\paragraph{Bidirectional Training.}
Following \viduSTwo~\citep{zhang2026vidus2}, we train a bidirectional model
$f_{\theta}^{\mathrm{bi}}$ before causal adaptation. With the index range
$1:M$ denoting the full clip sequence, $\mathbf{t}=(t_1,\ldots,t_M)$
collecting the independently sampled chunk timesteps, and
$\mathbf{x}_{\mathbf{t}}^{1:M}=(\mathbf{x}_{t_1}^1,\ldots,\mathbf{x}_{t_M}^M)$
denoting the noisy chunk latents, the model attends across all $M$ chunks in
one pass and predicts the video-latent velocity sequence as
\begin{equation}
    \hat{\mathbf{v}}^{1:M} = f_{\theta}^{\mathrm{bi}}\!\left(
        \mathbf{x}_{\mathbf{t}}^{1:M}, \mathbf{t}, \mathbf{r}_{\mathrm{first}},
        \mathbf{r}_{\mathrm{ref}}, \mathbf{a}_{1:M}, \mathbf{c}_{1:M}
    \right).
    \label{eq:s3-avatar-bidirectional}
\end{equation}
Sampling independent chunk timesteps during bidirectional training prepares
the backbone for Diffusion Forcing and block-causal streaming. We write the
expected velocity loss over training clips and sampled diffusion timesteps as
\begin{equation}
    \mathcal{L}_{\mathrm{video}}(\theta) =
        \mathbb{E}\!\left[
            \ell_{\mathrm{video}}\!\left(
                \hat{\mathbf{v}}^{1:M}, \mathbf{v}_{\star}^{1:M}
            \right)
        \right],
    \label{eq:s3-avatar-bidirectional-loss}
\end{equation}
where $\mathbf{v}_{\star}^{1:M}$ is the target velocity sequence and
$\ell_{\mathrm{video}}$ is the per-example velocity loss.

\begin{figure}[!t]
    \centering
    \includegraphics[width=\linewidth]{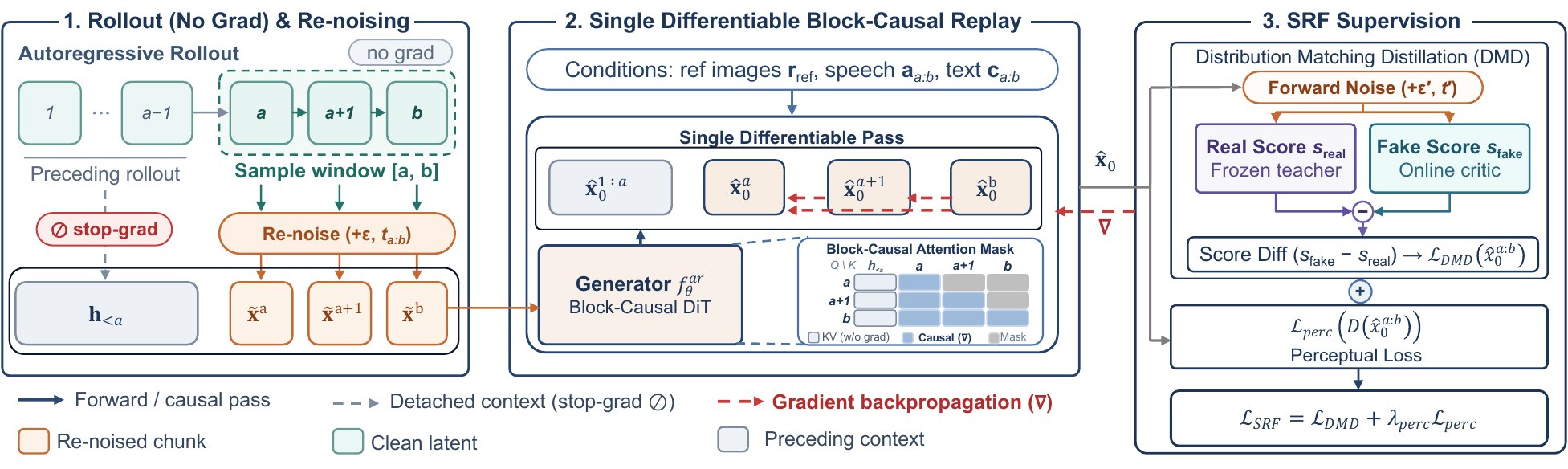}
    \caption{Self-Replay Forcing (SRF) training pipeline. (1)~After a
    gradient-free autoregressive rollout, we detach the preceding context
    $\mathbf{h}_{<a}$ and re-noise a sampled chunk window $[a,b]$. (2)~The
    block-causal DiT $f_{\theta}^{\mathrm{ar}}$ replays $[a,b]$ in a single
    differentiable pass, where each chunk attends to $\mathbf{h}_{<a}$ and to
    current and earlier chunks in $[a,b]$. (3)~Recovered clean latents
    $\hat{\mathbf{x}}_0^{a:b}$ are concatenated with the detached preceding
    latents $\hat{\mathbf{x}}_0^{0:a}$ into a complete clean sequence
    $\hat{\mathbf{x}}_0$ and supervised by $\mathcal{L}_{\mathrm{DMD}}$ and
    $\mathcal{L}_{\mathrm{perc}}$ (Equation~\ref{eq:s3-avatar-srf}), with
    gradients propagating unidirectionally from later to earlier chunks within
    $[a,b]$ without entering $\mathbf{h}_{<a}$.}
    \label{fig:srf-training}
\end{figure}

\paragraph{Causal Training via Hybrid Forcing and Self-Replay Forcing.}
CausVid~\citep{yin2025slow} distills a bidirectional video diffusion model into a few-step autoregressive generator.
Following \viduSTwo~\citep{zhang2026vidus2}, we replace bidirectional
temporal attention with block-causal temporal attention. In \emph{Hybrid
Forcing}, we sample between Teacher Forcing (TF), which conditions on clean
ground-truth history, and Diffusion Forcing (DF)~\citep{DF}, which adds noise
to the ground-truth history at sampled noise levels.

In \emph{Self-Replay Forcing} (SRF; Figure~\ref{fig:srf-training})~\citep{zhang2026vidus2,liu2026few},
which builds on Self Forcing~\citep{huang2026self}, the student first
generates an autoregressive rollout with gradients disabled. To save GPU
memory, we do not replay the entire rollout; instead, we sample a contiguous
window of chunks $[a,b]$, add noise to those chunks, and replay only this
window in a single differentiable block-causal pass while keeping the
preceding KV context $\mathbf{h}_{<a}$ (the attention sink and recent
window) detached and fixed. Gradients from later chunks can thus propagate to
earlier chunks within the replay window. From the replayed velocity
predictions, we recover clean-latent estimates
$\hat{\mathbf{x}}_0^{i} = \mathbf{x}_{t_i}^{i} - t_i \hat{\mathbf{v}}^{i}$
for $i \in \{a,\ldots,b\}$.

Related work on few-step image generation explores self-adversarial training via condition shifting~\citep{liu2026self} and distribution matching with intrinsic feature statistics~\citep{liu2026intrinsic}.
For the replayed video chunks, we optimize an objective combining
distribution matching distillation (DMD)~\citep{yin2024one,yin2024improved}
and a perceptual loss based on LPIPS~\citep{zhang2018unreasonable} and
DINOv2~\citep{oquab2023dinov2} applied to the decoded frames:
\begin{equation}
    \mathcal{L}_{\mathrm{SRF}}(\theta)
    = \mathcal{L}_{\mathrm{DMD}}\!\left(\hat{\mathbf{x}}_0^{a:b}\right)
    + \lambda_{\mathrm{perc}}\,\mathcal{L}_{\mathrm{perc}}\!\left(D\bigl(\hat{\mathbf{x}}_0^{a:b}\bigr)\right),
    \label{eq:s3-avatar-srf}
\end{equation}
where $D$ denotes the VAE decoder and $\lambda_{\mathrm{perc}} > 0$ balances
the perceptual loss.

\begin{figure}[h!]
    \centering
    \includegraphics[width=\linewidth]{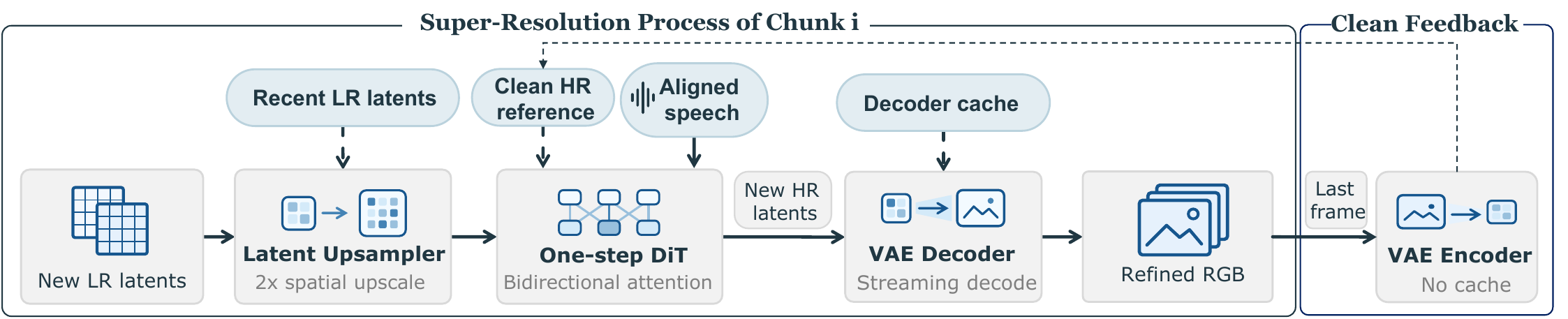}
    \caption{FastVS\textsuperscript{2}R-Avatar at inference. Each chunk uses
    a single bidirectional DiT pass conditioned on aligned speech. The VAE
    encoder re-encodes the last refined RGB frame of chunk~$i$ as the clean
    HR reference for chunk~$i{+}1$. The decoder cache is dedicated to
    streaming VAE decoding. Solid arrows show the data flow within a chunk.
    Dashed arrows show context carried across chunks.}
    \label{fig:fastvs2r-avatar}
\end{figure}

\paragraph{FastVS\textsuperscript{2}R-Avatar: One-Step Video Streaming Super-Resolution.}
FastVS\textsuperscript{2}R-Avatar refines low-resolution (LR) video latents
from the streaming backbone to high-resolution (HR) latents in a single
bidirectional DiT pass per refinement chunk. Its fixed-timestep latent
initialization follows \viduSTwo~\citep{zhang2026vidus2}. Among related
streaming refiners, the \viduSTwo refiner conditions on a low-noise HR latent
cache, FlashVSR~\citep{zhuang2026flashvsr} uses locality-constrained sparse
attention with a lightweight conditional decoder for one-step streaming video
restoration, and Ultra Flash~\citep{huang2026ultra} pairs a causal latent
upsampler with a single-step causal refiner for cascaded video generation. In
contrast, FastVS\textsuperscript{2}R-Avatar conditions on a clean
RGB-re-encoded HR reference and chunk-aligned speech to recover lip
movements and preserve speech synchronization, while omitting text
conditioning.


For refinement chunk $i$, we form the LR input sequence $\mathbf{z}_i^{\mathrm{LR}}$
by concatenating the newly generated LR latents with recent LR history when
available. A learned latent upsampler $U$, adopting the upsampler architecture
of LTX-2~\citep{hacohen2026ltx2efficientjointaudiovisual}, uses this recent LR
history solely as temporal context when mapping $\mathbf{z}_i^{\mathrm{LR}}$ to
the target spatial grid. We then retain only the upsampled latents at the new
positions, denoted $[U(\mathbf{z}_i^{\mathrm{LR}})]_{\mathrm{new}}$, and mix
them with standard Gaussian noise $\boldsymbol{\epsilon}_i \sim \mathcal{N}(\mathbf{0}, \mathbf{I})$
at a fixed noise level $t_r \in (0,1)$ to obtain the refiner input $\mathbf{z}_{i,t_r}$:
\begin{equation}
    \mathbf{z}_{i,t_r} =
    (1 - t_r)\,[U(\mathbf{z}_i^{\mathrm{LR}})]_{\mathrm{new}} + t_r\,\boldsymbol{\epsilon}_i,
    \qquad \boldsymbol{\epsilon}_i \sim \mathcal{N}(\mathbf{0}, \mathbf{I}).
    \label{eq:fastvs2r-avatar-init}
\end{equation}
For the initial chunk ($i=1$), no preceding chunk exists and the HR reference
is omitted ($\mathbf{r}_1^{\mathrm{HR}} = \varnothing$); for each subsequent
chunk ($i>1$), the VAE encoder re-encodes the last refined RGB frame of
chunk~$i{-}1$ as the clean HR reference $\mathbf{r}_i^{\mathrm{HR}}$. With
$\mathbf{a}_i^{\mathrm{SR}}$ denoting the chunk-aligned speech condition, the
one-step refiner $f_{\phi}^{\mathrm{SR}}$---a bidirectional velocity predictor
parameterized by $\phi$---recovers the HR latents from a single velocity
prediction as
\begin{equation}
    \hat{\mathbf{z}}_i^{\mathrm{HR}} =
    \mathbf{z}_{i,t_r} - t_r f_{\phi}^{\mathrm{SR}}\!\left(
        \mathbf{z}_{i,t_r}, t_r, \mathbf{r}_i^{\mathrm{HR}}, \mathbf{a}_i^{\mathrm{SR}}
    \right).
    \label{eq:fastvs2r-avatar}
\end{equation}
The VAE decoder retains its temporal state across chunks
(Figure~\ref{fig:fastvs2r-avatar}). During training, we feed the refiner its
own generated references to match streaming inference.

\subsection{Inference Infrastructure}
\label{sec:s3-avatar-infrastructure}

\begin{figure}[!h]
    \centering
    \includegraphics[width=0.75\linewidth]{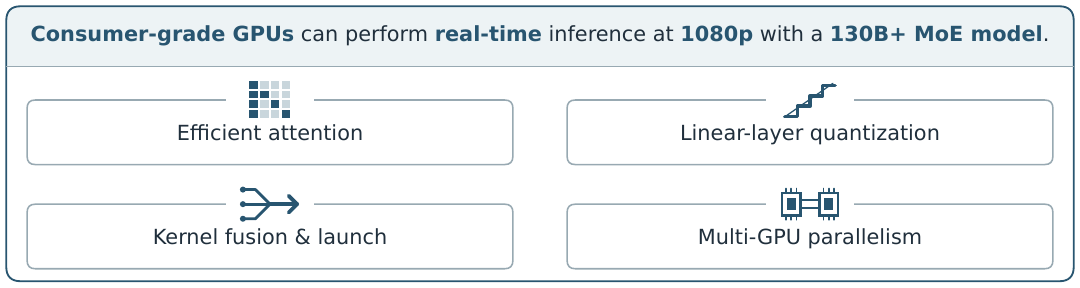}
    \caption{Inference infrastructure for \oursa. The system combines efficient attention,
    linear-layer quantization, kernel fusion and launch optimization, and multi-GPU
    parallelism to enable real-time 1080p inference with a 130B+ MoE model on consumer GPUs.}
    \label{fig:s3-avatar-infra}
\end{figure}

The \oursa inference system is designed for streaming character video generation conditioned on speech, text instructions, and visual references. To meet the latency requirements of real-time generation, we use software–hardware co-design to reduce computation and GPU memory consumption while preserving generation quality. We adopt and extend selected techniques from TurboDiffusion~\cite{zhang2025turbodiffusion} and TurboServe~\cite{jiang2026turboserve} to optimize operator execution, memory access, and multi-GPU communication. With these optimizations, the system can perform real-time inference on consumer-grade GPUs using our mixture-of-experts (MoE) model with over 130B parameters, even at an output resolution of 1080p. Figure~\ref{fig:s3-avatar-infra} summarizes the four main components of our inference system.

\paragraph{Efficient Attention.}
High-precision full attention compares every pair of video tokens and can take up much of the inference time in video diffusion transformers~\cite{zhangefficient}. Layers differ in their sensitivity to quantization and sparsity, so we use a layer-wise hybrid attention strategy that selects among SageAttention~\cite{zhang2025sageattention,zhang2024sageattention2,zhang2025sageattention2++,zhang2025sageattention3,zhang2026sagebwd}, SpargeAttention~\cite{zhang2025spargeattention,zhang2026spargeattention2}, and Sparse-Linear Attention (SLA)~\cite{zhang2025sla,zhang2026sla2}. We use more aggressive approximations in less sensitive layers. This reduces attention latency while preserving generation quality.

\paragraph{Linear-Layer Quantization.}
The expert weights in \oursa occupy substantial GPU memory and are costly to read during inference. We therefore designed a W4A8 quantization scheme for the MoE linear layers, using 4-bit weights and 8-bit activations. Before quantization, we apply SmoothQuant~\cite{xiao2023smoothquant} and calibrate its smoothing parameter $\alpha$ for each layer. For the weights, we use progressive group quantization~\cite{lin2024qserve} with a UINT8 scale for each group of input channels and an FP32 scale for each output channel. For the activations, we use dynamic INT8 quantization with an FP32 scale for each token. We also implement a grouped GEMM kernel that handles matrix multiplications of different sizes across experts in a single launch. This scheme reduces GPU memory use and the amount of weight data read during inference while preserving generation quality.

\paragraph{Kernel Fusion and Launch Optimization.}
Streaming inference repeatedly executes many short-running operators, so kernel launches, synchronization, and memory accesses for intermediate tensors all contribute to inference overhead. We fuse adjacent operators into custom Triton/CUDA kernels, reducing both the number of launches and the global-memory reads and writes for intermediate tensors. For subnetworks with stable tensor shapes, we capture their execution with CUDA Graphs. During replay, the host issues a single graph launch to execute the kernels in the graph. Together, these optimizations reduce launch and synchronization overhead, lower memory traffic, and improve GPU utilization.

\paragraph{Multi-GPU Parallelism.}
To meet memory and real-time latency requirements, we combine tensor parallelism with token sharding to distribute weights, activations, and computation across GPUs. We shard activations along the token dimension and partition the Q, K, and V projection weights by attention head. Each GPU also holds a shard of every MoE expert’s weights. To reduce communication overhead, we use a custom backend that limits the compute resources needed for cross-GPU transfers, and we quantize the tensors to reduce the amount of data transferred. In tensor-parallel MoE layers, we fuse cross-GPU communication with expert computation so that data transfer and computation can proceed concurrently within the same operator. Outside these operators, we schedule activation gathering, activation prequantization, and weighted aggregation of expert outputs according to their data dependencies. This allows asynchronous transfers to overlap with independent computation. Together, these optimizations reduce per-GPU memory use and time spent waiting for communication, lowering streaming inference latency.

\subsection{Agentic System}

\label{subsec:agentic-system-s3}

\oursa uses the user's text or speech to guide the character's dialogue and actions.
A single request can specify several actions or change the character's pose, props,
or surroundings in ways that persist across video segments.

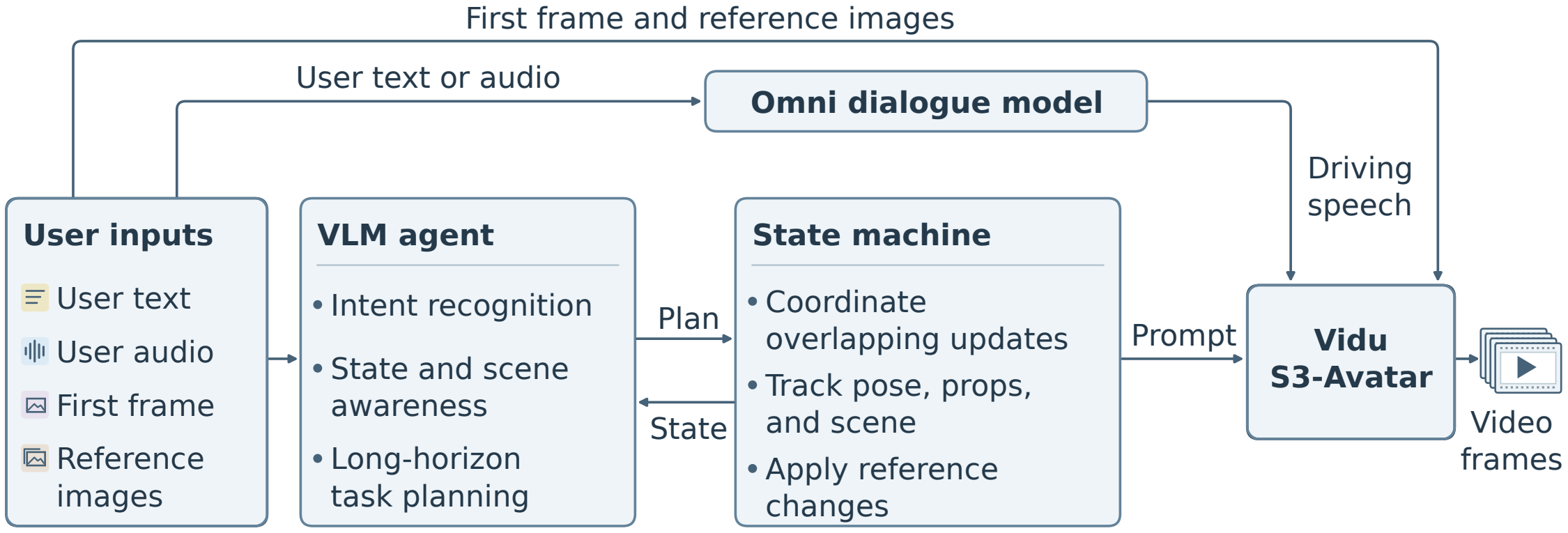
\begin{figure}[h!]
    \centering
    \begingroup
    \definecolor{agentModuleFill}{HTML}{EEF4F8}
    \definecolor{agentModuleEdge}{HTML}{64839A}
    \resizebox{.9\linewidth}{!}{%
      \begin{tikzpicture}[x=1bp,y=1bp]
        \node[anchor=south west,inner sep=0pt,outer sep=0pt] at (0,0)
          {\includegraphics[width=470.27bp]{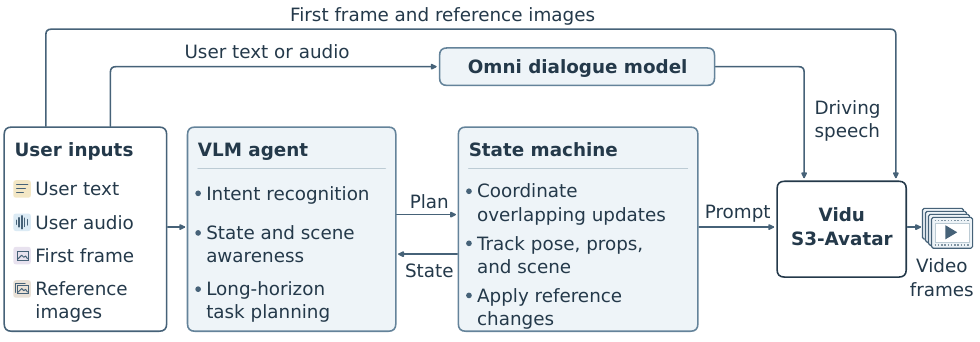}};
        \begin{scope}[blend mode=darken,rounded corners=3.6bp]
          \fill[agentModuleFill] (2,5) rectangle (80,103);
          \fill[agentModuleFill] (373,31) rectangle (435,77);
        \end{scope}
        \begin{scope}[draw=agentModuleEdge,line width=.75bp,rounded corners=3.6bp]
          \draw (2,5) rectangle (80,103);
          \draw (373,31) rectangle (435,77);
        \end{scope}
      \end{tikzpicture}%
    }
    \endgroup
    \caption{Agentic system for \oursa. The VLM agent sends its plan to the state
    machine and receives the current state in return. The video generator combines
    the visual prompt from the state machine with the speech generated by the Omni
    dialogue model, the first frame, and the active reference images.}
    \label{fig:agentic-s3-overview}
\end{figure}

As shown in Figure~\ref{fig:agentic-s3-overview}, the vision-language model
(VLM) agent groups language-based planning and vision-based analysis, reflecting broader efforts to couple visual understanding with generation~\citep{lyu2025understanding}. The planner receives user
text or transcribed speech, the current state, and descriptions of the opening
frame and optional reference images supplied by visual analysis. The Omni
dialogue model generates the character's spoken reply. The opening frame
initializes the session and serves as a persistent appearance reference
throughout the stream. For each video segment, the state machine combines the
plan with the character and scene details that still apply to produce a visual
prompt.

\begin{figure}[h!]
    \centering
    \includegraphics[width=\linewidth]{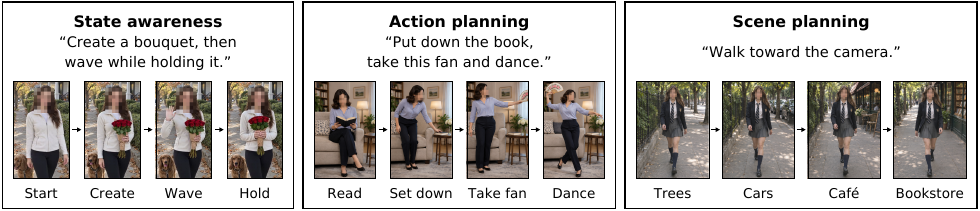}
    \caption{State and scene awareness and long-horizon task planning. The Vidu S3-Avatar video frames on the left show the character holding a bouquet in one hand and
    waving with the other. The generated storyboards show the actions for a fan
    dance (center) and the route of a walk along a sidewalk (right).}
    \label{fig:agentic-s3-cases}
\end{figure}

\subsubsection{VLM Agent}

\paragraph{Intent Recognition.}
Interpreting user intent is central to multimodal interaction~\citep{pan2026uubench}.
The VLM identifies whether the user is asking the character to act, the camera
to move, or a reference image to change. For example, asking the character to
walk toward the camera and asking the camera to move toward the character both
reduce the distance between them. The first requires the VLM to plan the
character's steps, while the second requires it to plan the camera motion. When
a request contains several instructions, the VLM identifies each intent before
planning the actions.

\paragraph{State and Scene Awareness.}
The VLM uses the character's pose, the props the character holds, and the scene
description supplied by the state machine to identify the objects involved in
a request and the starting conditions for the action. In
Figure~\ref{fig:agentic-s3-cases} (left), the character holds a bouquet in one
hand. To carry out the request to wave, the VLM assigns the wave to the free
hand so the character can continue holding the bouquet.

\paragraph{Long-Horizon Task Planning.}
When sequential planning is enabled, the planner breaks a multi-step request
into an ordered sequence of actions, adds transitions required by the initial
state, and schedules each step according to its planned duration. Each step's
intended endpoint provides context for the next segment. In
Figure~\ref{fig:agentic-s3-cases} (center), the user asks the
character to put down her book, pick up a fan, and dance. Because she starts
out reading on a sofa, the VLM schedules her to stand up before putting down
the book. The plan then has her bend to place the book on the table, pick up
the fan, and begin to dance. This planning also extends to the scene. In
Figure~\ref{fig:agentic-s3-cases} (right), the user asks only for the character
to walk toward the camera. The VLM plans a continuous route along one sidewalk,
past trees, parked cars, a caf\'e, and a bookstore.

\subsubsection{Omni Dialogue Model}

The Omni dialogue model takes text or speech from the user and generates the
character's spoken reply. Speech generation runs in parallel with the VLM's
planning of visual actions. For each video chunk, the avatar backbone uses
speech from the same time interval in Omni's reply to drive the character's lip movements.

\subsubsection{State Machine}

\paragraph{Coordinate Overlapping Updates.}
A single segment can involve a character action, a change in pose, and a change
to a reference image. The state machine uses the VLM's plan and the current
state to determine which updates apply only to the current segment and which
should be deferred to later segments. Action-hold windows specify the scheduled
duration of action prompts and guide transitions to subsequent action or
terminal-state prompts. These windows govern prompt scheduling; they do not
establish visual completion. The state machine also records planned changes
that should persist after the current action. A clap, for example, appears only
in the current action prompt. A plan to sit down records the seated pose as the
intended starting point for the next segment. A plan to pick up a cup records
its intended location in the character's hand. Subsequent prompts preserve the
locations of the other objects on the counter.

\paragraph{Track Pose, Props, and Scene.}
Across segments, the state machine tracks the character's planned pose, held
props, and their positions relative to nearby objects. The pose specifies how
the character should begin the next action. The record of held props describes
what the character is expected to hold and which hand is available for a new
action. The scene description locates objects for subsequent interactions. The
state machine supplies this information to the VLM for planning and carries the
relevant character and scene details into each segment's visual prompt. Planned
states describe intended outcomes, engine acknowledgements record accepted
control updates, and optional visual review supplies observations of the
generated video.

\paragraph{Apply Reference Changes.}
The state machine maintains the active reference images across video segments.
When the user requests a change, it schedules the reference update for the
affected segments. The controller keeps a pending selection separate from the
committed reference set. It commits the new selection only after the generator's
acknowledgement matches the pending update and its expected reference set. On
failure, the controller does not commit the target reference selection; stale
acknowledgements are ignored.

\section{Vidu S3-Editing}

\subsection{Data Preparation}
\label{sec:editing-data-preparation}


\begin{figure}[!t]
    \centering
    \includegraphics[width=\linewidth]{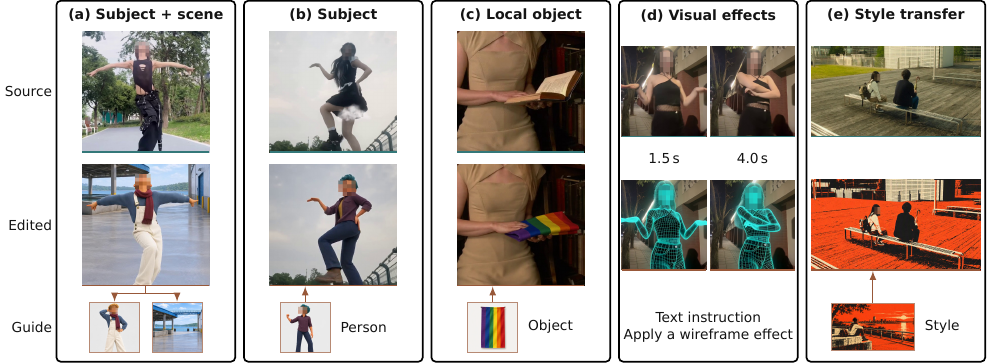}
    \caption{Synthesis of video pairs for five editing tasks. Each edited frame is
    directly below its source frame at the same instant. In (a), the
    subject and scene references are derived from the edited clip.
    Reference images guide subject replacement (b), local object editing
    (c) and style transfer (e). A text instruction specifies the wireframe
    effect in (d).}
    \label{fig:editing-data-preparation}
\end{figure}

\viduSTwo~\citep{zhang2026vidus2} used pairs of source and edited
videos for subject replacement, background replacement, virtual try-on,
and style transfer. \ourse uses the same paired format and adds local
editing and visual effects. Each pair aligns the source and edited
clips in time.

\paragraph{Data Sources.}
\label{par:editing-data-sources}
We reuse editing pairs from \viduSTwo and build new pairs from
talking head videos, scripted scenes, dance clips, animation, and
still images. We use clips of people turning or handling objects
to train clothing and handheld object edits that follow the
source motion. Dance clips provide examples for replacing the
subject and background together while preserving the original
motion and camera view. Animation broadens the range of visual
styles in the source videos. For some local edits and background
replacements, we build aligned video pairs from still images with
the same composition before and after editing.

We select visual references by task. Portraits specify the new subject,
empty scenes specify the new background, and images of garments or
objects specify the items to add or replace. For style transfer, we use
references with different subjects and settings to specify the target
rendering medium, palette, and texture. Text instructions can specify
visual effects or item removal.

\FloatBarrier
\paragraph{Source Screening and Task Pairing.}
\label{par:editing-preprocessing}
We screen source clips and pair optional visual references according to
each task's constraints. Figure~\ref{fig:editing-data-preparation} pairs each
source frame with the result of the requested edit at the same instant. For
handheld-object edits, we select clips where a held item or free hand is
clearly visible. For subject replacement, we record visible body
coverage and pair each clip with a distinct reference person. When
replacing the background, we match the target scene to the camera
viewpoint and ensure sufficient room for the source motion. Across
subject and background pipelines, we also apply
\texttt{SAM~3}~\citep{carion2025sam3} to check subject alignment and
discard pairs with large position or scale drift.

\paragraph{Subject and Background Replacement.}
\label{par:editing-subject-background}
\label{par:editing-synthesis}
For standalone subject replacement, we extract person masks with
\texttt{SAM~3}~\citep{carion2025sam3} and run
\texttt{SCAIL-2}~\citep{yan2026scail} to swap the character while
preserving source motion, background, and camera view
(Figure~\ref{fig:editing-data-preparation}b). For standalone background
replacement, we pair empty scene references with
\texttt{Bernini}~\citep{team2026bernini} and camera-animated edited
frames to change the environment without altering the subject. To
support combined edits, we also construct joint subject-and-background
pairs (Figure~\ref{fig:editing-data-preparation}a). An image editor
places the target subject into a clean scene at the source opening pose,
protected by \texttt{SAM~3} masks and checked for framing and ground
contact. Conditioned on this aligned composite, \texttt{SCAIL-2}
transfers the source motion, held props, timing, and audio into the new
scene. Because keeping the composite would leak the opening pose, we
discard it after quality filtering and create fresh training references:
one image redrawing the subject in a new pose, and an empty scene plate
with the subject, shadows, and reflections removed. 

\paragraph{Clothing and Local Editing.}
\label{par:editing-local}
Clothing and local edits modify garments, accessories, handheld objects,
or hairstyles while preserving the person's identity, motion, and scene.
Text alone specifies item removal, while reference images and text guide
addition or replacement. We use \texttt{Bernini}~\citep{team2026bernini}
to synthesize clothing and accessory edits, verifying that new items
follow body motion naturally without disturbing the rest of the outfit.
For handheld objects, direct V2V model editing often distorts hands when
object shape changes. We therefore edit a static source frame, verify
natural hand--object contact and grip, and animate the original and
edited frames along the same virtual camera path to obtain aligned video
pairs (Figure~\ref{fig:editing-data-preparation}c). For hairstyles,
portrait references contain another person's face and can cause identity
leakage. We first transfer only the target hair onto the source person over a plain background to guide full-clip V2V model editing.

\paragraph{Visual Effects and Style Transfer.}
\label{par:editing-effects-style}
For visual effects, text instructions specify full-shot appearance
changes---such as wireframe overlays, metallic surfaces, or
frost---while keeping motion timing intact
(Figure~\ref{fig:editing-data-preparation}d). Prompts enforce that each
effect stays active from the first frame to the last without fading in
or out, while allowing the material and lighting changes it requires. In
style transfer, a reference image defines the rendering medium, palette,
and texture, whereas the source video supplies all scene content and
motion (Figure~\ref{fig:editing-data-preparation}e). To prevent content
copying, we extract surface normals with
\texttt{NormalCrafter}~\citep{bin2025normalcrafter} to stylize the
opening source frame while preserving layout, then redraw it with a
different subject, pose, and scene in the same style. A VLM scores
content overlap across subject, objects, and scene, regenerating and
selecting the lowest-overlap reference before V2V models.

\paragraph{Unidirectional and Bidirectional Captioning.}
\label{par:editing-captioning}
Live streaming requires an editing instruction at request time, before
future frames or edited results exist. Offline pretraining, by contrast,
benefits from full descriptions of the completed edit. Following
\viduSTwo~\citep{zhang2026vidus2}, we generate both unidirectional and
bidirectional captions for every pair. For the unidirectional caption, a
VLM extracts task-relevant attributes from any visual reference and
combines them with the requested operation and edit scope.
For the bidirectional caption, the captioner
inspects the source clip, edited clip, and references together to
describe both the achieved edit and the preserved actions and camera
motion. 

\subsection{Method}
\label{sec:editing-method}

\begin{figure}[!t]
    \centering
    \includegraphics[width=\linewidth]{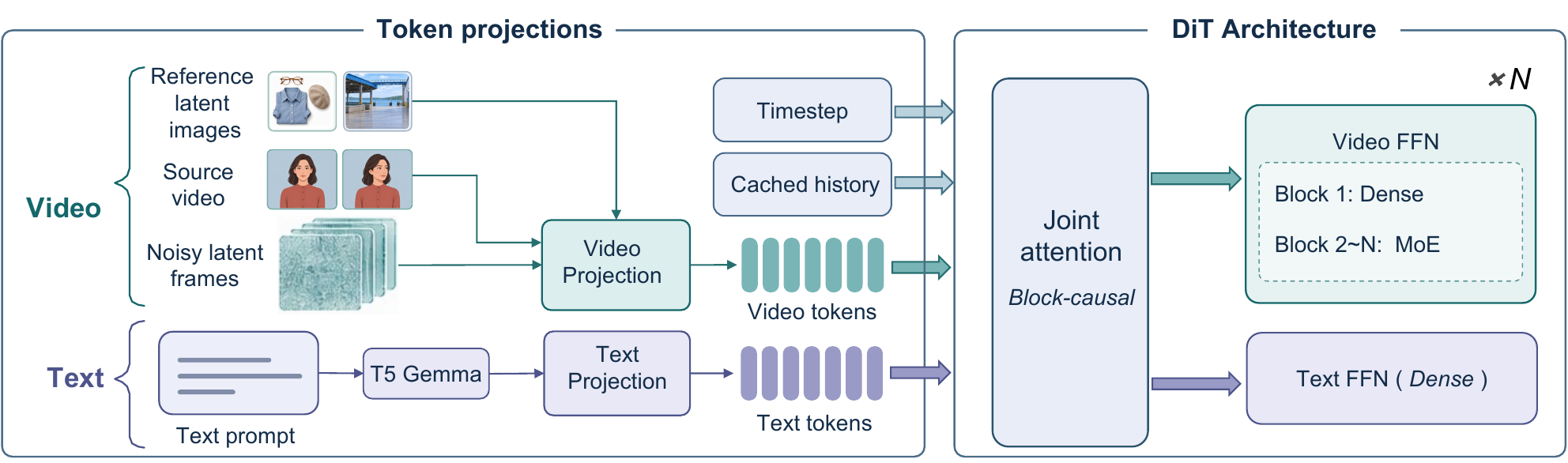}
    \caption{Streaming architecture of \ourse. The source video, optional
    reference images, and noisy target latents enter the video projection.
    The editing instruction follows a separate text pathway. The DiT
    combines the video and text streams through block-causal joint
    attention and receives the diffusion timestep and cached history.}
    \label{fig:s3-editing-architecture}
\end{figure}

\paragraph{Model Overview.}
\ourse adapts the DiT backbone of \oursa for streaming visual editing,
omitting audio conditioning. The model takes an incoming source-video stream,
an editing instruction, and optional visual references: the source video
supplies the content and motion to preserve, while the instruction and visual
references specify the intended edit.

Following the same temporal hierarchy as \oursa, streaming inference
generates one chunk at a time, while multiple consecutive chunks sharing a
single caption form a segment. Let $i=1,\ldots,M$ index the chunks of a video
clip. For chunk $i$, $\mathbf{s}^i$ denotes the source-video latents,
$\mathbf{c}_i$ the text editing condition of the corresponding segment, and
$t_i$ the diffusion timestep; the optional visual reference condition
$\mathbf{r}$ is shared across the clip. We write $\mathbf{x}_{t_i}^i$ for the
noisy target-video latents and $\hat{\mathbf{v}}^i$ for their predicted
velocity, using $1:M$ for the full clip sequence and
$\mathbf{t}=(t_1,\ldots,t_M)$ for the chunk timesteps. We denote the
bidirectional and autoregressive velocity predictors by
$f_{\theta}^{\mathrm{edit,bi}}$ and $f_{\theta}^{\mathrm{edit,ar}}$,
respectively. The temporal cache $\mathbf{h}_{<i}$ stores only history from
earlier edited chunks, while the autoregressive predictor receives the
source-video tokens aligned to the current chunk.

\FloatBarrier

\emph{In-context reference injection.}
External information can support visual understanding and generation~\citep{zheng2025retrieval}.
We place the source-video tokens and any visual reference tokens in the same
DiT context as the noisy target-video tokens, using in-context learning
(ICL)~\citep{brown2020language,ye2025unic,xiao2026joyai,xiao2025omnigen,mao2026omni}
so that the model can attend directly to the visual conditions. Multimodal
rotary positional embeddings (M-RoPE)~\citep{su2024roformer,wang2024qwen2vl,xiao2026joyai} distinguish the
visual streams while preserving the temporal correspondence between source
and target frames. Figure~\ref{fig:s3-editing-architecture} illustrates how
these inputs enter the streaming editing backbone.

\emph{Frame-aligned attention.}
Following \viduSTwo~\citep{zhang2026vidus2}, each target frame attends to
source-video tokens only at the corresponding time index, whereas the
optional visual references provide shared guidance across all target frames.
Frame alignment preserves the timing of the source motion while the model
applies the requested visual changes.

\paragraph{Bidirectional Video Editing Training.}
We train a single bidirectional model across the mixed editing tasks using
the paired source and edited clips from
Section~\ref{sec:editing-data-preparation}. The model predicts the
target-video velocities for all chunks in one pass as
\begin{equation}
    \hat{\mathbf{v}}^{1:M}
    = f_{\theta}^{\mathrm{edit,bi}}\!\left(
        \mathbf{x}_{\mathbf{t}}^{1:M}, \mathbf{t},
        \mathbf{s}^{1:M}, \mathbf{r}, \mathbf{c}_{1:M}
    \right).
    \label{eq:s3-editing-bidirectional}
\end{equation}
Target-video tokens use bidirectional attention across the clip while their
attention to the source stream remains frame aligned, and the predicted
velocities are supervised against the paired edited video.

\paragraph{Causal Streaming Training.}
We initialize the streaming editor from the bidirectional model and apply
block-causal temporal attention to the target stream. For each incoming
source chunk, the causal editor predicts the corresponding target velocity as
\begin{equation}
    \hat{\mathbf{v}}^i
    = f_{\theta}^{\mathrm{edit,ar}}\!\left(
        \mathbf{x}_{t_i}^i, t_i, \mathbf{s}^i,
        \mathbf{r}, \mathbf{c}_i, \mathbf{h}_{<i}
    \right),
    \label{eq:s3-editing-causal}
\end{equation}
with $\mathbf{h}_{<1} = \varnothing$ for the initial chunk, preserving
source-to-target frame correspondence within each chunk. As in
\oursa, we apply Self-Replay Forcing to train the editor on its own generated
history: the causal editor first generates an autoregressive editing rollout
with gradients disabled; we then re-noise the edited target latents and
replay them in a single differentiable block-causal pass conditioned on their
original frame-aligned source-video tokens. From the replayed velocity
predictions, we recover clean target-latent estimates, supervising them with
distribution matching distillation (DMD)~\citep{yin2024one,yin2024improved}
alongside a perceptual loss based on LPIPS~\citep{zhang2018unreasonable} and
DINOv2~\citep{oquab2023dinov2} applied to the decoded edited frames.

\paragraph{FastVS\textsuperscript{2}R-Editing.}
The editing refiner shares the learned latent upsampler and one-step DiT
architecture of FastVS\textsuperscript{2}R-Avatar, but uses video-only
conditioning. Each step refines one new video latent frame at the target
resolution before passing it to the streaming VAE decoder, which retains its
temporal state across windows. When a preceding refinement window is
available, the VAE encoder re-encodes its last refined RGB frame as the clean
HR reference for the current window.

\subsection{Inference Infrastructure}
\label{sec:s3-editing-infrastructure}

\ourse reuses the quantization, kernel fusion, and tensor parallelism strategies described for \oursa in Section~\ref{sec:s3-avatar-infrastructure}. Given a source video, reference images, and a caption, the model generates only video frames and preserves the source audio. Compared with \oursa, \ourse uses fewer denoising steps and processes fewer frames per chunk. Fixed costs such as kernel launches and scheduling therefore account for a larger share of per-chunk latency. To reduce this overhead, we use a whole-network CUDA Graph.

\paragraph{Whole-Network Execution Graph.}
Each resolution preset sets an upper bound on the number of tokens per video frame and per reference image. The number of reference images and the caption length are also bounded. At initialization, we preallocate input buffers to accommodate these limits and capture a whole-network CUDA Graph. At runtime, we write the valid data at the start of each buffer, and the attention kernels use the recorded sequence lengths to process only valid tokens. This allows inputs with different spatial dimensions, reference image counts, and caption lengths to share a single graph within the same resolution preset. Once the history KV window is full, a single graph replay executes the computation for an entire chunk.

\section{Vidu S3-Game}
\label{sec:s3-game}

\subsection{Data Preparation}
\label{sec:game-data-preparation}

Training \oursg requires time-aligned pairs of low-fidelity RGB
gameplay and high-fidelity target videos, each conditioned on a style
reference. We build this dataset through two complementary routes and
decoupled style pairing.

\begin{figure}[h!]
    \centering
    \includegraphics[width=\linewidth]{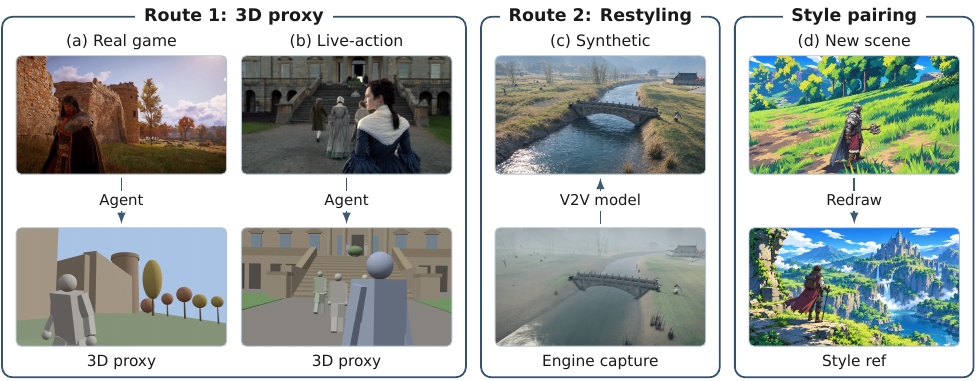}
    \caption{Data preparation for \oursg.
    Route~1 reconstructs coarse 3D proxies from (a)~real 3D games and (b)~live-action film via vision experts and a coding agent;
    Route~2~(c) captures synthetic worlds offline and restyles them via image and V2V models;
    (d)~each pair conditions on a visually filtered, different-scene style reference.}
    \label{fig:game-data-preparation}
\end{figure}

\paragraph{Data Sources.}
\label{par:game-data-sources}
As shown in Figure~\ref{fig:game-data-preparation}, our data combines
real footage with synthetic 3D worlds. From commercial 3D games, we
collect continuous, HUD-free clips spanning exploration, urban,
natural, and combat scenes. From live-action film and television, we
sample deduplicated, subtitle-free single shots covering diverse
framing, lighting, and multi-person scenes. To complement real footage,
coding agents also generate diverse executable 3D worlds.

\paragraph{Proxy Reconstruction from Real Footage.}
\label{par:game-proxy-reconstruction}
Route~1 turns real footage into paired training data by reconstructing
a coarse 3D proxy for each clip. Pretrained vision and geometry
experts~\citep{wang2026vggtomega,kong2026moge3,carion2025sam3,shen2024gvhmr}
extract depth, metric scale, instance tracks, and 3D character motion.
Game clips directly reuse recorded camera poses and engine metadata,
whereas film and television clips rely solely on these experts to
estimate camera trajectories and scene geometry from RGB frames. A
coding agent then builds a coarse low-poly 3D scene, renders it along
the locked camera path, and iteratively refines its layout and motion.
Finally, we discard misaligned pairs, keeping the 3D proxy as input and
the original clip as target.

\paragraph{Native Capture and Video Restyling.}
\label{par:game-native-capture}
Route~2 creates paired training data directly from these synthetic 3D
worlds. We record low-fidelity clips offline along planned camera paths
checked for clearance and visibility, and filter out obstructed or
empty views using near-camera depth, contrast, and edge density. An
image editor then restyles the first frame, guiding a V2V model to
synthesize a higher-fidelity target video that preserves the original
layout and camera motion.

\paragraph{Style Reference Pairing.}
\label{par:game-style-reference}
Each training clip also takes a single style reference image. To
prevent the renderer from copying layout or character identity from
target frames, we redraw a target frame as a different scene in the
same visual style and filter out low-quality candidates. The renderer
thus learns geometry, motion, and clothing colors from the gameplay
frames, while drawing fine textures and lighting from the style
reference.

\subsection{Method}

\begin{figure}[h!]
    \centering
    \includegraphics[width=\linewidth]{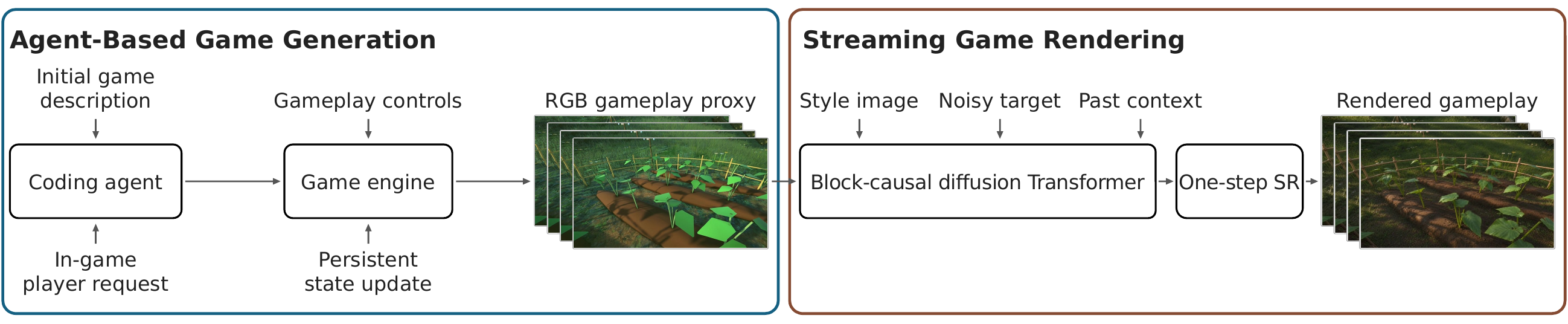}
    \caption{Overview of \oursg.
    The coding agent creates and updates the game logic.
    The engine renders low-fidelity RGB frames, which guide the streaming
    renderer together with a separate style reference image.}
    \label{fig:s3-game-architecture}
\end{figure}

\begin{figure}[h!]
    \centering
    \includegraphics[width=\linewidth]{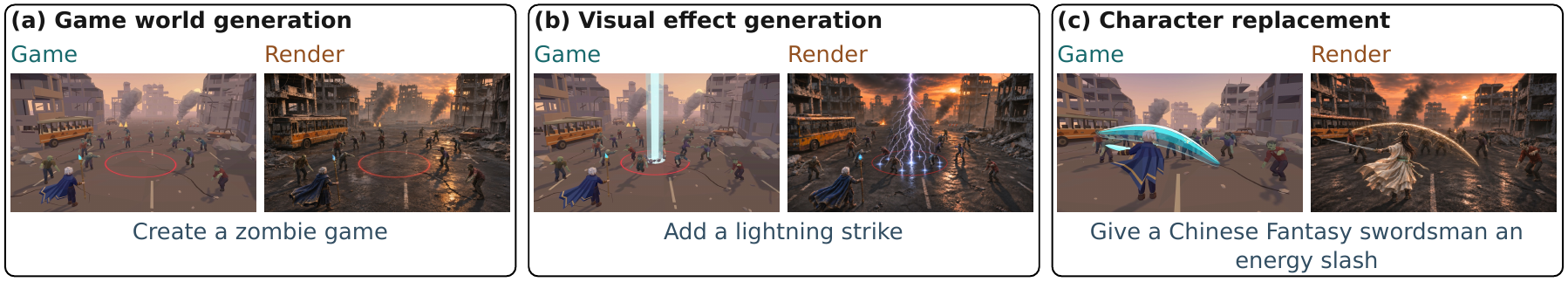}
    \caption{Low-fidelity RGB gameplay proxies (\textit{Game}) paired with
    stylized renders (\textit{Render}) in \oursg. In each pair, the left frame
    shows the native game output and the right frame shows the rendered
    result.}
    \label{fig:game-rendering-examples}
\end{figure}

\paragraph{Model Overview.}
Figure~\ref{fig:s3-game-architecture} shows the two stages of \oursg{}:
agent-based game generation and streaming game rendering.
The coding agent turns a game description into a playable game.
The engine executes the generated code and renders low-fidelity RGB frames
during play. A video renderer with the same diffusion Transformer
architecture as \ourse{} uses these frames and a separate style reference
image to generate the video shown to the player. Figure~\ref{fig:game-rendering-examples}
illustrates three rendering applications using frames from a native
gameplay recording.

\paragraph{Agent-Based Game Generation.}
Conventional games define story branches, character rosters, and gameplay
rules before play begins. In \oursg, a coding agent initializes the playable
scene and core rules from the game description, and a dedicated multi-agent
system maintains the persistent world state and evolves the game during play.
As the session runs, the runtime records player actions, dialogue history,
and world-state transitions. At key event milestones or upon player-initiated
interactions, three specialized agents collaborate to author upcoming plot
stages and characters from recent player behavior, enact non-player
characters, and refine the executable game code.

\emph{Behavior-driven plot and character authoring.}
At event milestones or upon player requests, a narrative agent distills the
recorded gameplay trace into a summary of recent player behavior and intent.
Conditioned on this summary and the persistent world state, the agent writes
the next plot stage, updating active objectives, resolving prior choices, and
scheduling upcoming events. When the plot calls for new cast members, the
agent also creates their character profiles and storylines, defining
identity, personality, motivations, relationships, and entrance triggers
alongside simplified 3D geometry and base outfit colors for consistent visual
instantiation in the engine.

\emph{Character role-playing.}
During live encounters, a role-playing agent drives non-player characters
(NPCs) using their authored profiles, active storyline context, and memory
of prior interactions with the player. Rather than selecting from fixed
dialogue trees, the agent generates contextual dialogue and in-character
decisions, such as sharing clues, negotiating terms, or shifting from neutral
to hostile in response to player actions. Encounter outcomes write back to
the persistent world state, updating character attitudes and informing
subsequent behavior summaries.

\emph{Executable game-code refinement.}
Rather than implementing every possible subsystem upfront, \oursg
progressively completes and refines the game codebase as play unfolds. When
new plot stages, characters, or role-play outcomes demand logic absent from
the current build, a coding agent translates these requirements into
incremental patches to the executable game code. These updates spawn
configured 3D character entities, add gameplay mechanics and interactive
objects, script NPC routines such as patrol routes or quest triggers, and
resolve state or logic inconsistencies. The runtime applies code patches in
place without resetting the session and retains the revised logic and
persistent world state across scenes, carrying each change forward to shape
later events and available actions.

\paragraph{RGB Gameplay Proxies.}
Prior work uses depth maps, semantic segmentation maps, or renderings of
simplified 3D geometry to pass scene layout and motion from the game engine
to the video renderer. Reference images and text guide the rendered
appearance~\citep{chen2026codeworldmodelcoding,streamrenderh3_2026,fang2026solarrenderer,wang2026codeworldmodel20,wang2026contextrenderer}.
Depth maps describe the distance to visible surfaces, leaving clothing
color and material unspecified. Semantic segmentation labels pixels by
object class, so two characters wearing different outfits can share the
same label. During live play, players may encounter characters who are
absent from the initial reference image. The renderer then has little
information about what those characters are wearing.

In \oursg, the engine renders simple 3D models from the current gameplay
camera. The resulting RGB frames capture scene layout, character motion,
and camera movement. These frames also show the basic shapes and colors of
each character's clothes, including those of characters who enter during
play. The video renderer adds fine textures and lighting. A separate
reference image sets the overall visual style and can depict a different
scene from the gameplay.

\paragraph{Streaming Game Rendering.}
Our renderer uses the same diffusion Transformer architecture as \ourse.
The low-fidelity gameplay video provides the scene layout, character motion, and camera trajectory.
A separate reference image provides the visual style and can depict a different scene.
The model processes the gameplay, reference, and noisy target tokens together.
M-RoPE distinguishes the three inputs, and frame-aligned attention links each target frame to its corresponding gameplay frame.

We follow the training procedure of \ourse.
We first train a bidirectional renderer on paired low- and high-fidelity gameplay clips.
We then use its weights to initialize a block-causal renderer and train it with Self-Replay Forcing.
At inference, the renderer generates one chunk at a time.
For chunk $i$, it predicts the target velocity as
\begin{equation}
    \hat{\mathbf{v}}^i
    = f_{\theta}^{\mathrm{game,ar}}\!\left(
        \mathbf{x}_{t_i}^i, t_i, \mathbf{s}^i,
        \mathbf{r}_{\mathrm{style}}, \mathbf{h}_{<i}
    \right),
    \label{eq:s3-game-renderer}
\end{equation}
where $\mathbf{s}^i$ encodes the current gameplay chunk,
$\mathbf{r}_{\mathrm{style}}$ encodes the style image shared across all chunks,
and $\mathbf{h}_{<i}$ is the cached context from earlier chunks (with
$\mathbf{h}_{<1} = \varnothing$ for the initial chunk).

\subsection{Inference Infrastructure}

The \oursg renderer reuses the diffusion Transformer and streaming inference implementation of \ourse, with identical inference optimizations.
At inference, the two models differ mainly in their conditioning inputs.
The game renderer takes low-fidelity RGB frames from the engine as its source video.
A single, separate reference image sets the visual style for all gameplay chunks.
We refer to Section~\ref{sec:s3-editing-infrastructure} for the details and do not repeat them here.

\section{Real-Time Spatial Video Generation, Editing, and Gaming}
\label{sec:stereoscopic-video}


\oursa and \ourse retain the streaming stereo pipelines introduced in
\viduSTwo~\citep{zhang2026vidus2}. In addition, \oursg extends the series
to VR gameplay with head tracking. Its streaming renderer jointly processes the
left- and right-eye RGB frames produced by the game engine.

\paragraph{Spatial Video Generation.}
\oursa generates a monocular video stream. The conversion stage estimates
and temporally stabilizes depth, maps it to horizontal disparity, and
warps each frame from the center view to synthesize the two eye views.
Lightweight hole filling covers regions revealed by the warping.
\begin{figure}[h!]
    \centering
    \includegraphics[width=\linewidth]{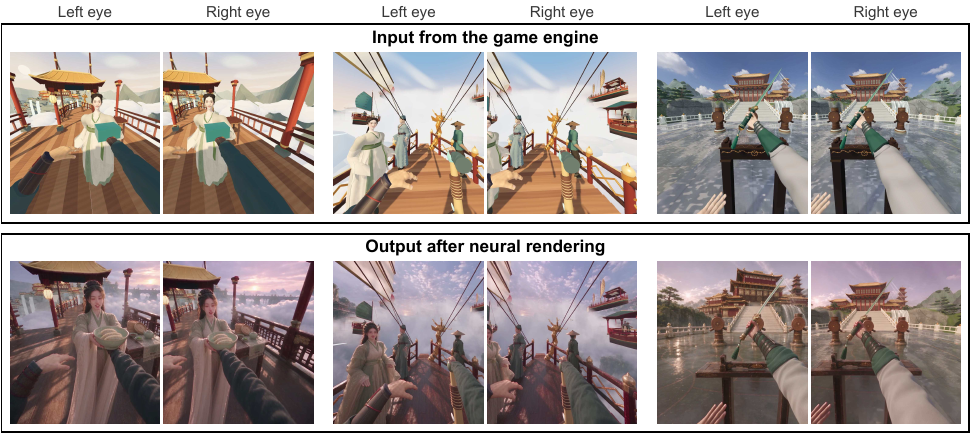}
    \caption{Stereoscopic gameplay in \oursg{}. Each scene occupies two
    columns, one per eye. The top row shows low-fidelity RGB frames from the
    game engine. The streaming neural renderer processes each stereo pair
    jointly to produce the views in the bottom row. From left to right, the player
    accepts a bowl, travels by boat through a cloud harbor, and practices
    with a sword in a courtyard.}
    \label{fig:spatial-gaming-stereo}
\end{figure}

\paragraph{Spatial Video Editing.}
For monocular input, \ourse edits the stream before stereo conversion.
For stereoscopic input, we concatenate the left and right views
horizontally and edit them in a single pass. Both views share the same
text instruction and any visual references.

\paragraph{Spatial Gaming.}
An LLM-based coding agent translates a natural-language game specification
into executable code that defines the 3D environment, game rules, and
player interactions. When the player turns their head in VR, the game
engine updates the camera orientation and renders synchronized
low-fidelity RGB frames for the left and right eyes.
We concatenate each stereo pair horizontally and pass the
combined stream to the \oursg streaming renderer described in
Section~\ref{sec:s3-game}. The renderer processes both views in a
single pass with a shared style reference image
(Figure~\ref{fig:spatial-gaming-stereo}).

\section{Experiments}
\label{sec:experiments}
\begingroup
\newsavebox{\ExpTableMeasure}
\newlength{\ExpPublicMetricWidth}
\definecolor{S3TableHighlight}{HTML}{EAF3FC}
\definecolor{S3TableHeader}{HTML}{F3F6FA}
\emergencystretch=2em
\widowpenalty=10000
\clubpenalty=10000
\renewcommand{\topfraction}{0.96}
\renewcommand{\bottomfraction}{0.96}
\renewcommand{\textfraction}{0.04}
\renewcommand{\floatpagefraction}{0.65}
\setcounter{topnumber}{4}
\setcounter{bottomnumber}{4}
\setcounter{totalnumber}{8}
\setlength{\floatsep}{10pt plus 2pt minus 2pt}
\setlength{\intextsep}{7pt plus 2pt minus 2pt}
\captionsetup[figure]{skip=3pt}
\setlength{\textfloatsep}{12pt plus 2pt minus 2pt}
\makeatletter
\setlength{\@fptop}{0pt}
\setlength{\@fpsep}{12pt}
\setlength{\@fpbot}{0pt plus 1fil}
\makeatother

We evaluate the Vidu S3 family across streaming avatar generation, streaming video editing, and code-driven gaming. Recent benchmarks examine task execution, long-term consistency, and responsiveness in interactive and streaming audio-video generation~\cite{team2026streameval,liu2026streamavbench}. Our evaluation combines public benchmarks with S3-Bench (Figure~\ref{fig:exp-s3-bench-hierarchy}), a 500-case in-house suite partitioned into S3-Bench-Avatar (147 cases), S3-Bench-Editing (229 cases), and S3-Bench-Game (124 cases, comprising 89 rendering and 35 world-model cases).

\begin{figure}[!htbp]
\centering
\includegraphics[width=\linewidth]{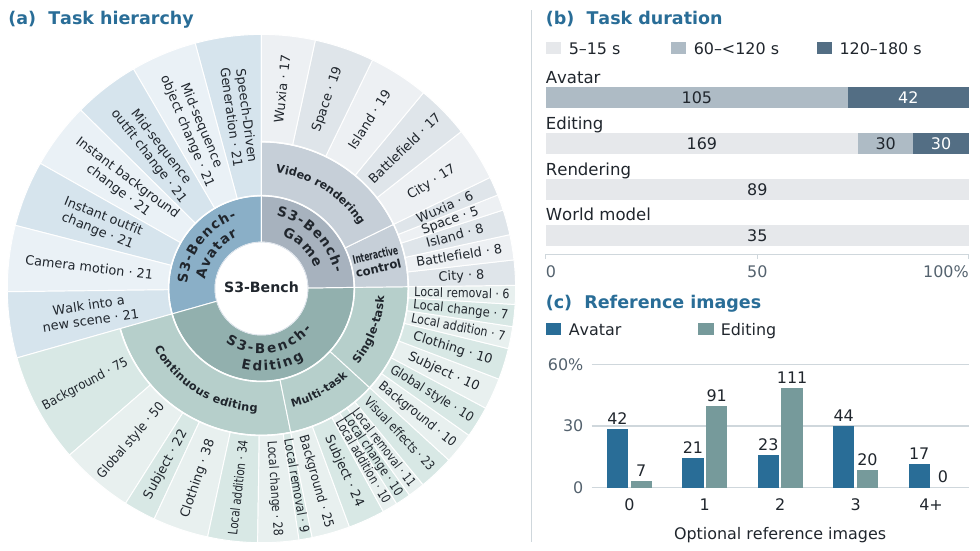}
\caption{\textbf{Overview and input statistics of S3-Bench.} (a) Task hierarchy for 500 cases: Avatar (147), Editing (229), and Game (124; 89 rendering and 35 world-model cases, shown as Interactive control). Editing outer sectors show task-tag frequencies. (b) Task-duration distributions, normalized within each track; rendering and world-model tasks last 5 s and 10 s, respectively. (c) Available optional reference-image counts for Avatar and Editing, excluding the initial Avatar character image; bar heights are normalized within each suite. Annotations in (b,c) are case counts.}
\label{fig:exp-s3-bench-hierarchy}
\end{figure}

\subsection{Experimental Setup}
\label{sec:exp-setup}

\subsubsection{Tasks and Benchmarks}
\label{sec:exp-tasks}

\paragraph{Public Benchmarks.}
For streaming avatar generation, we evaluate on the single-person subset of MoChaBench~\cite{wei2025mocha} (142 paired cases for SyncNet evaluation and 152 cases for the THEval metric suite), HOIVG-Bench~\cite{zhou2026omnishow}, and GroundedInter~\cite{zhang2026making} (Table~\ref{tab:exp-avatar-public}). For streaming video editing, we evaluate on RefVIE-Bench~\cite{lin2026kiwiedit} (120 cases: 80 subject replacement and 40 background replacement) and TryAny-Bench~\cite{xia2026omnitryon} (Table~\ref{tab:exp-editing-public}), as well as Sparkle~\cite{zeng2026sparkle} for instruction-guided video background replacement (Table~\ref{tab:exp-editing-sparkle}).

\paragraph{S3-Bench-Avatar.}
S3-Bench-Avatar evaluates functional coverage and capability boundaries in multi-reference, time-segmented streaming avatar generation across 147 cases distributed evenly over seven tasks (21 cases each): Speech-Driven Generation, mid-stream object changes, instantaneous clothing changes, instantaneous background replacement, mid-stream clothing changes, camera motion, and walking into a new background. Each case pairs an initial character image and driving speech with time-segmented control prompts over 60 s and 120 s streaming horizons; reference-guided tasks include 1--8 optional visual references specifying target objects, garments, accessories, or scenes.

\paragraph{S3-Bench-Editing.}
S3-Bench-Editing is a 229-case benchmark for reference-guided and instruction-guided streaming video editing across six core capabilities: clothing changes, style transfer, background replacement, subject replacement, local editing (addition, removal, and modification), and visual effects, spanning eight fine-grained tags with 169 multi-tag cases (73.8\%). Each case pairs a streamed source video with editing instructions across short (5--15 s) and long (60--180 s) horizons; 222 cases provide 1--3 optional visual references, while 7 cases provide no reference images. For automatic evaluation, we report the full 229-case set and a short-video subset excluding cases over 60 s (Table~\ref{tab:exp-editing-inhouse}). These cases cover simultaneous edit compositions and timestamped sequential edits, where each timed update must preserve active earlier edits, temporal coherence, and non-target content.

\paragraph{S3-Bench-Game.}
S3-Bench-Game comprises 124 cases sampled from five 3D game environments (city, battlefield, island, space, and wuxia) across two tracks for code-driven gaming: an 89-case rendering track (5 s each) that pairs low-fidelity RGB gameplay with a style reference image and proxy control signals, and a 35-case world-model generation track (10 s each) that pairs aligned opening views and style reference images across seven visual styles with synchronized engine control trajectories (keyboard inputs, 3D character coordinates, and camera poses).

\paragraph{Benchmark Input Coverage.}
Figure~\ref{fig:exp-s3-bench-hierarchy}(a) organizes S3-Bench by task, while panels (b,c) characterize its temporal span and available visual conditioning. Avatar cases span 60 s and 120 s, and 26.2\% of Editing cases fall in the 60--180 s range, whereas the Game tracks use fixed 5 s and 10 s protocols. Excluding the initial Avatar character image, 57.1\% of Avatar cases and 57.2\% of Editing cases provide at least two optional reference images. This distribution supports the evaluation of sustained temporal consistency and adherence to multiple visual conditions.

\subsubsection{Baselines}
\label{sec:exp-baselines}

On S3-Bench-Avatar (Table~\ref{tab:exp-avatar-inhouse}), we compare Vidu S3-Avatar against six avatar baselines: Vidu S2-Avatar~\cite{zhang2026vidus2}, LTX-2~\cite{hacohen2026ltx2efficientjointaudiovisual}, PixVerse R2 Persona~\cite{pixverse2026r2}, LongCat-Video-Avatar 1.6~\cite{meituan2026longcatavatar16}, AptAvatar~\cite{zhang2026aptavatar}, and TaoMate-R1~\cite{gan2026taomater1}. On public avatar benchmarks (Table~\ref{tab:exp-avatar-public}), we compare Vidu S3-Avatar with measured TaoMate-R1 on HOIVG (left column group), and with LongCat-Video-Avatar 1.6, AptAvatar, and TaoMate-R1 (evaluated with self-generated speech) on GroundedInter (right column group). On S3-Bench-Editing (Table~\ref{tab:exp-editing-inhouse}), we compare Vidu S3-Editing with XMAX X2.1, Decart Lucy 2.6, SANA-Streaming~\cite{zhao2026sanastreaming}, and EdenLive, supplying composite reference images or text-only prompts when a baseline does not accept multiple visual references. For Decart Lucy 2.6, multiple visual references are combined into a single composite image. For multi-reference cases, XMAX X2.1 and EdenLive receive a single composite image with numbered references. SANA-Streaming receives the source video and text instructions without visual references. For cases without visual references, EdenLive receives the source video, text instructions, and the first frame of the source video as its reference image. On public editing benchmarks, we compare Vidu S3-Editing with JoyAI-Video-Edit and SVEET on RefVIE-Bench (Table~\ref{tab:exp-editing-public}, left column group); with JoyAI-Video-Edit, LiveEdit~\cite{wang2026liveedit}, StreamEdit (Self-Forcing), SVEET, and SANA-Streaming 2B on TryAny-Bench (Table~\ref{tab:exp-editing-public}, right column group); and with JoyAI-Video-Edit, LiveEdit, SANA-Streaming 2B, StreamEdit (Self-Forcing), and StreamDiffusionV2~\cite{feng2025streamdiffusionv2} on Sparkle (Table~\ref{tab:exp-editing-sparkle}).

\subsubsection{Metrics and Evaluation Protocols}
\label{sec:exp-protocols}

\paragraph{Public-Benchmark Metrics and Protocols.}
Each public benchmark is evaluated under its native metrics and scales. On MoChaBench, we evaluate SyncNet confidence (Sync-C $\uparrow$) and feature distance (Sync-D $\downarrow$) on the 142 cases in the 152-case single-person subset for which both the generated and reference videos have a detected face and no scoring error. For THEval, we average each base metric over its finite outputs separately for Vidu S3-Avatar ($a_m$) and the reference videos ($r_m$), normalize each metric as $s_m = 1 - |a_m-r_m|/|r_m|$, and report the unweighted mean of the eight normalized scores as Overall. In Table~\ref{tab:exp-avatar-public}, HOIVG (left column group) reports text alignment (TA), visual quality (VQ), motion quality (MQ), face similarity (FaceSim), aesthetic quality (AES), VBench image quality assessment (IQA), Sync-C $\uparrow$, and Sync-D $\downarrow$; GroundedInter (right column group) reports text alignment (CLIP\_text), audio--visual synchronization confidence (Sync\_conf), and gemini-4-argon step completion (Step and Full-step). In Table~\ref{tab:exp-editing-public}, RefVIE-Bench (left column group) uses gemini-3.8-flash full-video scoring (1--5 scale) under the benchmark rubric across Subject (Subj.), Background (Backg.), and Overall. TryAny-Bench (right column group) uses gemini-3.8-flash scoring (out of 10) across nine equal-weight dimensions---visual fidelity (VF), action synchronization (AS), environmental stability (ES), object integrity (OI), material fidelity (MF), size naturalness (SN), temporal stability (TS), anatomical integrity (AI), and dynamic plausibility (DP)---together with their unweighted arithmetic mean, reported as Overall.

\paragraph{Sparkle Background-Replacement Evaluation.}
Sparkle evaluates instruction-guided background changes across location, season, time, and style. We score the full source and edited videos with gemini-3.8-flash under the benchmark rubric on a 1--5 scale across six criteria: instruction compliance (IC), overall visual quality (OVQ), foreground integrity (FI), foreground motion consistency (FMC), background dynamics (BD), and background visual quality (BVQ). Each criterion is averaged within each category and then weighted equally across the four categories; Overall is the mean of the six criteria under the same \mbox{category-balanced aggregation}.

\paragraph{S3-Bench-Avatar Evaluation Protocol.}
On S3-Bench-Avatar (Table~\ref{tab:exp-avatar-inhouse}), Speech-Driven Generation is evaluated with gemini-3.8-flash and the six interactive tasks with gemini-4-argon. We report the per-task Overall score (1--5) alongside seven dimension metrics: visual quality (VQ, 1--5), identity consistency (ID, 1--5), reference fidelity (Ref., 1--5, marked N/A for tasks without optional visual references), temporal stability (Stab., 0--1), instruction following (Follow., 0--1), non-target preservation (Pres., 0--1), and continuity (Cont., 0--1). Overall is the equal-weight mean of the applicable dimension scores on a common 1--5 scale: each 0--1 score $x$ is mapped to $1+4x$, and dimensions marked N/A are excluded. We also compute SyncNet confidence, DINOv2 input--output cosine similarity, and valid sampling coverage as separate auxiliary diagnostics.

\paragraph{S3-Bench-Editing Evaluation Protocol.}
S3-Bench-Editing is scored with gemini-4-argon over the temporal intersection of the source and output videos across five 1--5 dimensions (Table~\ref{tab:exp-editing-inhouse}): edit fulfillment ($E$), reference adherence ($R$), source preservation ($P$), temporal stability ($T$), and visual quality ($Q$). Per-case totals use relative weights $E:R:P:T:Q = 30:15:20:10:10$ normalized over the applicable dimensions ($R$ is omitted for cases without optional visual references), and the benchmark Overall score is the unweighted mean across cases. We also report DOVER++ perceptual quality scores (0--1 scale) on full output videos as a separate diagnostic study.

\paragraph{S3-Bench-Game Evaluation Protocol.}
S3-Bench-Game uses human pairwise preference evaluation comparing each baseline directly against Vidu S3-Game across five independently rated dimensions (Table~\ref{tab:exp-game-inhouse}): video quality (VQ), motion quality (MQ), first-frame consistency, temporal consistency, and Overall preference. Motion quality measures the perceived naturalness and coherence of movement in the generated video.

For each pairwise comparison in S3-Bench-Game, raters record baseline-preferred ($G$), tie ($S$), or Vidu S3-Game-preferred ($B$) outcomes. Table~\ref{tab:exp-game-inhouse} reports the unadjusted percentages for these outcomes in the order Vidu S3-Game preferred, tie, and baseline preferred. To compute a tie-adjusted rate for each model, we split tied votes equally between the two models and use the original counts in the denominator.
\begin{equation}
\begin{aligned}
P_{\mathrm{baseline}} &= \frac{G + \tfrac{1}{2}S}{G+S+B}, \\
P_{\mathrm{S3}} &= \frac{B + \tfrac{1}{2}S}{G+S+B} = 1-P_{\mathrm{baseline}}.
\end{aligned}
\label{eq:exp-gsb}
\end{equation}
A tie-adjusted rate above $0.5$ indicates a net preference for that model, and a rate of $0.5$ indicates no net preference.

\paragraph{Human Pairwise Preference Evaluation Across S3-Bench.}
We conduct human pairwise preference evaluations across S3-Bench-Avatar, S3-Bench-Editing, and S3-Bench-Game using anonymized model outputs with randomized presentation positions within each paired comparison, rated by evaluators with relevant domain expertise. The human-evaluation protocol includes spot checks and quality control. Percentages are computed from the final outcome for each case and criterion. In each comparison, raters compare Vidu S3 against a baseline and record Vidu S3-preferred ($B$), tie ($S$), or baseline-preferred ($G$) outcomes separately for Overall preference and task-specific criteria; we report direct outcome percentages ($B/N$, $S/N$, and $G/N$, where $N = G + S + B$). The avatar preference study covers four task groups: camera motion (21 cases), mid-sequence changes (63 cases), instantaneous changes (42 cases), and Speech-Driven Generation (21 cases per baseline). S3-Bench-Editing evaluates 161 available cases against Decart Lucy 2.6 and 229 cases against XMAX X2.1, SANA-Streaming, and EdenLive.

\FloatBarrier

\subsection{Streaming Avatar Generation}
\label{sec:exp-avatar}

\begin{table}[!htbp]
\centering
\caption{Evaluation on S3-Bench-Avatar across seven tasks. Judge assignments and scoring protocols are described in Section~\ref{sec:exp-protocols}. Visual quality (VQ), identity consistency (ID), reference fidelity (Ref.), and per-task Overall are scored on a 1--5 scale; temporal stability (Stab.), instruction following (Follow.), non-target preservation (Pres.), and continuity (Cont.) are measured on a 0--1 scale. N/A indicates tasks without optional visual references. Higher values are better; bold and underline mark the best and second-best results within each task and column (including ties at displayed precision).}
\label{tab:exp-avatar-inhouse}
\setlength{\tabcolsep}{3pt}
\renewcommand{\arraystretch}{1.22}
\def\ExpTableBody{
\toprule
\rowcolor{S3TableHeader}
\textbf{Model} & \textbf{VQ} & \textbf{ID} & \textbf{Ref.} & \textbf{Stab.} & \textbf{Follow.} & \textbf{Pres.} & \textbf{Cont.} & \textbf{Overall} \\
\midrule
\multicolumn{9}{l}{\textit{Speech-Driven Generation}} \\
Vidu S2-Avatar & 4.528 & 3.925 & N/A & \underline{0.998} & \underline{0.748} & 0.907 & \underline{0.951} & \underline{4.478} \\
LTX-2 & 3.734 & 3.691 & N/A & 0.822 & 0.215 & 0.616 & 0.741 & 3.501 \\
PixVerse R2 Persona & \underline{4.729} & 3.937 & N/A & 0.959 & 0.196 & 0.794 & 0.615 & 3.820 \\
LongCat-Video-Avatar 1.6 & 4.278 & \textbf{4.004} & N/A & 0.996 & 0.311 & 0.929 & 0.863 & 4.112 \\
AptAvatar & 4.532 & 3.988 & N/A & 0.988 & 0.370 & 0.931 & 0.850 & 4.179 \\
TaoMate-R1 & 4.496 & 3.986 & N/A & 0.982 & 0.426 & \textbf{0.978} & 0.875 & 4.255 \\
\rowcolor{S3TableHighlight}
\textbf{Vidu S3-Avatar} & \textbf{4.784} & \underline{4.002} & N/A & \textbf{1.000} & \textbf{0.773} & \underline{0.946} & \textbf{0.985} & \textbf{4.601} \\
\midrule
\multicolumn{9}{l}{\textit{Mid-stream object changes}} \\
Vidu S2-Avatar & 3.38 & 3.43 & \underline{2.82} & \underline{0.569} & \underline{0.439} & 0.758 & \underline{0.395} & \underline{3.182} \\
TaoMate-R1 & \underline{3.44} & \textbf{3.84} & 2.53 & 0.419 & 0.097 & \underline{0.786} & 0.035 & 2.737 \\
\rowcolor{S3TableHighlight}
\textbf{Vidu S3-Avatar} & \textbf{3.77} & \underline{3.60} & \textbf{3.18} & \textbf{0.655} & \textbf{0.467} & \textbf{0.892} & \textbf{0.489} & \textbf{3.509} \\
\midrule
\multicolumn{9}{l}{\textit{Instantaneous clothing changes}} \\
Vidu S2-Avatar & 3.75 & 3.28 & \underline{2.53} & \underline{0.772} & \underline{0.506} & 0.296 & \underline{0.443} & \underline{3.090} \\
TaoMate-R1 & \textbf{4.34} & \underline{3.80} & 2.47 & 0.679 & 0.163 & \underline{0.354} & 0.046 & 2.797 \\
\rowcolor{S3TableHighlight}
\textbf{Vidu S3-Avatar} & \underline{4.28} & \textbf{3.82} & \textbf{3.51} & \textbf{0.933} & \textbf{0.703} & \textbf{0.702} & \textbf{0.563} & \textbf{3.888} \\
\midrule
\multicolumn{9}{l}{\textit{Instantaneous background replacement}} \\
Vidu S2-Avatar & 3.53 & 3.17 & \underline{2.26} & 0.683 & \underline{0.183} & 0.329 & \underline{0.375} & 2.749 \\
TaoMate-R1 & \textbf{4.33} & \textbf{3.77} & 2.20 & \underline{0.829} & 0.119 & \underline{0.393} & 0.061 & \underline{2.844} \\
\rowcolor{S3TableHighlight}
\textbf{Vidu S3-Avatar} & \underline{4.10} & \underline{3.62} & \textbf{3.70} & \textbf{0.883} & \textbf{0.496} & \textbf{0.724} & \textbf{0.606} & \textbf{3.751} \\
\midrule
\multicolumn{9}{l}{\textit{Mid-stream clothing changes}} \\
Vidu S2-Avatar & 3.10 & 3.27 & \underline{2.79} & \underline{0.449} & \underline{0.276} & \underline{0.428} & \underline{0.304} & \underline{2.713} \\
TaoMate-R1 & \underline{3.24} & \textbf{3.77} & 2.44 & 0.292 & 0.112 & 0.266 & 0.022 & 2.317 \\
\rowcolor{S3TableHighlight}
\textbf{Vidu S3-Avatar} & \textbf{3.61} & \underline{3.74} & \textbf{3.42} & \textbf{0.520} & \textbf{0.418} & \textbf{0.657} & \textbf{0.338} & \textbf{3.215} \\
\midrule
\multicolumn{9}{l}{\textit{Camera motion}} \\
Vidu S2-Avatar & 3.73 & 3.26 & N/A & \underline{0.907} & \underline{0.378} & 0.554 & \underline{0.238} & \underline{3.216} \\
TaoMate-R1 & \underline{4.11} & \textbf{3.87} & N/A & 0.883 & 0.194 & \underline{0.643} & 0.050 & 3.177 \\
\rowcolor{S3TableHighlight}
\textbf{Vidu S3-Avatar} & \textbf{4.30} & \underline{3.76} & N/A & \textbf{0.915} & \textbf{0.412} & \textbf{0.681} & \textbf{0.266} & \textbf{3.526} \\
\midrule
\multicolumn{9}{l}{\textit{Walking into a new background}} \\
Vidu S2-Avatar & 3.61 & 3.23 & 2.19 & 0.692 & \underline{0.195} & \underline{0.434} & \underline{0.210} & \underline{2.736} \\
TaoMate-R1 & \underline{4.27} & \textbf{3.70} & \underline{2.20} & \underline{0.703} & 0.070 & 0.402 & 0.063 & 2.732 \\
\rowcolor{S3TableHighlight}
\textbf{Vidu S3-Avatar} & \textbf{4.32} & \underline{3.60} & \textbf{3.32} & \textbf{0.810} & \textbf{0.304} & \textbf{0.699} & \textbf{0.296} & \textbf{3.382} \\
\bottomrule
}
\sbox{\ExpTableMeasure}{\begin{tabular}{lrrrrrrrr}\ExpTableBody\end{tabular}}
\setlength{\tabcolsep}{\dimexpr 3pt+(\linewidth-\wd\ExpTableMeasure)/18\relax}
\begin{tabular}{lrrrrrrrr}\ExpTableBody\end{tabular}
\end{table}

\begin{table}[!htbp]
\centering
\caption{Measured comparisons on public avatar benchmarks, with HOIVG and GroundedInter in the left and right column groups, respectively. Metric definitions are given in Section~\ref{sec:exp-protocols}. On GroundedInter, TaoMate-R1 uses self-generated speech and is unranked; the other models use supplied speech and are ranked together. Lower is better for Sync-D ($\downarrow$), and higher is better for all other metrics. Bold and underline mark the best and second-best results within each ranked group. Dashes indicate unreported results; Vidu S3-Avatar is placed last and highlighted in light blue.}
\label{tab:exp-avatar-public}
\small
\setlength{\tabcolsep}{2pt}
\renewcommand{\arraystretch}{1.18}
\def\ExpTableBody{
\toprule
& \multicolumn{8}{c}{\textbf{HOIVG}} & \multicolumn{4}{c}{\textbf{GroundedInter}} \\
\cmidrule(lr){2-9}\cmidrule(lr){10-13}
\rowcolor{S3TableHeader}
\textbf{Model} & \textbf{TA} & \textbf{VQ} & \textbf{MQ} & \textbf{FaceSim} & \textbf{AES} & \textbf{IQA} & \textbf{Sync-C} & \textbf{Sync-D $\downarrow$} & \makecell[r]{\textbf{CLIP}\\\textbf{text}} & \makecell[r]{\textbf{Sync}\\\textbf{conf}} & \makecell[r]{\textbf{Step}\\\textbf{(\%)}} & \makecell[r]{\textbf{Full-step}\\\textbf{(\%)}} \\
\midrule
TaoMate-R1 & \underline{7.601} & \underline{9.896} & \textbf{4.391} & \underline{0.7684} & \underline{0.4692} & \textbf{0.7442} & \underline{6.680} & \underline{8.065} & 0.2961 & 0.5201 & 76.27 & 50.00 \\
\makecell[l]{LongCat-Video-\\Avatar 1.6} & --- & --- & --- & --- & --- & --- & --- & --- & \underline{0.2968} & 6.7182 & \underline{51.58} & \underline{22.06} \\
AptAvatar & --- & --- & --- & --- & --- & --- & --- & --- & \underline{0.2968} & \underline{6.7233} & 50.39 & 21.64 \\
\midrule
\rowcolor{S3TableHighlight}
\textbf{Vidu S3-Avatar} & \textbf{7.678} & \textbf{10.344} & \underline{4.377} & \textbf{0.8201} & \textbf{0.4959} & \underline{0.7200} & \textbf{8.866} & \textbf{7.351} & \textbf{0.3006} & \textbf{6.9911} & \textbf{79.71} & \textbf{56.93} \\
\bottomrule
}
\sbox{\ExpTableMeasure}{\begin{tabular}{l*{12}{r}}\ExpTableBody\end{tabular}}
\typeout{PUBLIC-TABLE T06 natural=\the\wd\ExpTableMeasure; width=\the\linewidth}
\setlength{\tabcolsep}{\dimexpr 2pt+(\linewidth-\wd\ExpTableMeasure)/26\relax}
\begin{tabular}{l*{12}{r}}\ExpTableBody\end{tabular}
\end{table}

\paragraph{Public Avatar Benchmarks: MoChaBench and THEval.}
On the 142 paired single-person clips of MoChaBench, Vidu S3-Avatar achieves higher Sync-C (6.6674 vs. 6.4090) and lower Sync-D (7.9544 vs. 8.1481) than the released MoCha reference videos, outperforming the reference set on both lip-sync metrics. On the 152-clip MoCha-152 set under THEval, Vidu S3-Avatar attains an Overall score of 0.8573 (the arithmetic mean of the eight normalized base metrics), with aggregate Synchronization of 0.9707, Video quality of 0.9475, and Naturalness of 0.6913, where Head motion dynamics is the lowest individual base metric (0.3268).

\paragraph{Public Avatar Benchmarks: HOIVG and GroundedInter.}
On HOIVG (Table~\ref{tab:exp-avatar-public}, left column group), Vidu S3-Avatar outperforms measured TaoMate-R1 on six of the eight metrics, achieving higher text alignment (TA 7.678 vs. 7.601), visual and aesthetic quality (VQ 10.344 vs. 9.896; AES 0.4959 vs. 0.4692), identity preservation (FaceSim 0.8201 vs. 0.7684), and lip synchronization (Sync-C 8.866 vs. 6.680; lower Sync-D 7.351 vs. 8.065), whereas TaoMate-R1 attains higher MQ (4.391 vs. 4.377) and IQA (0.7442 vs. 0.7200). On GroundedInter (right column group), among models driven by the supplied speech, Vidu S3-Avatar leads all four metrics, with higher Full-step completion (56.93\% vs. 22.06\% for LongCat-Video-Avatar 1.6 and 21.64\% for AptAvatar) and Step completion (79.71\% vs. 51.58\% and 50.39\%), alongside higher CLIP\_text (0.3006 vs. 0.2968) and Sync\_conf (6.9911 vs. 6.7182 and 6.7233). Evaluated on GroundedInter with its own self-generated speech, TaoMate-R1 records 50.00\% Full-step and 76.27\% Step~completion.

\paragraph{In-House Full-Function Avatar Evaluation.}
Vidu S3-Avatar achieves the highest native Overall score within each of the seven tasks in Table~\ref{tab:exp-avatar-inhouse}. In Speech-Driven Generation, it reaches an Overall score of 4.601, exceeding the runner-up Vidu S2-Avatar by 0.123. It also leads in VQ (4.784), Stab.\ (1.000), Follow.\ (0.773), and Cont.\ (0.985), and ranks second in ID (4.002) and Pres.\ (0.946). Its Follow.\ and Cont.\ scores exceed the external baselines' ranges of 0.196--0.426 and 0.615--0.875, respectively, reflecting stronger adherence to time-segmented control prompts and continuity across segments. Across the six interactive tasks, Vidu S3-Avatar improves on Vidu S2-Avatar on every reported metric; its Overall scores span 3.215--3.888, compared with 2.713--3.216 for Vidu S2-Avatar and 2.317--3.177 for TaoMate-R1, while leading both baselines in reference fidelity, instruction following, and continuity.

\paragraph{Avatar Capability Boundary Analysis.}
Across the six interactive tasks in Table~\ref{tab:exp-avatar-inhouse}, Vidu S3-Avatar obtains its highest Overall scores on instantaneous clothing changes (3.888) and instantaneous background replacement (3.751), with Stab.\ of 0.883--0.933 and Cont.\ of 0.563--0.606. Camera motion (3.526) and mid-stream object changes (3.509) achieve intermediate Overall scores: camera motion pairs high VQ (4.30) and Stab.\ (0.915) with lower Cont.\ (0.266), whereas mid-stream object changes reach Pres.\ of 0.892 and Stab.\ of 0.655. Walking into a new background (3.382; Follow.\ 0.304, Cont.\ 0.296) and mid-stream clothing changes (3.215; Stab.\ 0.520, Cont.\ 0.338) are the lowest-scoring interactive settings, pointing to instruction following and continuity during gradual transitions as key directions for future improvement.

\begin{figure}[!htbp]
\centering
\includegraphics[width=\linewidth]{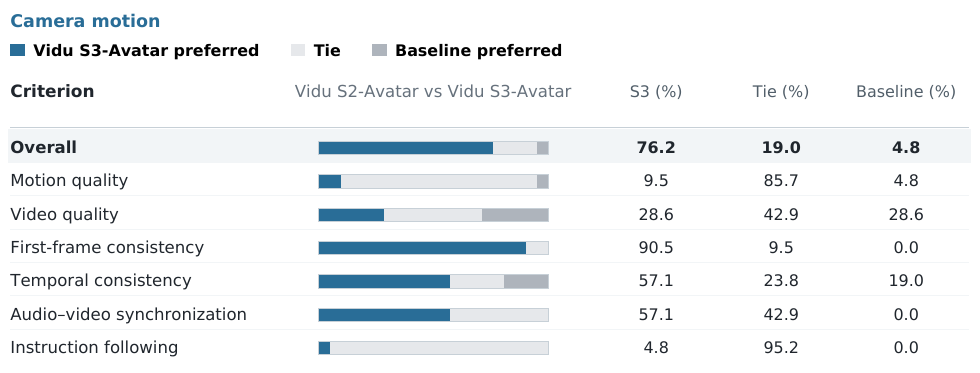}
\caption{Human pairwise preference for camera motion on S3-Bench-Avatar (21 cases). Overall and six criteria are rated separately. Bars report direct case percentages: S3 preferred ($B/N$), tied ($S/N$), and baseline preferred ($G/N$).}
\label{fig:exp-gsb-avatar-camera}
\end{figure}
\FloatBarrier

\paragraph{Human Pairwise Preference on S3-Bench-Avatar.}
On camera motion (Figure~\ref{fig:exp-gsb-avatar-camera}), Vidu S3-Avatar receives 76.2\% Overall preference against Vidu S2-Avatar, compared with 4.8\% for Vidu S2-Avatar and 19.0\% ties. Its direct preference reaches 90.5\% on first-frame consistency and 57.1\% on temporal consistency. Motion quality and instruction following are predominantly tied (85.7\% and 95.2\%, respectively), while video quality receives equal direct preference for both models (28.6\% each).

\begin{figure}[!htbp]
\centering
\includegraphics[width=\linewidth]{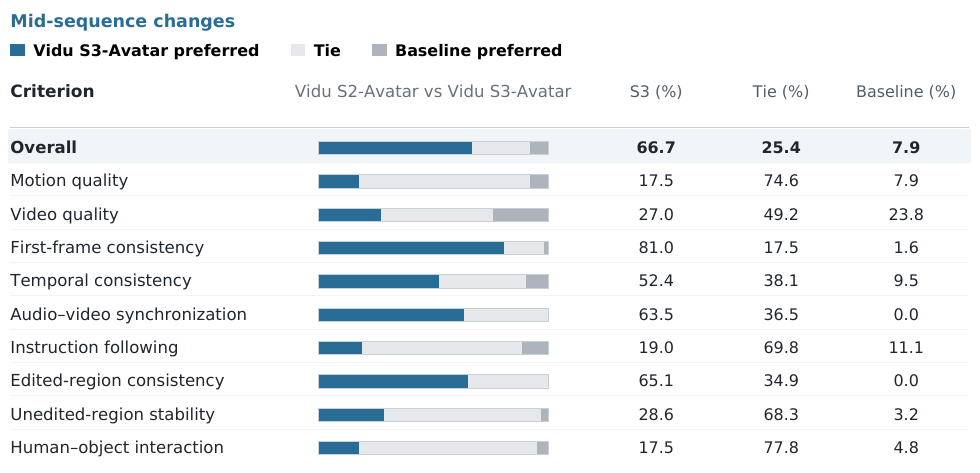}
\caption{Human pairwise preference for mid-sequence changes on S3-Bench-Avatar (63 cases). Overall and nine criteria are rated separately. Bars report direct case percentages: S3 preferred ($B/N$), tied ($S/N$), and baseline preferred ($G/N$).}
\label{fig:exp-gsb-avatar-mid-sequence}
\end{figure}
\FloatBarrier

For mid-sequence changes (Figure~\ref{fig:exp-gsb-avatar-mid-sequence}), Vidu S3-Avatar receives 66.7\% Overall preference against Vidu S2-Avatar. Its direct preference reaches 81.0\% on first-frame consistency, 65.1\% on edited-region consistency, and 52.4\% on temporal consistency, while human--object interaction and unedited-region stability are predominantly tied at 77.8\% and 68.3\%, respectively.

\begin{figure}[!htbp]
\centering
\includegraphics[width=\linewidth]{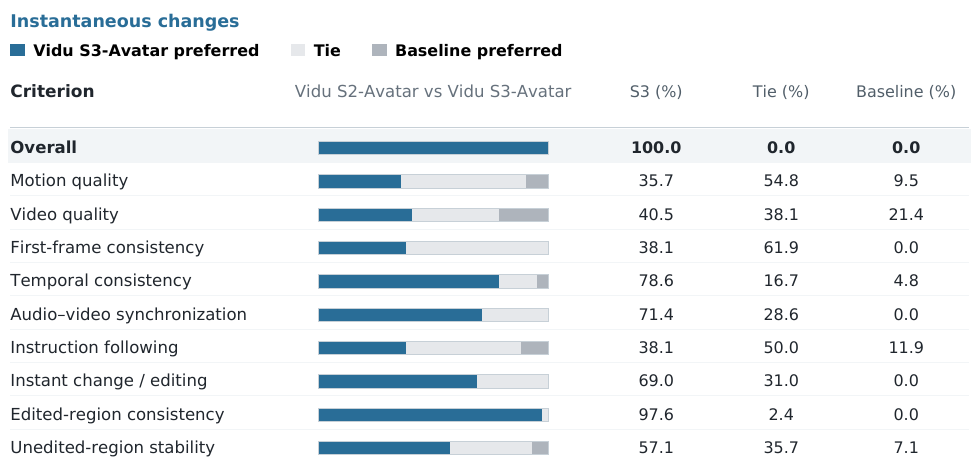}
\caption{Human pairwise preference for instantaneous changes on S3-Bench-Avatar (42 cases). Overall and nine criteria are rated separately. Bars report direct case percentages: S3 preferred ($B/N$), tied ($S/N$), and baseline preferred ($G/N$).}
\label{fig:exp-gsb-avatar-instantaneous}
\end{figure}
\FloatBarrier

In instantaneous changes (Figure~\ref{fig:exp-gsb-avatar-instantaneous}), Vidu S3-Avatar receives 100.0\% Overall preference against Vidu S2-Avatar. Its direct preference reaches 97.6\% on edited-region consistency, 78.6\% on temporal consistency, and 69.0\% on instant change / editing. Motion quality shows a narrower preference margin, with 35.7\% for Vidu S3-Avatar, 9.5\% for Vidu S2-Avatar, and 54.8\% ties.

\begin{figure}[!htbp]
\centering
\includegraphics[width=\linewidth]{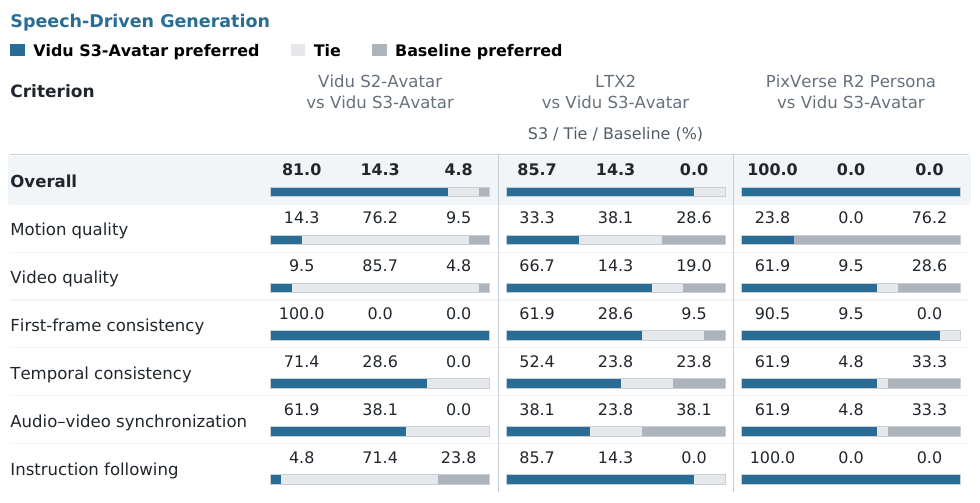}
\caption{Human pairwise preference for Speech-Driven Generation on S3-Bench-Avatar across 21 cases per baseline, with Overall and six individual criteria rated separately. Within each baseline column, triplets report direct case percentages for S3 preferred ($B/N$), tied ($S/N$), and baseline preferred ($G/N$), from left to right.}
\label{fig:exp-gsb-avatar-speech}
\end{figure}
\FloatBarrier

In Speech-Driven Generation (Figure~\ref{fig:exp-gsb-avatar-speech}), Vidu S3-Avatar receives 81.0\%, 85.7\%, and 100.0\% Overall preference against Vidu S2-Avatar, LTX-2, and PixVerse R2 Persona, respectively. Vidu S2-Avatar leads on instruction following (23.8\% vs.\ 4.8\%; 71.4\% ties), and PixVerse R2 Persona leads on motion quality (76.2\% vs.\ 23.8\%), while Vidu S3-Avatar and LTX-2 receive equal audio--video synchronization preference (38.1\% each).


\begin{figure}[!htbp]
\centering
\captionsetup{skip=3pt}
\includegraphics[width=\linewidth]{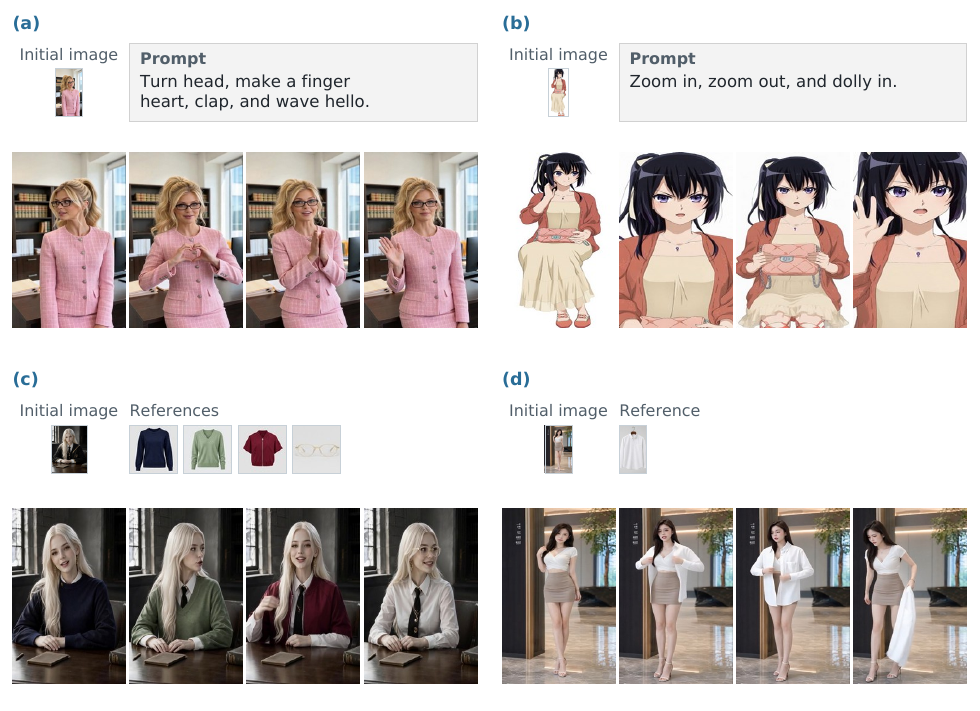}
\caption{\textbf{Avatar Overview (Part 1).} Example tasks from the avatar suite: (a) Speech-Driven Generation (turn head, make a finger heart, clap, and wave hello), (b) Camera Motion (zoom in, zoom out, and dolly in), (c) Instant Clothing Changes from an initial image and garment references, and (d) Clothing Changes with a garment reference.}
\label{fig:exp-avatar-overview-1}
\par\vspace{6pt}
\includegraphics[width=\linewidth]{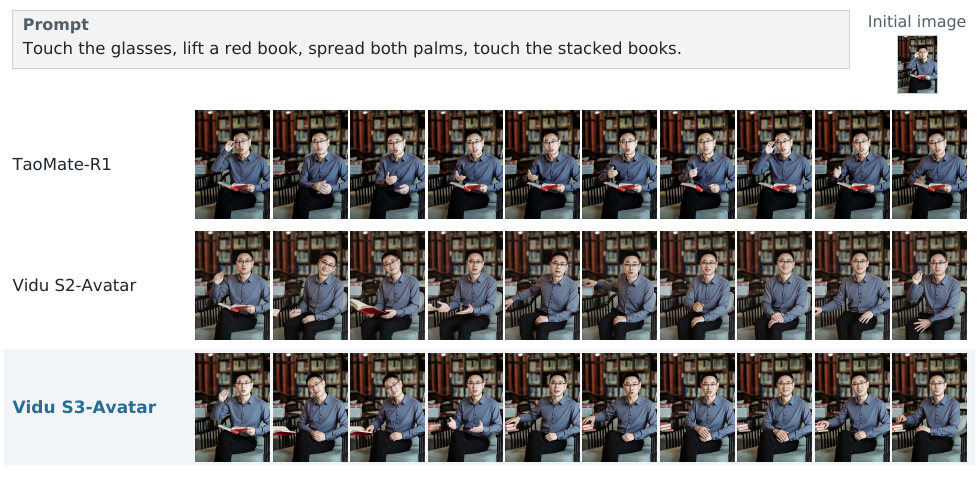}
\caption{\textbf{Speech-Driven Generation.} Qualitative comparison for generating a speaking avatar from an initial image, prompted to touch glasses, lift a red book, spread both palms, and touch stacked books.}
\label{fig:exp-avatar-case-speech}
\end{figure}

\begin{figure}[!htbp]
\centering
\captionsetup{skip=3pt}
\includegraphics[width=\linewidth]{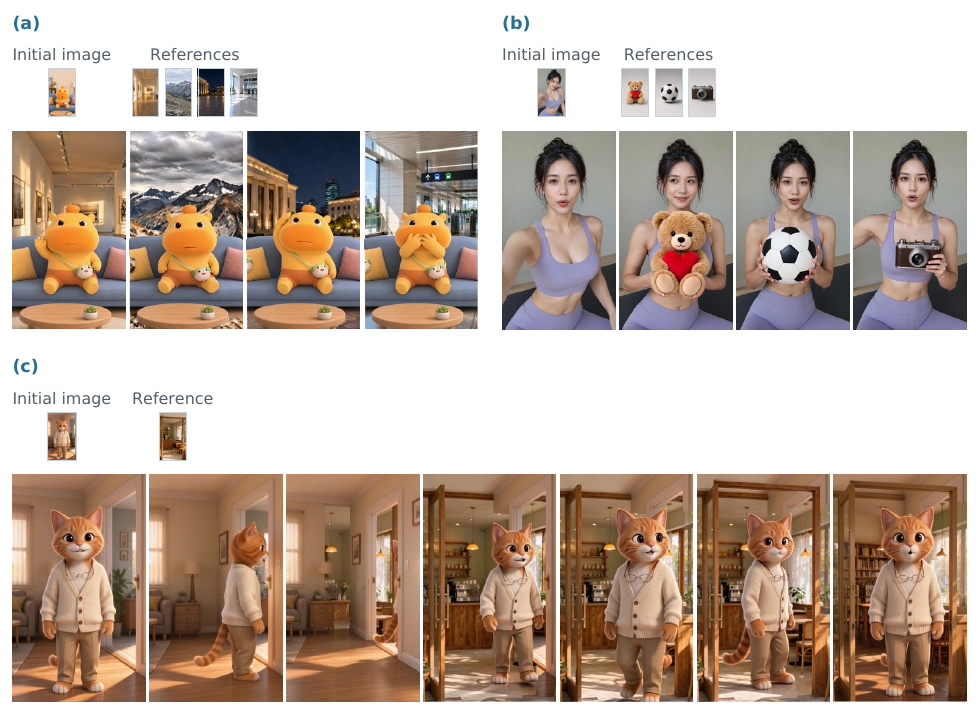}
\caption{\textbf{Avatar Overview (Part 2).} Additional tasks from the avatar suite conditioned on an initial image and references: (a) Instant Background Changes, (b) Object Changes, and (c) Walking into a New Scene.}
\label{fig:exp-avatar-overview-2}
\par\vspace{6pt}
\includegraphics[width=\linewidth]{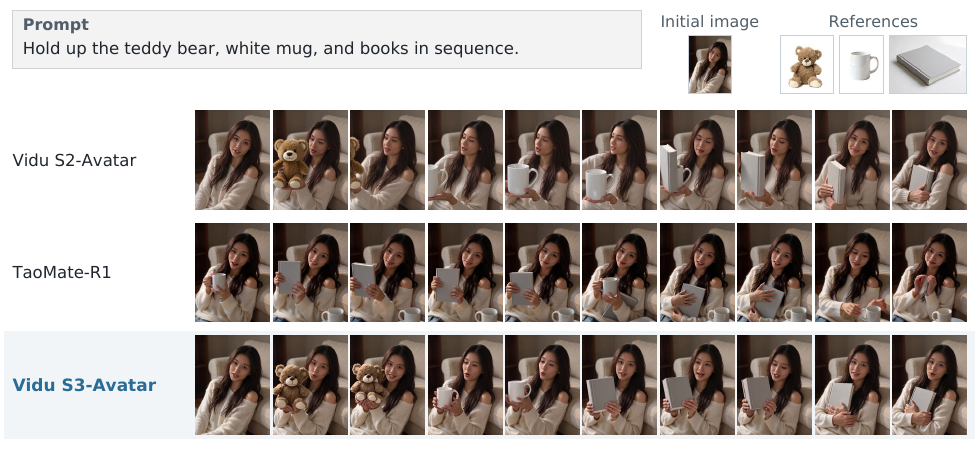}
\caption{\textbf{Object Changes.} Qualitative comparison for sequential object interaction from an initial image and object references, prompted to hold up the teddy bear, white mug, and books in sequence.}
\label{fig:exp-avatar-case-object}
\end{figure}

\begin{figure}[!htbp]
\centering
\captionsetup{skip=3pt}
\includegraphics[width=0.92\linewidth]{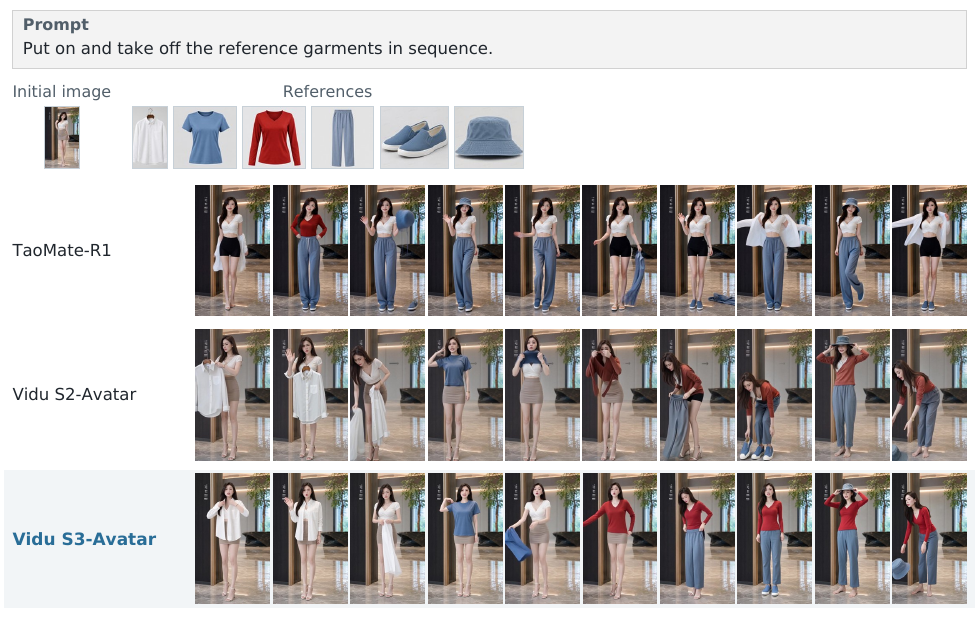}
\caption{\textbf{Clothing Changes.} Qualitative comparison for sequential garment transitions from an initial image and garment references, prompted to put on and take off the reference garments in sequence.}
\label{fig:exp-avatar-case-clothing}
\par\vspace{6pt}
\includegraphics[width=0.92\linewidth]{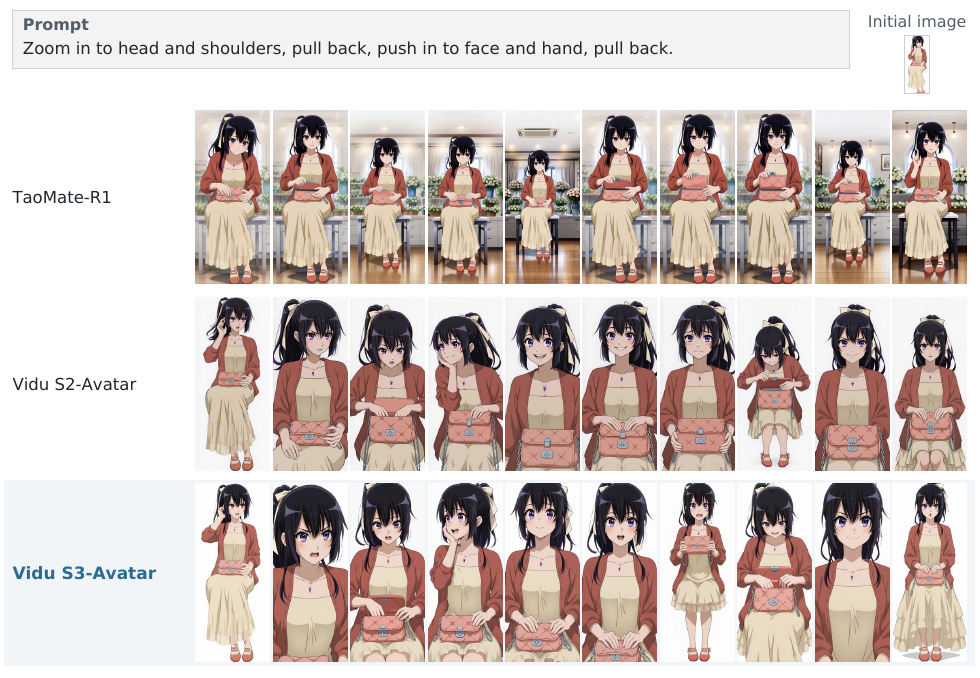}
\caption{\textbf{Camera Motion.} Qualitative comparison for camera-motion control from an initial image, prompted to zoom in to the head and shoulders, pull back, push in to the face and hand, and pull back.}
\label{fig:exp-avatar-case-camera}
\end{figure}

\paragraph{Avatar Qualitative Comparisons.}
Figures~\ref{fig:exp-avatar-overview-1} and~\ref{fig:exp-avatar-overview-2} illustrate the seven tasks in S3-Bench-Avatar, and Figures~\ref{fig:exp-avatar-case-speech} and~\ref{fig:exp-avatar-case-object}--\ref{fig:exp-avatar-case-instant-bg} compare sampled frames under identical inputs. In mid-stream object and clothing transitions, Vidu S3-Avatar accurately introduces the teddy bear, mug, and books as well as the requested garments and denim hat, whereas Vidu S2-Avatar retains the mug in later frames and TaoMate-R1 exhibits partially blended garment regions. In camera motion and background transitions, Vidu S3-Avatar follows the requested close-up and wider framing alongside updated scenes, whereas TaoMate-R1 and Vidu S2-Avatar retain earlier framing, garments, or backgrounds in later sampled frames.

\begin{figure}[!htbp]
\centering
\captionsetup{skip=3pt}
\includegraphics[width=\linewidth]{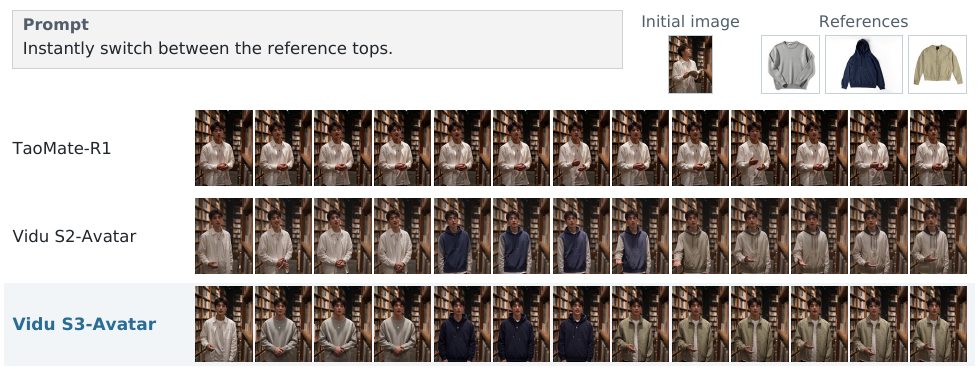}
\caption{\textbf{Instant Clothing Changes.} Qualitative comparison for instant garment switching from an initial image and garment references, prompted to instantly switch between the reference tops.}
\label{fig:exp-avatar-case-instant-clothing}
\par\vspace{6pt}
\includegraphics[width=\linewidth]{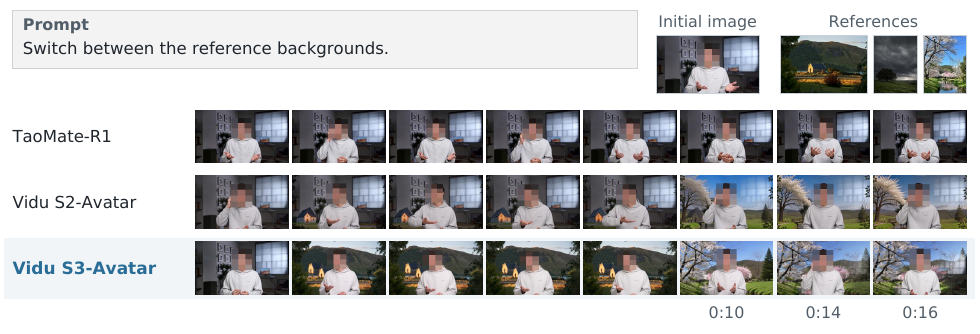}
\caption{\textbf{Instant Background Changes.} Qualitative comparison for background switching from an initial image and scene references, showing selected frames at 0:10, 0:14, and 0:16.}
\label{fig:exp-avatar-case-instant-bg}
\end{figure}

\FloatBarrier

\subsection{Streaming Video Editing}
\label{sec:exp-editing}

\paragraph{In-House Video Editing Evaluation.}
On S3-Bench-Editing (Table~\ref{tab:exp-editing-inhouse}), Vidu S3-Editing achieves the highest Overall score among all compared models on both the full 229-case benchmark (3.53 vs. 3.13 for XMAX X2.1, 2.25 for SANA-Streaming, and 2.24 for EdenLive) and the short-video subset (3.50 vs. 3.11 for XMAX X2.1, 3.07 for Decart Lucy 2.6, 2.27 for SANA-Streaming, and 2.20 for EdenLive). On the full benchmark, it leads every dimension, with the largest gains over XMAX X2.1 in source preservation $P$ ($+0.74$, 3.80 vs. 3.06), visual quality $Q$ ($+0.69$, 3.71 vs. 3.02), and temporal stability $T$ ($+0.64$, 3.75 vs. 3.11), alongside higher edit fulfillment $E$ (3.31 vs. 3.17) and reference adherence $R$ (3.37 vs. 3.28). In the DOVER++ perceptual quality evaluation on full output videos, Vidu S3-Editing scores 0.5950, ahead of XMAX X2.1 (0.5134), EdenLive (0.4377), and SANA-Streaming (0.3998).

\begin{table}[H]
\centering
\caption{Evaluation on S3-Bench-Editing using gemini-4-argon on the full benchmark (229 cases) and the short-video subset (cases over 60 s excluded). Edit fulfillment ($E$), reference adherence ($R$), source preservation ($P$), temporal stability ($T$), visual quality ($Q$), and Overall are rated on a 1--5 scale. Bold and underline denote the best and second-best scores within each split (including ties at displayed precision).}
\label{tab:exp-editing-inhouse}
\setlength{\tabcolsep}{3pt}
\renewcommand{\arraystretch}{1.08}
\def\ExpTableBody{
\toprule
\rowcolor{S3TableHeader}
\textbf{Model} & \textbf{E} & \textbf{R} & \textbf{P} & \textbf{T} & \textbf{Q} & \textbf{Overall} \\
\midrule
\multicolumn{7}{l}{\textit{Full benchmark}} \\
XMAX X2.1 & \underline{3.17} & \underline{3.28} & \underline{3.06} & \underline{3.11} & \underline{3.02} & \underline{3.13} \\
SANA-Streaming & 2.26 & 2.08 & 2.36 & 2.33 & 2.16 & 2.25 \\
EdenLive & 2.33 & 2.39 & 2.06 & 2.24 & 2.16 & 2.24 \\
\rowcolor{S3TableHighlight}
\textbf{Vidu S3-Editing} & \textbf{3.31} & \textbf{3.37} & \textbf{3.80} & \textbf{3.75} & \textbf{3.71} & \textbf{3.53} \\
\midrule
\multicolumn{7}{l}{\textit{Short-video subset}} \\
XMAX X2.1 & \underline{3.21} & 3.09 & 3.57 & 3.13 & 2.99 & \underline{3.11} \\
Decart Lucy 2.6 & 2.92 & \underline{3.19} & \underline{3.61} & \underline{3.16} & \underline{3.38} & 3.07 \\
SANA-Streaming & 2.26 & 2.41 & 3.08 & 2.36 & 2.18 & 2.27 \\
EdenLive & 2.26 & 2.05 & 2.72 & 2.16 & 2.11 & 2.20 \\
\rowcolor{S3TableHighlight}
\textbf{Vidu S3-Editing} & \textbf{3.27} & \textbf{3.86} & \textbf{3.94} & \textbf{3.74} & \textbf{3.74} & \textbf{3.50} \\
\bottomrule
}
\sbox{\ExpTableMeasure}{\begin{tabular}{lrrrrrr}\ExpTableBody\end{tabular}}
\setlength{\tabcolsep}{\dimexpr 3pt+(\linewidth-\wd\ExpTableMeasure)/14\relax}
\begin{tabular}{lrrrrrr}\ExpTableBody\end{tabular}
\end{table}

\begin{table}[H]
\centering
\caption{Quantitative comparison on public streaming video editing benchmarks. RefVIE-Bench (left, 1--5) reports Subject (Subj.), Background (Backg.), and Overall scores; TryAny-Bench (right, out of 10) reports nine dimensions (defined in Section~\ref{sec:exp-protocols}) and their unweighted mean as Overall. Both use gemini-3.8-flash. Higher is better; bold and underline mark the best and second-best results in each column. Dashes indicate unreported results. The Vidu S3-Editing row is highlighted in light blue.}
\label{tab:exp-editing-public}
\small
\setlength{\tabcolsep}{1.5pt}
\renewcommand{\arraystretch}{1.18}
\def\ExpTableBody{
\toprule
& \multicolumn{3}{c}{\textbf{RefVIE-Bench}} & \multicolumn{10}{c}{\textbf{TryAny-Bench}} \\
\cmidrule(lr){2-4}\cmidrule(lr){5-14}
\rowcolor{S3TableHeader}
\textbf{Model} & \textbf{Subj.} & \textbf{Backg.} & \textbf{Overall} & \textbf{VF} & \textbf{AS} & \textbf{ES} & \textbf{OI} & \textbf{MF} & \textbf{SN} & \textbf{TS} & \textbf{AI} & \textbf{DP} & \textbf{Overall} \\
\midrule
JoyAI-Video-Edit & \underline{3.438} & \underline{2.467} & \underline{3.1139} & \textbf{6.461} & 6.599 & \underline{6.912} & \underline{5.982} & \underline{6.516} & \underline{6.677} & \underline{6.770} & \underline{6.595} & \underline{6.498} & \underline{6.5566} \\
LiveEdit & --- & --- & --- & 6.005 & 6.779 & 6.880 & 4.539 & 4.525 & 5.590 & 6.544 & 6.369 & 6.277 & 5.9452 \\
\makecell[l]{StreamEdit\\(Self-Forcing)} & --- & --- & --- & 5.277 & 6.788 & 6.880 & 4.134 & 4.244 & 4.696 & 5.880 & 5.802 & 5.848 & 5.5054 \\
SVEET & 2.046 & 2.175 & 2.0750 & 4.300 & 6.843 & 5.922 & 3.922 & 3.853 & 4.677 & 5.719 & 5.585 & 5.737 & 5.1731 \\
SANA-Streaming 2B & --- & --- & --- & 4.184 & \underline{6.885} & 6.539 & 3.221 & 3.240 & 3.820 & 5.364 & 5.742 & 5.701 & 4.9662 \\
\midrule
\rowcolor{S3TableHighlight}
\textbf{Vidu S3-Editing} & \textbf{3.800} & \textbf{3.425} & \textbf{3.6750} & \underline{6.369} & \textbf{6.995} & \textbf{6.982} & \textbf{6.668} & \textbf{6.779} & \textbf{6.917} & \textbf{6.802} & \textbf{6.866} & \textbf{6.770} & \textbf{6.7942} \\
\bottomrule
}
\sbox{\ExpTableMeasure}{\begin{tabular}{l*{13}{r}}\ExpTableBody\end{tabular}}
\typeout{PUBLIC-TABLE T03 natural=\the\wd\ExpTableMeasure; width=\the\linewidth}
\setlength{\tabcolsep}{\dimexpr 1.5pt+(\linewidth-\wd\ExpTableMeasure)/28\relax}
\begin{tabular}{l*{13}{r}}\ExpTableBody\end{tabular}
\end{table}

\paragraph{Public Video Editing Benchmarks.}
In Table~\ref{tab:exp-editing-public}, Vidu S3-Editing leads all three RefVIE-Bench metrics, achieving an Overall score of 3.6750 compared with 3.1139 for JoyAI-Video-Edit and 2.0750 for SVEET. Relative to JoyAI-Video-Edit, its margin is larger on Background replacement (3.425 vs.\ 2.467) than on Subject replacement (3.800 vs.\ 3.438). On TryAny-Bench, Vidu S3-Editing attains the highest Overall score among the six compared models (6.7942 vs.\ 6.5566 for JoyAI-Video-Edit) and ranks first on eight of the nine dimensions. Its largest gains over JoyAI-Video-Edit appear in object integrity (OI 6.668 vs.\ 5.982) and action synchronization (AS 6.995 vs.\ 6.599), with additional leads in environmental stability (ES 6.982 vs.\ 6.912), material fidelity (MF 6.779 vs.\ 6.516), anatomical integrity (AI 6.866 vs.\ 6.595), and dynamic plausibility (DP 6.770 vs.\ 6.498), while JoyAI-Video-Edit leads in visual fidelity (VF 6.461 vs.\ 6.369).

\begin{table}[H]
\centering
\caption{Quantitative comparison on Sparkle (458 cases) for instruction-guided video background replacement. Scores are evaluated with gemini-3.8-flash on a 1--5 scale across the six benchmark criteria defined in Section~\ref{sec:exp-protocols}. Each criterion is averaged within each category and weighted equally across the four editing categories; Overall is the mean of the six criteria. Higher values are better; bold and underline mark the best and second-best results in each column. The Vidu S3-Editing row is highlighted in light blue.}
\label{tab:exp-editing-sparkle}
\small
\setlength{\tabcolsep}{3pt}
\renewcommand{\arraystretch}{1.18}
\def\ExpTableBody{
\toprule
\rowcolor{S3TableHeader}
\textbf{Model} & \textbf{IC} & \textbf{OVQ} & \textbf{FI} & \textbf{FMC} & \textbf{BD} & \textbf{BVQ} & \textbf{Overall} \\
\midrule
JoyAI-Video-Edit & \textbf{3.516} & 2.897 & \underline{3.214} & \textbf{3.514} & 2.710 & 3.031 & \underline{3.1469} \\
LiveEdit & 3.328 & \underline{2.902} & 3.121 & 3.320 & \textbf{2.750} & \underline{3.044} & 3.0776 \\
SANA-Streaming 2B & 3.198 & 2.736 & 2.856 & 3.172 & 2.622 & 2.926 & 2.9185 \\
\makecell[l]{StreamEdit\\(Self-Forcing)} & 2.054 & 2.037 & 2.052 & 2.054 & 2.022 & 2.041 & 2.0434 \\
StreamDiffusionV2 & 2.007 & 2.004 & 2.000 & 2.007 & 2.007 & 2.007 & 2.0052 \\
\midrule
\rowcolor{S3TableHighlight}
\textbf{Vidu S3-Editing} & \underline{3.330} & \textbf{3.033} & \textbf{3.325} & \underline{3.330} & \underline{2.742} & \textbf{3.134} & \textbf{3.1488} \\
\bottomrule
}
\sbox{\ExpTableMeasure}{\begin{tabular}{lrrrrrrr}\ExpTableBody\end{tabular}}
\typeout{SPARKLE-TABLE natural=\the\wd\ExpTableMeasure; width=\the\linewidth}
\setlength{\tabcolsep}{\dimexpr 3pt+(\linewidth-\wd\ExpTableMeasure)/16\relax}
\begin{tabular}{lrrrrrrr}\ExpTableBody\end{tabular}
\end{table}

\paragraph{Instruction-Guided Background Replacement.}
Sparkle extends the public editing evaluation to instruction-guided background changes in location, season, time, and style (Table~\ref{tab:exp-editing-sparkle}). Vidu S3-Editing attains an Overall score of 3.1488, compared with 3.1469 for JoyAI-Video-Edit and 3.0776 for LiveEdit. Across the six criteria, Vidu S3-Editing ranks first in overall visual quality (OVQ 3.033), foreground integrity (FI 3.325), and background visual quality (BVQ 3.134), and ranks second in instruction compliance (IC 3.330), foreground motion consistency (FMC 3.330), and background dynamics (BD 2.742). These leads in OVQ, FI, and BVQ indicate that Vidu S3-Editing generates high-quality target backgrounds while preserving the foreground subject across instruction-guided scene changes.

\begin{figure}[!htbp]
\centering
\includegraphics[width=\linewidth]{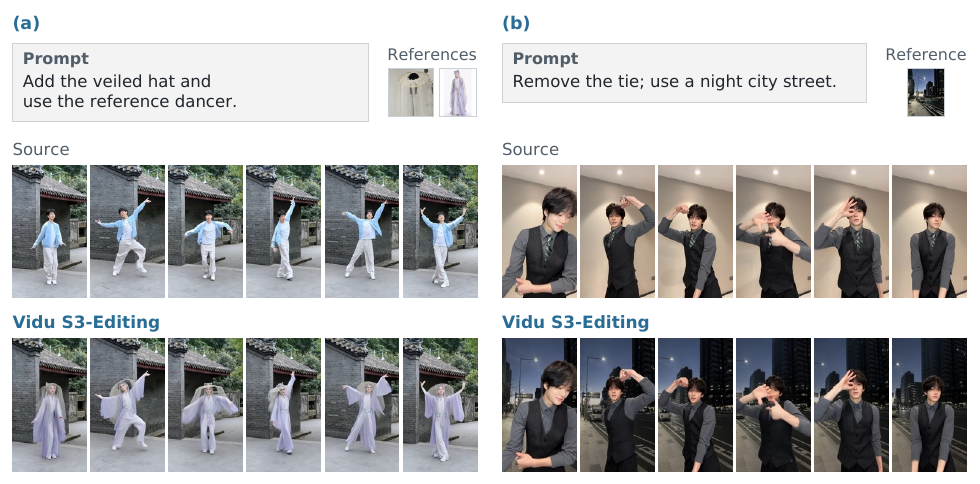}
\caption{\textbf{Editing Overview (Local and Replacement Tasks).} Representative editing examples showing reference inputs, source video frames, and edited outputs: (a) Hat Addition and Subject Replacement (add the veiled hat and use the reference dancer) and (b) Tie Removal and Background Replacement (remove the tie and use a night city street).}
\label{fig:exp-editing-overview-local}
\end{figure}

\begin{figure}[!htbp]
\centering
\includegraphics[width=\linewidth]{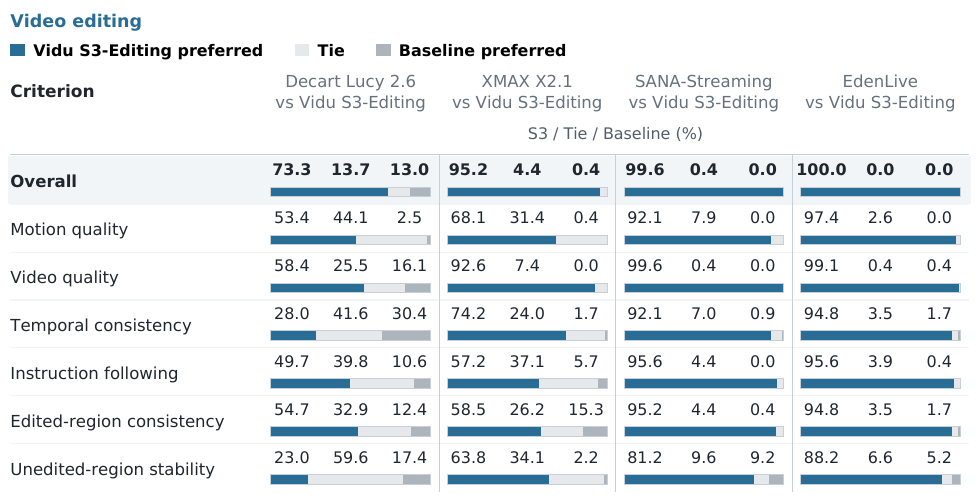}
\caption{Human pairwise preference on S3-Bench-Editing for Overall and six individual criteria. Decart Lucy 2.6 uses 161 available cases; each other baseline comparison uses 229 cases. Within each baseline column, triplets report direct case percentages for S3 preferred ($B/N$), tied ($S/N$), and baseline preferred ($G/N$), from left to right.}
\label{fig:exp-gsb-editing}
\end{figure}
\FloatBarrier

\paragraph{Human Pairwise Preference on S3-Bench-Editing.}
Figure~\ref{fig:exp-gsb-editing} reports Overall preference rates of 73.3\%, 95.2\%, 99.6\%, and 100.0\% for Vidu S3-Editing against Decart Lucy 2.6, XMAX X2.1, SANA-Streaming, and EdenLive, respectively. Vidu S3-Editing is preferred across all six individual editing criteria against XMAX X2.1, SANA-Streaming, and EdenLive. Against Decart Lucy 2.6, it leads on motion quality, video quality, instruction following, and edited-region consistency, whereas temporal consistency is closely matched (28.0\% vs.\ 30.4\%, with 41.6\% ties) and unedited-region stability shows a high tie rate (59.6\%) with a slight lead for Vidu S3-Editing.

\begin{figure}[!htbp]
\centering
\includegraphics[width=\linewidth]{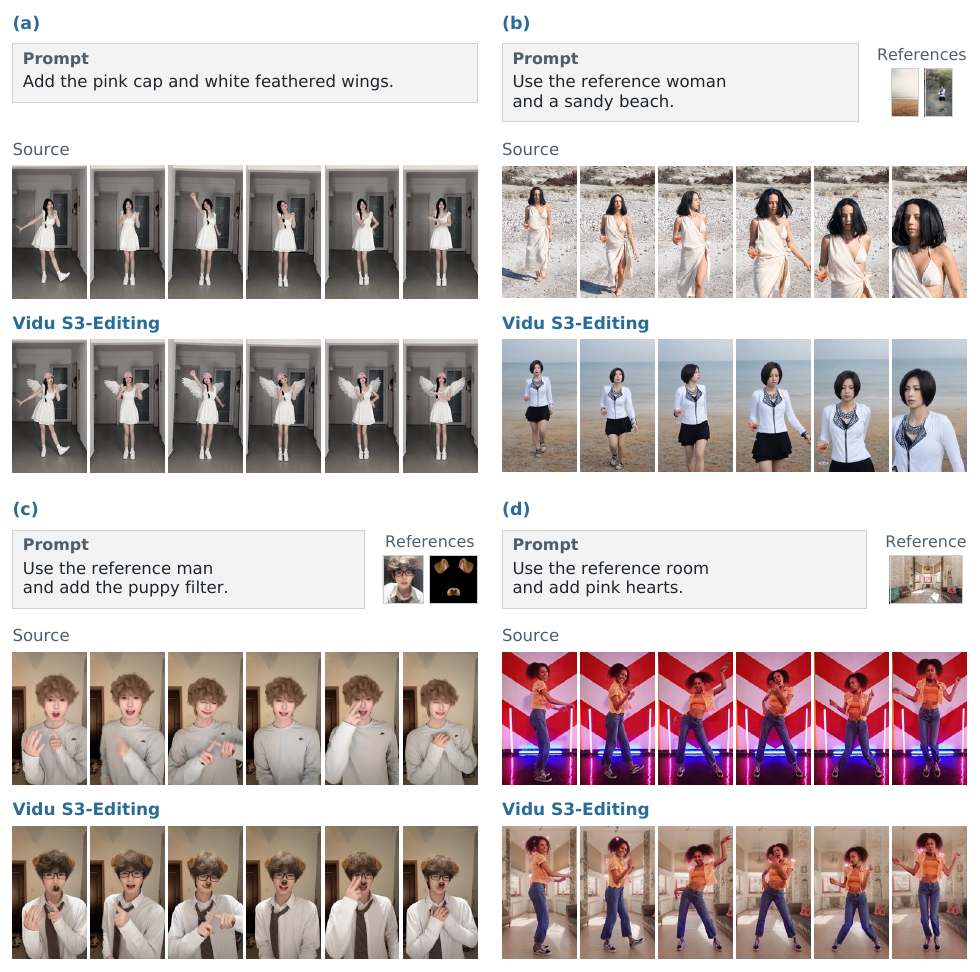}
\caption{\textbf{Editing Overview (Combined Tasks).} Multi-aspect editing examples on source videos: (a) Cap Addition and Visual Effects (add the pink cap and white feathered wings), (b) Subject and Background Replacement (use the reference woman and a sandy beach), (c) Subject Replacement and Visual Effects (use the reference man and add the puppy filter), and (d) Background Replacement and Visual Effects (use the reference room and add pink hearts).}
\label{fig:exp-editing-overview-combined}
\end{figure}

\paragraph{Editing Complexity Stratification.}
Across both evaluation splits, Vidu S3-Editing leads all four editing-complexity strata: single-edit, simultaneous combined-edit, two-stage sequential-edit, and three-stage sequential-edit. On the full benchmark, these four strata contain 60, 50, 101, and 18 cases, respectively. There, Vidu S3-Editing scores 3.48, 3.37, 3.63, and 3.65 across the four strata, compared with 3.04, 3.13, 3.16, and 3.33 for XMAX X2.1, while SANA-Streaming and EdenLive range from 2.13 to 2.40.

On the short-video subset, Vidu S3-Editing scores 3.48, 3.37, 3.60, and 3.65, ahead of XMAX X2.1 (3.05, 3.12, 3.11, 3.33) and Decart Lucy 2.6 (3.00, 3.04, 3.08, 3.28). In both splits, simultaneous combined edits record lower scores than the two-stage and three-stage sequential-edit strata.

\begin{figure}[!htbp]
\centering
\includegraphics[width=\linewidth]{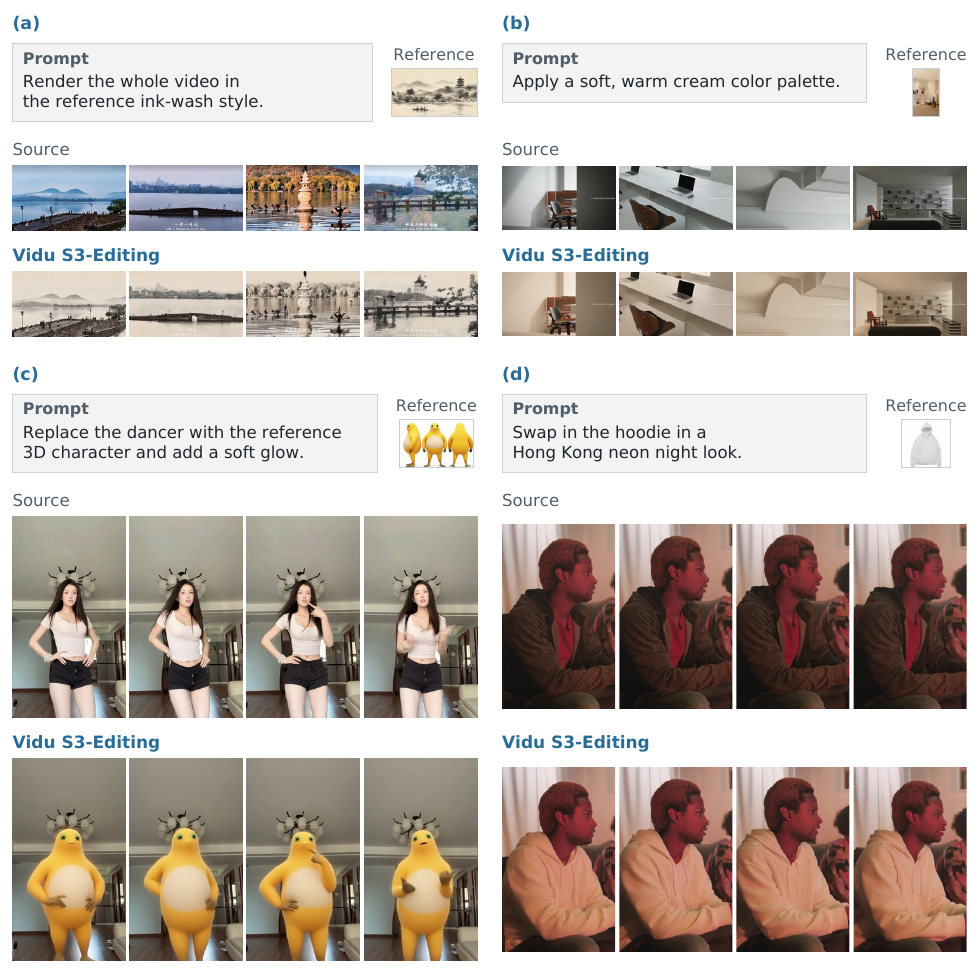}
\caption{\textbf{Editing Overview (Style and Replacement Tasks).} Style transfer and replacement examples on source videos: (a) Ink Wash style transfer, (b) Warm Cream color restyling, (c) 3D Character Replacement and Visual Effects (replace the dancer with the reference 3D character and add a soft glow), and (d) Hoodie Replacement and Neon Night Restyling (swap in the hoodie in a Hong Kong neon night look).}
\label{fig:exp-editing-overview-style}
\end{figure}

\paragraph{Video Editing Qualitative Comparisons.}
Figures~\ref{fig:exp-editing-overview-local}--\ref{fig:exp-editing-overview-style} illustrate reference-guided and instruction-guided editing, and Figures~\ref{fig:exp-editing-case-hat}--\ref{fig:exp-editing-case-bg-vfx} compare eight representative cases at aligned source timestamps. Vidu S3-Editing applies composite edits while preserving visible poses, non-target clothing, and scene layout. In cases combining local editing with subject replacement, background replacement, or visual effects---such as adding a veiled hat while replacing the dancer, removing a red necktie while replacing the background with a night street, or adding a pink cap and feathered wings---XMAX X2.1 and Decart Lucy 2.6 omit the hat or cap or alter unedited garments, while SANA-Streaming and EdenLive exhibit blur and identity drift; Vidu S3-Editing completes both requested modifications in the sampled frames.

\begin{figure}[!htbp]
\centering
\captionsetup{skip=2pt}
\includegraphics[width=0.93\linewidth]{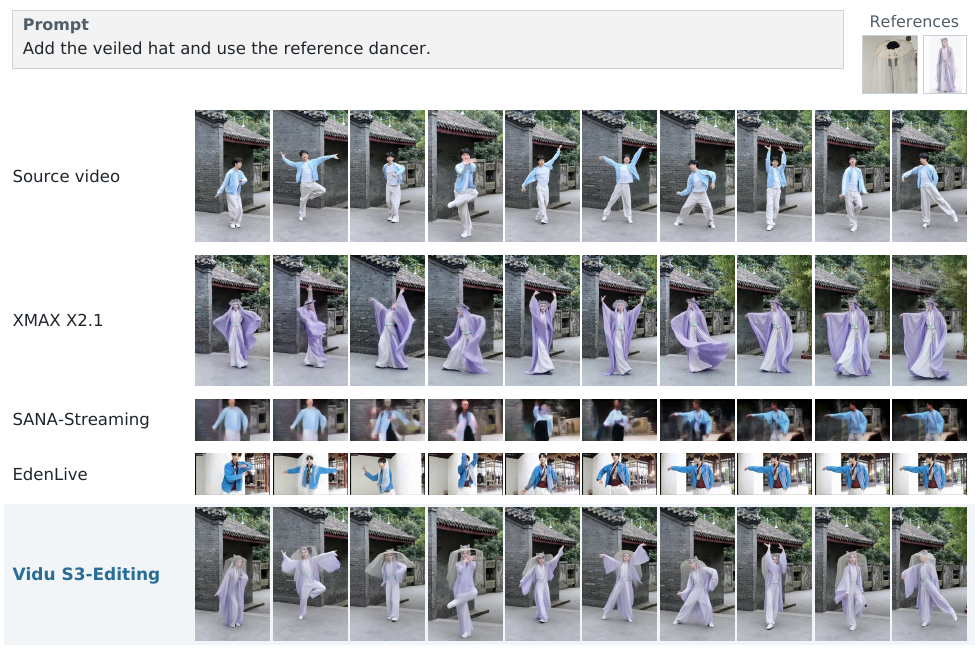}
\caption{\textbf{Hat Addition and Subject Replacement.}}
\label{fig:exp-editing-case-hat}
\par\vspace{4pt}
\includegraphics[width=0.93\linewidth]{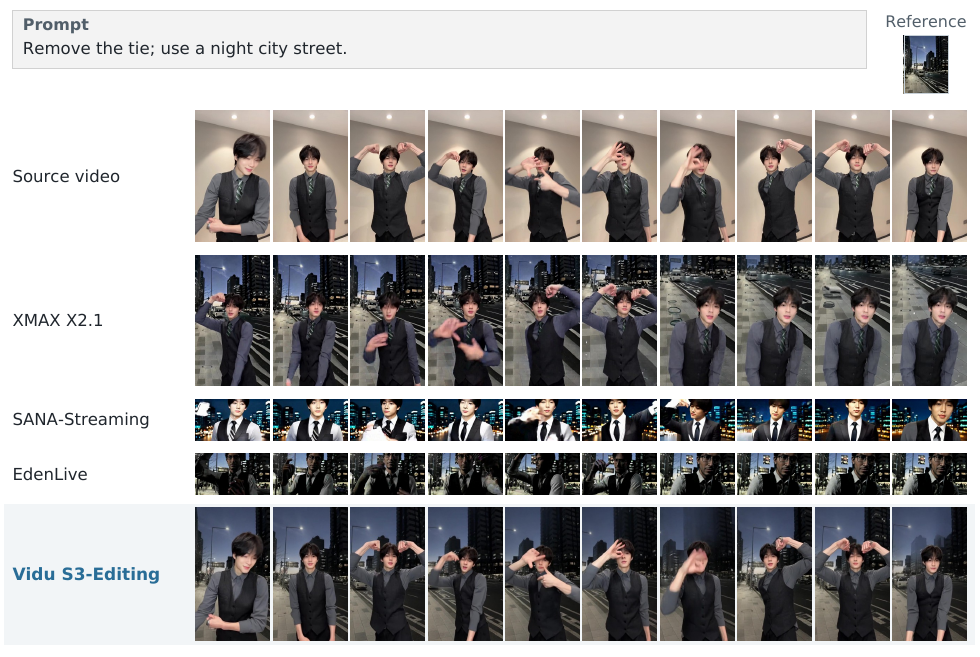}
\caption{\textbf{Tie Removal and Background Replacement.}}
\label{fig:exp-editing-case-tie}
\end{figure}

\begin{figure}[!htbp]
\centering
\captionsetup{skip=2pt}
\includegraphics[width=0.89\linewidth]{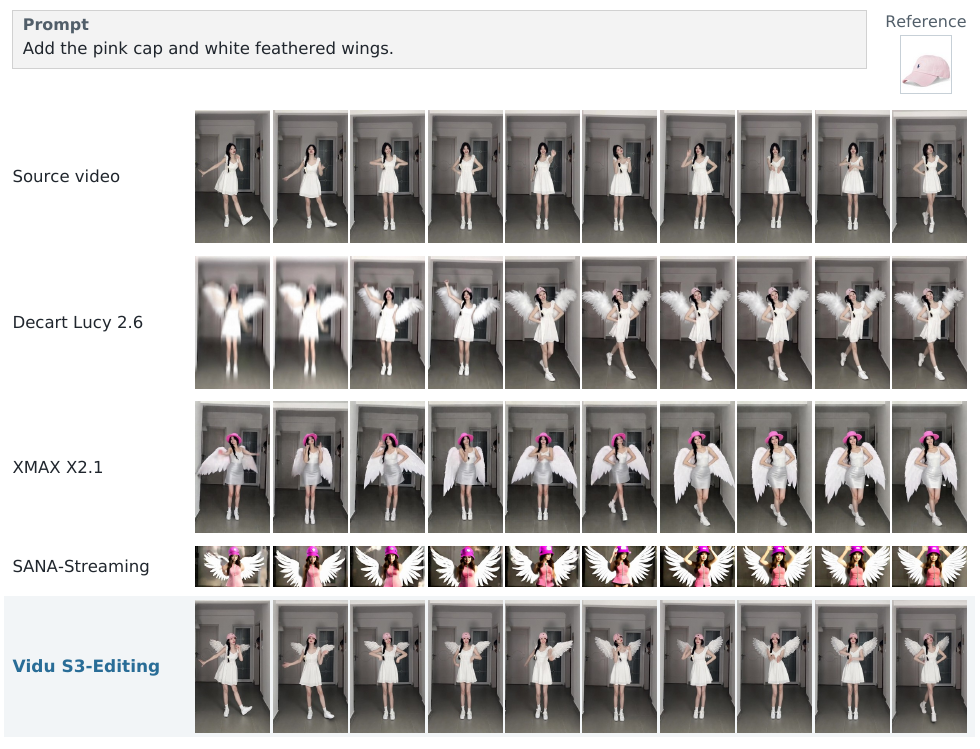}
\caption{\textbf{Cap Addition and Visual Effects.}}
\label{fig:exp-editing-case-cap}
\par\vspace{4pt}
\includegraphics[width=0.89\linewidth]{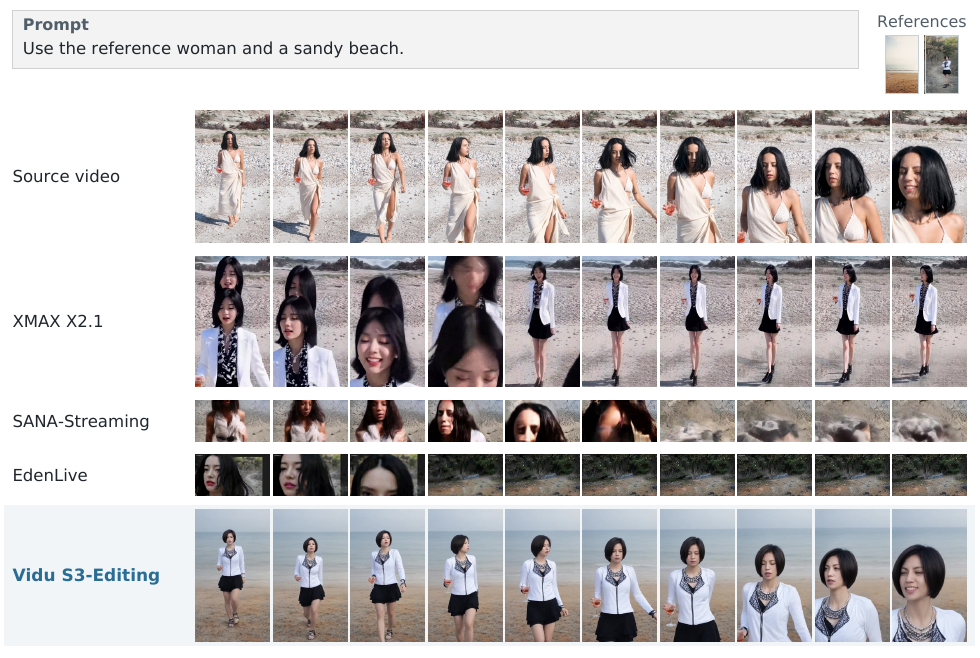}
\caption{\textbf{Subject and Background Replacement.}}
\label{fig:exp-editing-case-subj-bg}
\end{figure}

\begin{figure}[!htbp]
\centering
\captionsetup{skip=2pt}
\includegraphics[width=1.0\linewidth]{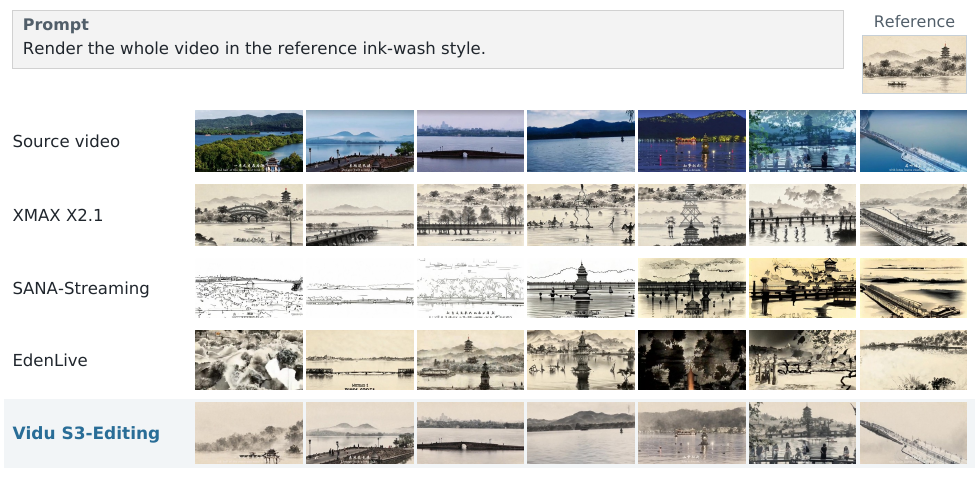}
\caption{\textbf{Style Transfer: Ink Wash.}}
\label{fig:exp-editing-case-ink-wash}
\par\vspace{4pt}
\includegraphics[width=1.0\linewidth]{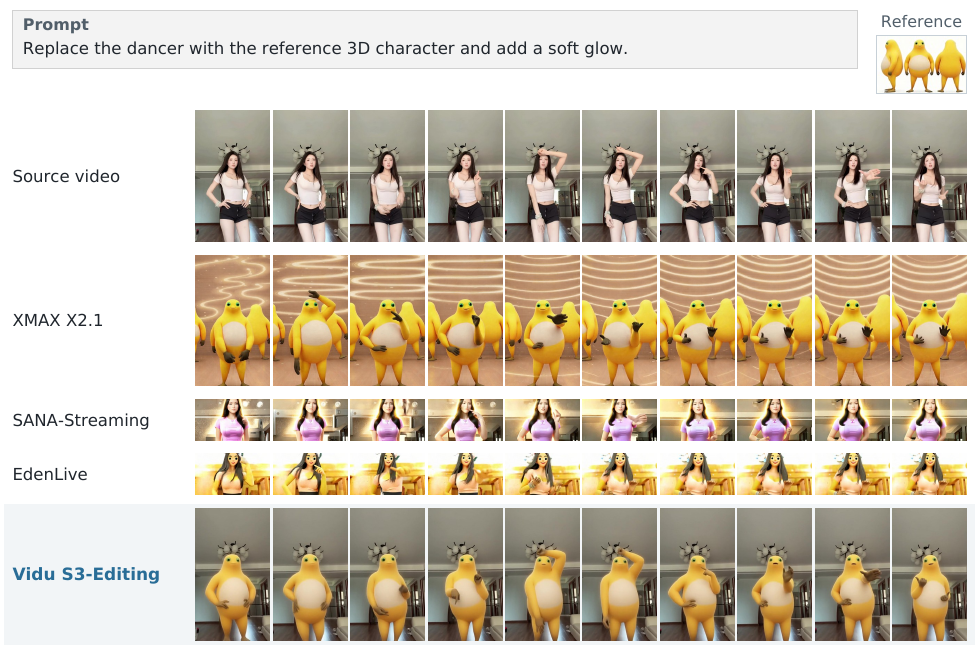}
\caption{\textbf{3D Character Replacement and Visual Effects.}}
\label{fig:exp-editing-case-3d-char}
\end{figure}

\begin{figure}[!htbp]
\centering
\captionsetup{skip=2pt}
\includegraphics[width=0.89\linewidth]{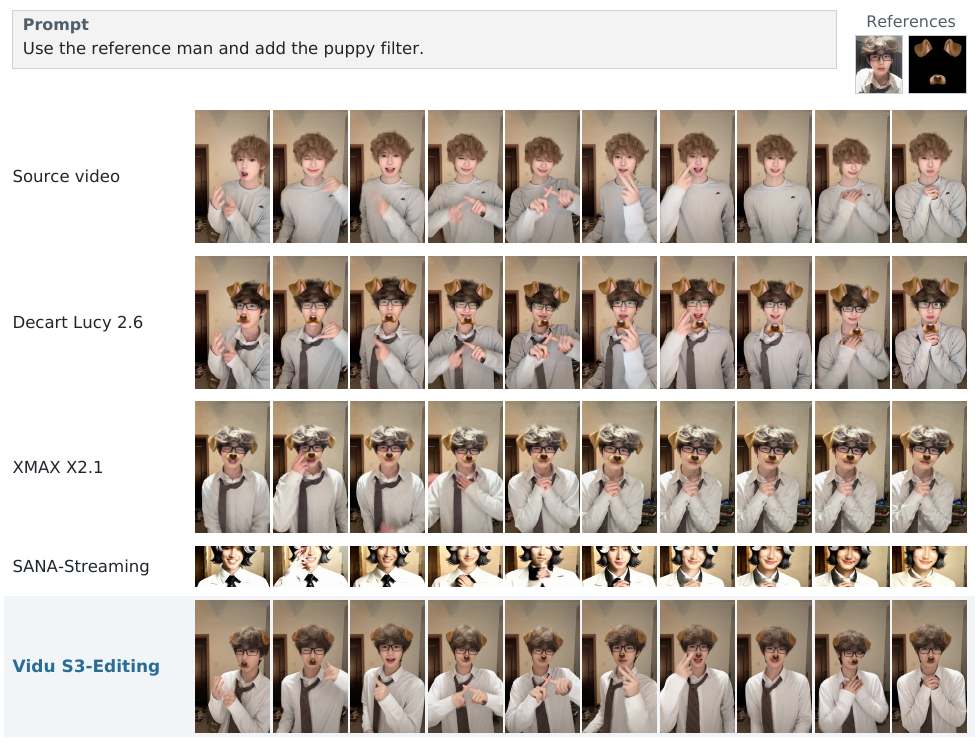}
\caption{\textbf{Subject Replacement and Visual Effects.}}
\label{fig:exp-editing-case-subj-vfx}
\par\vspace{4pt}
\includegraphics[width=0.89\linewidth]{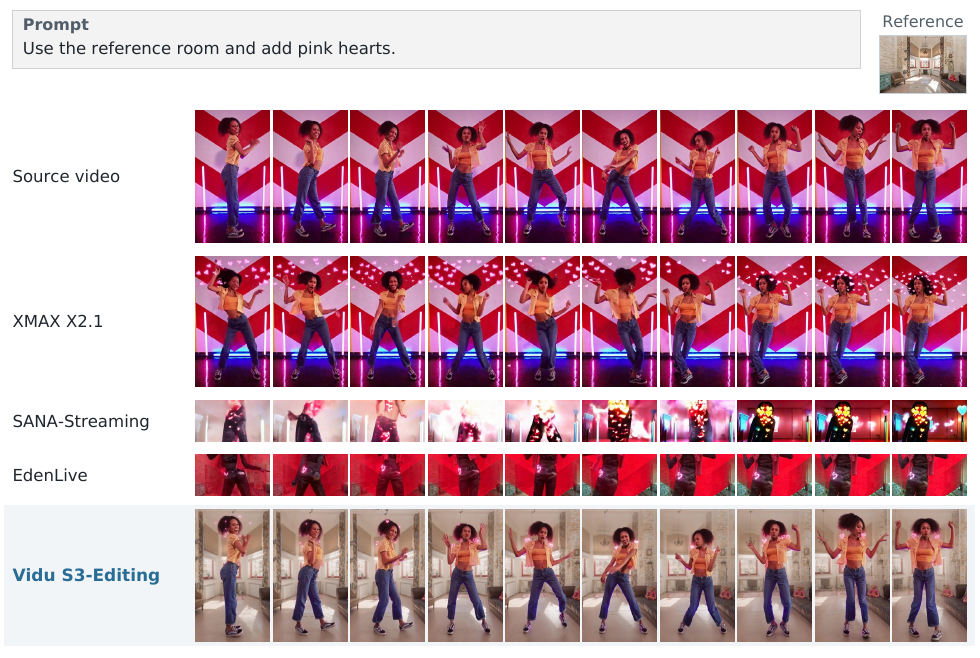}
\caption{\textbf{Background Replacement and Visual Effects.}}
\label{fig:exp-editing-case-bg-vfx}
\end{figure}

\FloatBarrier

\subsection{Code-Driven Gaming}
\label{sec:exp-game}

\begin{table}[!htbp]
\centering
\caption{Human pairwise preferences on S3-Bench-Game. The top panel reports 89 rendering cases (5\,s), and the bottom panel reports 35 world-model cases (10\,s). Each bar gives the percentages of cases in which raters preferred Vidu S3-Game, recorded a tie, or preferred the baseline, in that order. Overall preference, motion quality, video quality, first-frame consistency, and temporal consistency were rated independently.}
\label{tab:exp-game-inhouse}
\includegraphics[width=\linewidth]{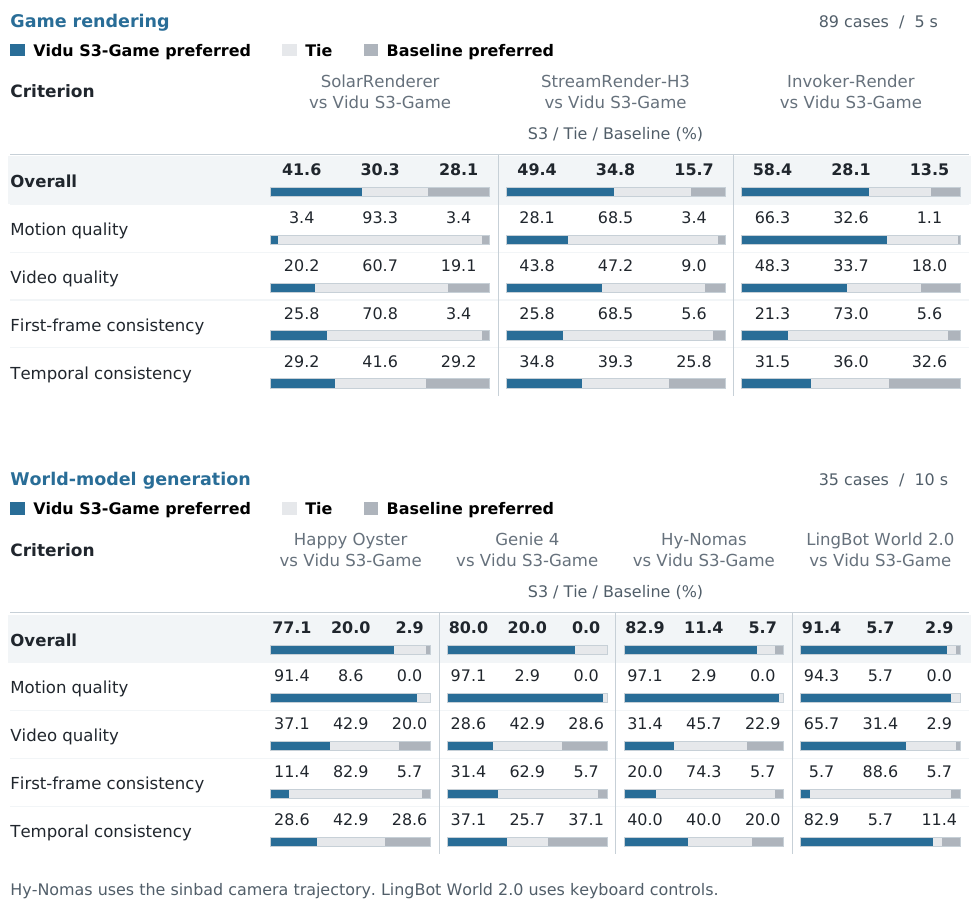}
\end{table}
\FloatBarrier

Our evaluation in this section focuses on rendered gameplay clips in the 5 s rendering track and the 10 s world-model track. The reported comparisons assess perceived video quality, motion quality, consistency, and human preference in these clips; they do not test runtime code updates, interaction-rule correctness, or the persistence of executable state across scenes.

In the 5 s rendering track of S3-Bench-Game (Table~\ref{tab:exp-game-inhouse}), we compare Vidu S3-Game with SolarRenderer, StreamRender-H3, and Invoker-Render. In the 10 s world-model track, Vidu S3-Game renders the low-fidelity RGB stream of a low-poly game generated by a coding agent and controlled via WASD inputs; we compare it with Happy Oyster~\cite{alibaba2026happyoyster} and Genie 4 (conditioned on a stylized starting image, scene-description text, and interactive keyboard controls for movement and camera rotation), Hy-Nomas~\cite{chen2026hynomas} (conditioned on sinbad camera trajectories), and LingBot World 2.0 (conditioned on keyboard controls).

\paragraph{Code-Driven Gaming: World-Model Track.}
On the 35-case, 10\,s world-model generation track of S3-Bench-Game (Table~\ref{tab:exp-game-inhouse}), Vidu S3-Game leads in Overall preference across all four baselines, reaching tie-adjusted preference rates of 0.8714 against Happy Oyster, 0.9000 against Genie 4, 0.8857 against Hy-Nomas (sinbad camera trajectory), and 0.9429 against LingBot World 2.0 (keyboard), corresponding to direct win rates of 77.1\%--91.4\%. Motion quality yields the largest margins (0.9571--0.9857 tie-adjusted; 91.4\%--97.1\% direct wins). Video quality against Genie 4, first-frame consistency against LingBot World 2.0, and temporal consistency against Happy Oyster and Genie 4 show no net preference at 0.5000, while Vidu S3-Game leads on all remaining criteria.

\paragraph{Code-Driven Gaming: Rendering Track.}
On the 89-case, 5\,s rendering track (Table~\ref{tab:exp-game-inhouse}), Vidu S3-Game leads all three baselines in Overall preference, with tie-adjusted rates of 0.5674 against SolarRenderer, 0.6685 against StreamRender-H3, and 0.7247 against Invoker-Render (41.6\%--58.4\% direct wins). Against SolarRenderer, Vidu S3-Game leads in first-frame consistency (0.6124), and the video-quality comparison yields tie-adjusted preference rates of 0.5056 for Vidu S3-Game and 0.4944 for SolarRenderer; motion quality (93.3\% direct ties) and temporal consistency show no net preference at 0.5000 for both models. It leads StreamRender-H3 across all five criteria (0.5449--0.6742). Against Invoker-Render, Vidu S3-Game leads in motion quality (0.8258), video quality (0.6517), and first-frame consistency (0.5787), whereas temporal consistency yields tie-adjusted rates of 0.5056 for Invoker-Render and 0.4944 for Vidu S3-Game (32.6\% vs.\ 31.5\% direct wins).

\paragraph{Tie-Adjusted vs.\ Direct Preference Breakdown.}
The tie-adjusted rates cited here use the original vote counts. Table~\ref{tab:exp-game-inhouse} shows the corresponding direct preferences and ties. For example, in the Overall comparison with SolarRenderer, raters preferred Vidu S3-Game in 37 of the 89 rendering cases, recorded 27 ties, and preferred SolarRenderer in 25. These outcomes account for 41.6\%, 30.3\%, and 28.1\% of the cases. Splitting the ties equally gives Vidu S3-Game a tie-adjusted rate of $(37 + 27/2)/89 \approx 0.5674$.

\begin{figure}[!htbp]
\centering
\captionsetup{skip=3pt}
\includegraphics[width=0.93\linewidth]{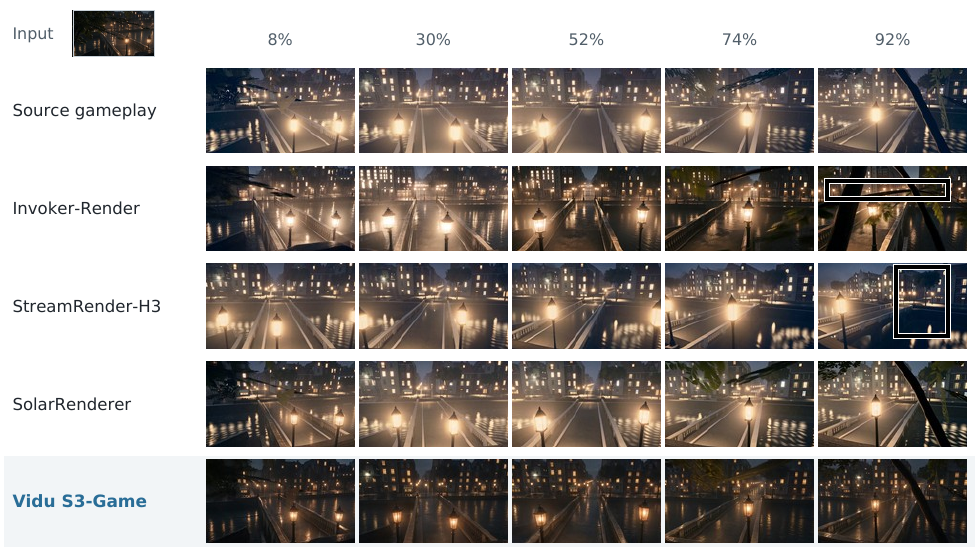}
\caption{\textbf{City (Rendering Track).}}
\label{fig:exp-game-case-city}
\end{figure}

\begin{figure}[!htbp]
\centering
\captionsetup{skip=3pt}
\includegraphics[width=0.93\linewidth]{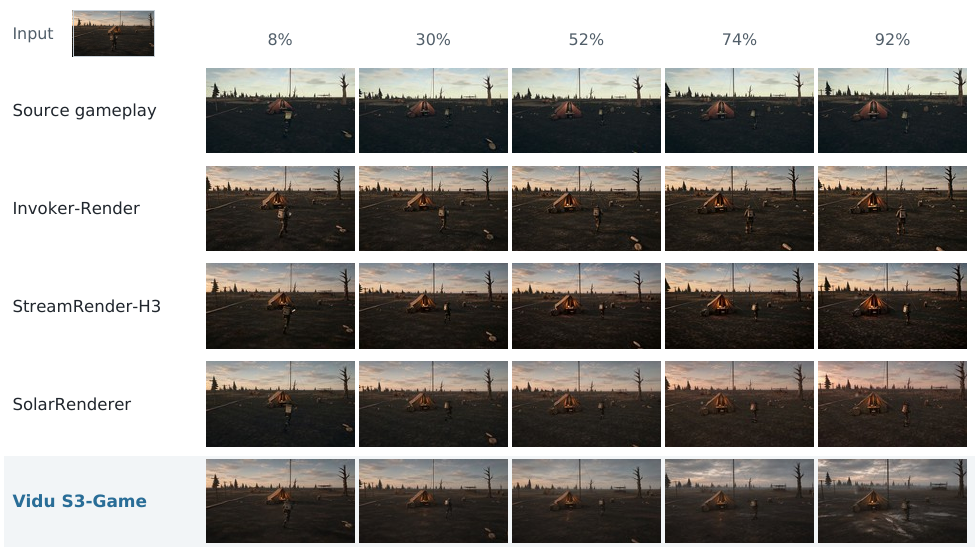}
\caption{\textbf{Battlefield (Rendering Track).}}
\label{fig:exp-game-case-battlefield}
\end{figure}

\begin{figure}[!htbp]
\centering
\captionsetup{skip=3pt}
\includegraphics[width=0.97\linewidth]{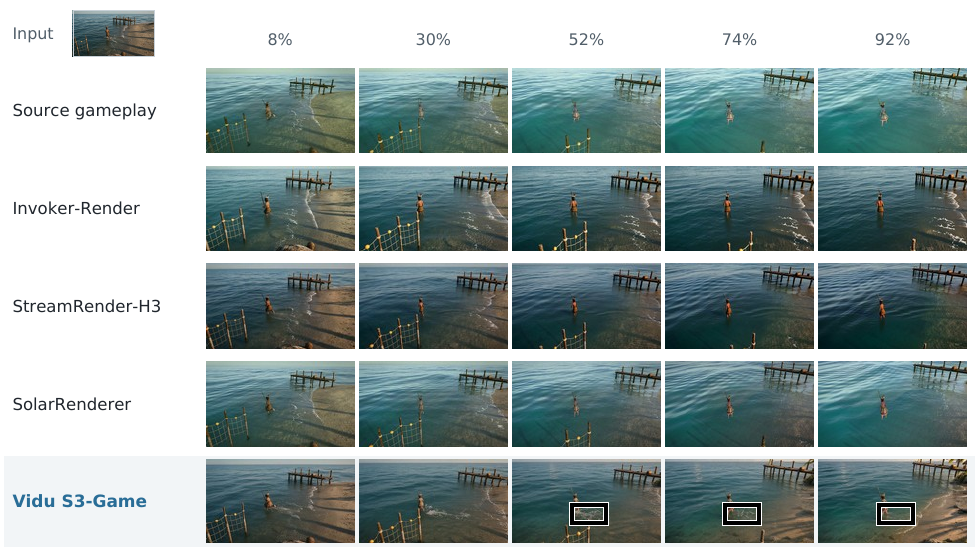}
\caption{\textbf{Island (Rendering Track).}}
\label{fig:exp-game-case-island}
\end{figure}

\begin{figure}[!htbp]
\centering
\captionsetup{skip=3pt}
\includegraphics[width=0.89\linewidth]{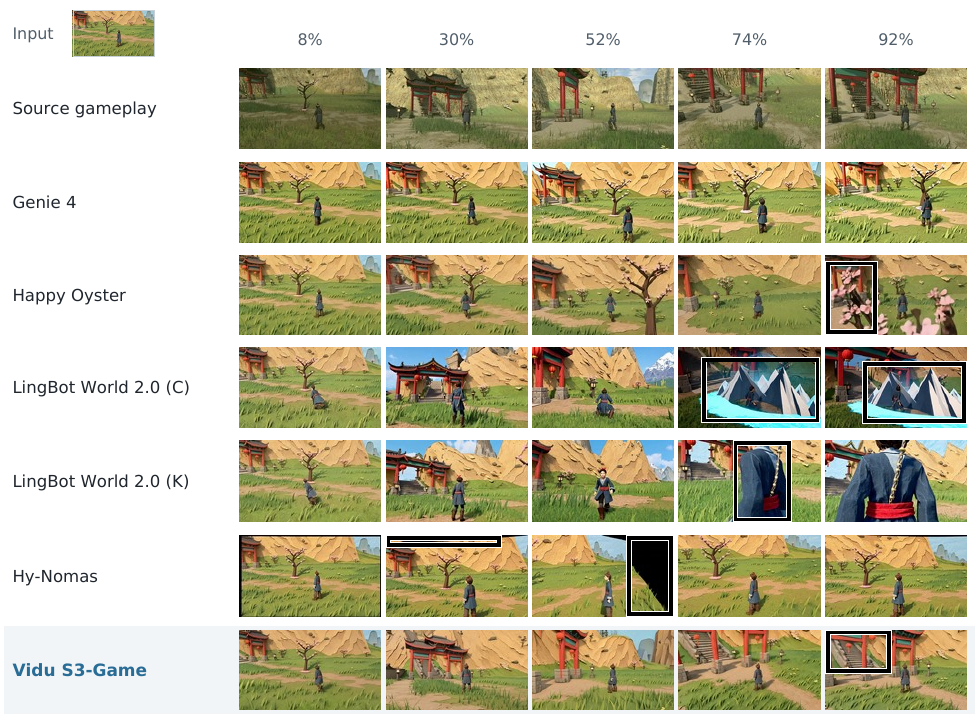}
\caption{\textbf{Papercut (World-Model Track).}}
\label{fig:exp-game-case-papercut}
\end{figure}

\FloatBarrier

\begin{figure}[!htbp]
\centering
\captionsetup{skip=3pt}
\includegraphics[width=1.0\linewidth]{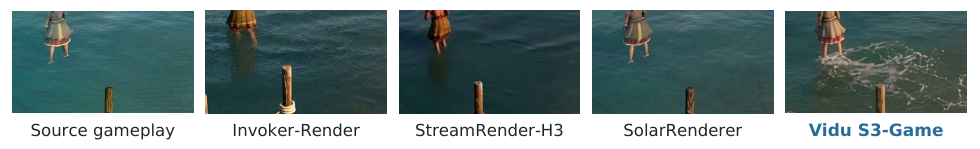}
\caption{\textbf{Water Interaction (Rendering Track).}}
\label{fig:exp-game-case-water}
\par\vspace{6pt}
\includegraphics[width=0.89\linewidth]{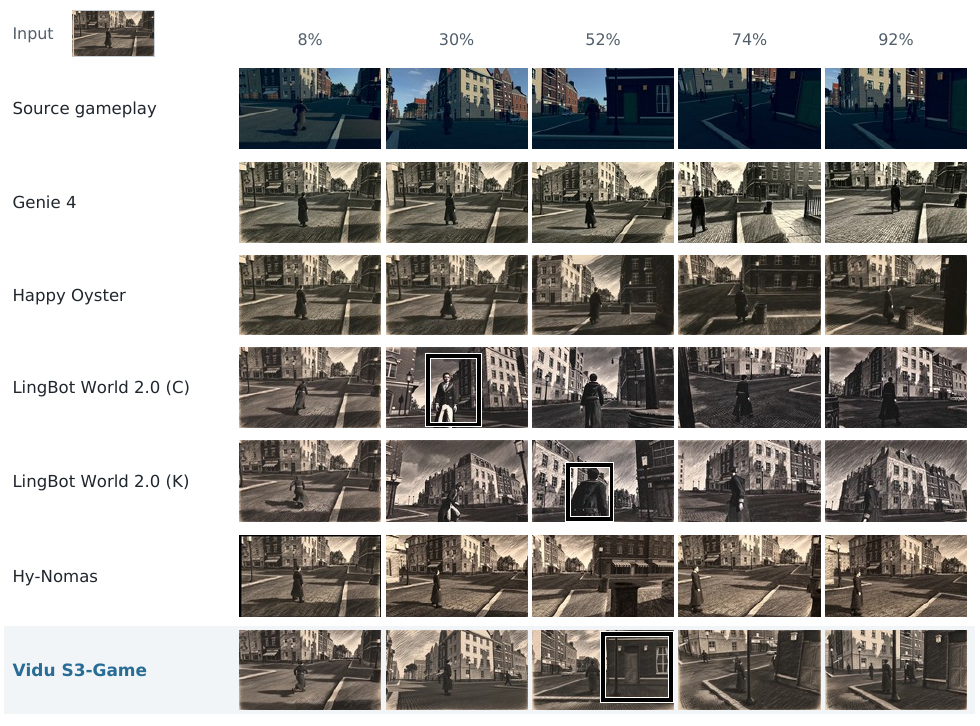}
\caption{\textbf{Charcoal Sketch (World-Model Track).}}
\label{fig:exp-game-case-charcoal}
\end{figure}

\paragraph{Code-Driven Gaming Qualitative Cases.}
Frames sampled at 8\%, 30\%, 52\%, 74\%, and 92\% of sequence progress illustrate lighting, style, and scene layout across both gaming tracks. In the rendering track (Figures~\ref{fig:exp-game-case-city}--\ref{fig:exp-game-case-island} and~\ref{fig:exp-game-case-water}), Vidu S3-Game preserves bridge, trench, and shoreline geometry while synthesizing night reflections and water splashes; by contrast, StreamRender-H3 introduces red-and-blue color artifacts in later city frames, and SolarRenderer produces darker battlefield and island textures. In the world-model track (Figures~\ref{fig:exp-game-case-papercut} and~\ref{fig:exp-game-case-charcoal}--\ref{fig:exp-game-case-ink-wash}), Vidu S3-Game maintains the target artistic styles and architectural landmarks, whereas LingBot World 2.0 drifts toward photorealistic colors in the ink-wash scene and Genie 4 and Hy-Nomas exhibit blur, overexposure, or black borders in later~frames.

\begin{figure}[!htbp]
\centering
\captionsetup{skip=3pt}
\includegraphics[width=0.85\linewidth]{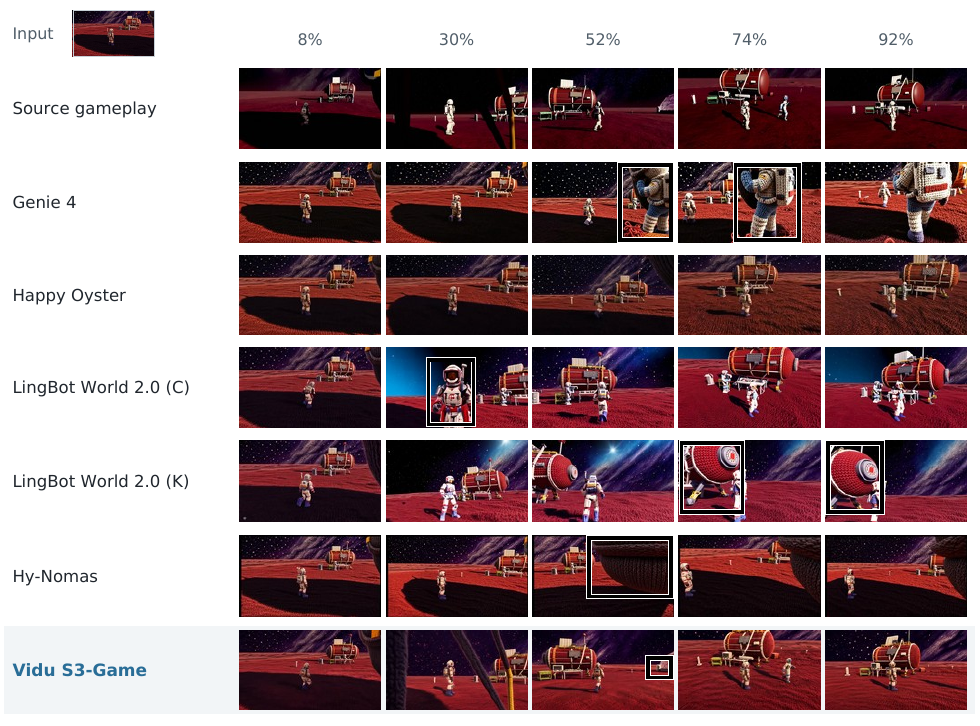}
\caption{\textbf{Knitted Textile (World-Model Track).}}
\label{fig:exp-game-case-knitted}
\end{figure}

\begin{figure}[!htbp]
\centering
\captionsetup{skip=3pt}
\includegraphics[width=0.85\linewidth]{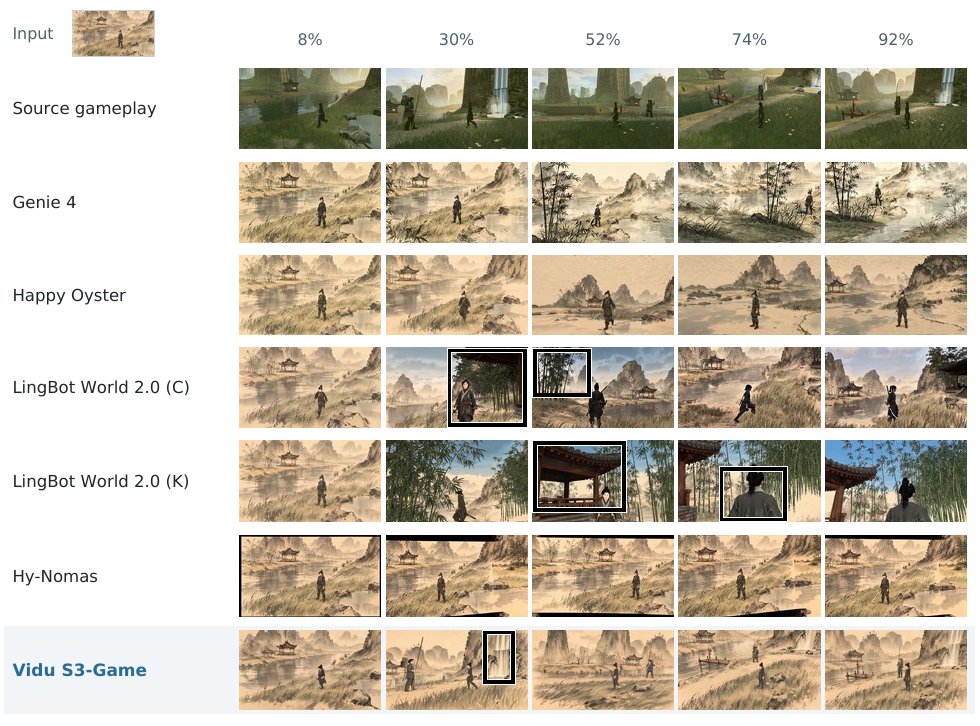}
\caption{\textbf{Ink Wash (World-Model Track).}}
\label{fig:exp-game-case-ink-wash}
\end{figure}

\FloatBarrier

\endgroup

\section{Conclusion}
Vidu S3 lets users steer an ongoing video stream through character interaction, live editing, and gameplay. S3-Avatar responds to speech, text instructions, and updated visual references. S3-Editing applies instructions to incoming video and aligns each output frame with its source frame to preserve motion and timing. In S3-Game, agents write and update the code that governs play, the game engine renders low-fidelity RGB frames, and a streaming neural renderer gives those frames the chosen visual style. All three systems stream 1080p video in real time on consumer GPUs. They also support synchronized left- and right-eye views. On S3-Bench, Vidu S3 achieved the highest overall scores on all seven avatar tasks and on video editing. On the game-rendering and world-model generation tracks, human evaluators gave S3-Game higher overall preference scores than every baseline in the pairwise comparisons.


\bibliographystyle{unsrt}
\bibliography{main}

\end{document}